\documentclass[twoside,11pt]{article}
\usepackage[preprint,nohyperref]{jmlr2e}

\usepackage[utf8]{inputenc}
\usepackage[T1]{fontenc}
\usepackage[english]{babel}
\usepackage{amsmath, amsfonts, amssymb, mathtools}
\usepackage{bbm}
\usepackage{xparse}
\usepackage{verbatim}
\usepackage{booktabs}
\usepackage{array}
\usepackage{multirow}
\usepackage{float}
\usepackage{afterpage}
\usepackage{needspace}

\usepackage{threeparttable}
\usepackage{pifont}

\usepackage{adjustbox}
\usepackage{microtype}
\usepackage[colorlinks=false,allbordercolors={1 1 1}]{hyperref}
\usepackage[nameinlink,noabbrev]{cleveref}
\usepackage{xcolor}
\usepackage[normalem]{ulem}
\usepackage{natbib}
\usepackage{graphicx}
\usepackage{tikz}

\newcommand{\R}{\mathbb{R}}
\newcommand{\C}{\mathbb{C}}

\newcommand{\norm}[1]{\left\|#1\right\|}
\newcommand{\abs}[1]{\left|#1\right|}

\newcommand{\orbit}{Orbit}
\newcommand{\orbitO}{Orbit-O}
\newcommand{\orbitT}{Orbit-T}
\newcommand{\Tri}{\mathrm{Tri}}

\newcommand{\codeurl}{\href{https://github.com/d-rochau/OrbitSSM}{\texttt{github.com/d-rochau/OrbitSSM}}}%

\crefname{numexample}{Example}{Examples}
\Crefname{numexample}{Example}{Examples}

\ShortHeadings{Orthogonal and Triangular State-Space Models}{Rochau}
\firstpageno{1}
\makeatletter\def\@starteditor{}\def\@endeditor{}\makeatother
\editor{}

\title{Orbit: State Tracking with Orthogonal and Triangular State-Space Models}
\author{\name Dennis Rochau \email rochau@math.tu-berlin.de \\
\addr Institute of Mathematics, Technische Universit\"at Berlin\\
Stra{\ss}e des 17.\ Juni 136, 10623 Berlin, Germany}

\begin{document}
\maketitle
\thispagestyle{plain}%

\begin{abstract}
We study state tracking where tokens name group elements and targets depend on their running product. We prove that some continuous stack of $d$ linear-recurrent layers with given block sizes decides a finite group if and only if it has a subgroup chain of length $d$ whose successive coset actions are quotients of finite groups of orthogonal matrices with these block sizes; uniformly decaying blocks add nothing, and simultaneously triangularizable transitions, such as Mamba-3's commuting ones, leave exactly the solvable groups of derived length at most $d$. For rigid motions the least number of triangular levels of an exact tracker with a write is one for the start seen from the moving frame, two for the world-frame position. \orbit{} layers have one level of rotation blocks (\orbitO{}) or two with a coupling (\orbitT{}). Trained without decay, one layer solves $A_5$ and $S_5$ at the least rotation block sizes, and only \orbitT{} is accurate on the world-frame position. In $250$M- and $500$M-parameter language models, \orbitO{} with commuting blocks, block-wise decays, gates and Mamba-3's MIMO lift has the lowest test loss, $0.0071$ and $0.0018$ nats below Mamba-3 MIMO and further below Gated DeltaNet-2. Without the lift, non-commuting blocks give no lower loss.

\end{abstract}


{}

\section{Introduction}\label{sec:intro}

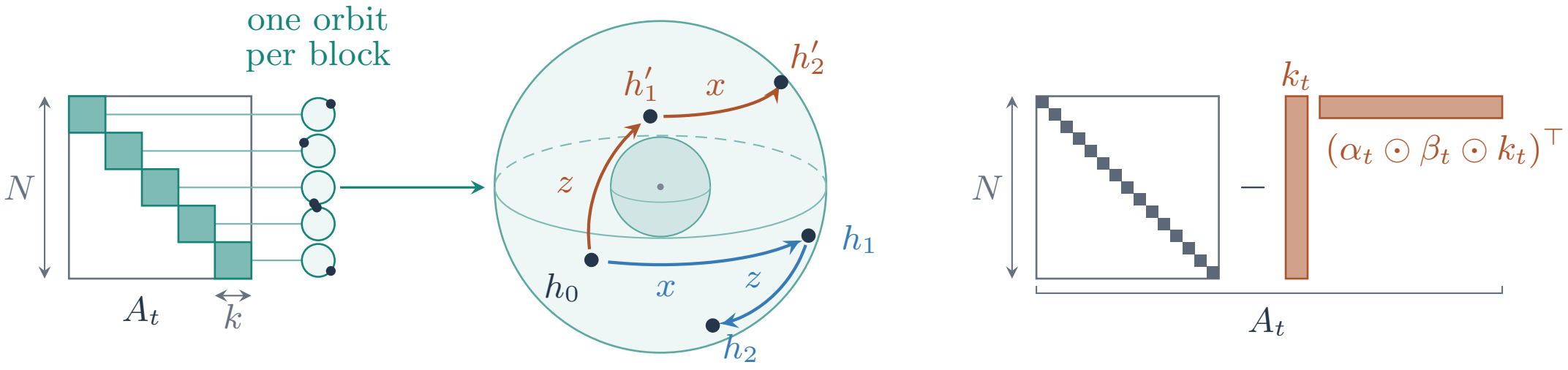
\begin{figure}[t]
\centering
\adjustbox{max width=\linewidth}{\definecolor{orbink}{HTML}{26364A}
\definecolor{orbblue}{HTML}{367BB5}
\definecolor{orbteal}{HTML}{178478}
\definecolor{orbrust}{HTML}{AC552D}
\begin{tikzpicture}[font=\small,text=orbink,>=stealth,
  pt/.style={circle,fill=orbink,inner sep=1.3pt},
  lbl/.style={font=\footnotesize},
  ttl/.style={font=\footnotesize,align=center}]
\begin{scope}[yshift=-.83cm,scale=1.1]
  \draw[orbink!70,line width=.5pt] (0,0) rectangle (1.5,1.5);
  \foreach \i/\ang in {0/40,1/150,2/255,3/95,4/320} {
    \draw[orbteal!60,line width=.4pt] (.3*\i+.3,1.35-.3*\i) -- (1.93,1.35-.3*\i);
    \fill[orbteal!55] (.3*\i,1.5-.3*\i) rectangle (.3*\i+.3,1.2-.3*\i);
    \draw[orbteal,line width=.5pt] (.3*\i,1.5-.3*\i) rectangle (.3*\i+.3,1.2-.3*\i);
    \draw[orbteal,line width=.5pt,fill=orbteal!7] (2.05,1.35-.3*\i) circle (.135);
    \fill[orbink] (2.05,1.35-.3*\i) ++(\ang:.135) circle (.04);
  }
  \draw[<->,orbink!70,line width=.4pt] (-.2,0) -- node[lbl,left,inner sep=2pt] {$N$} (-.2,1.5);
  \draw[<->,orbink!70,line width=.4pt] (1.2,-.14) -- node[lbl,below,inner sep=2pt] {$k$} (1.5,-.14);
  \node[lbl,text=orbteal,anchor=south,align=center] at (2.05,1.58) {one orbit\\[-2pt] per block};
  \node[lbl,anchor=north] at (.6,-.03) {$A_t$};
  \draw[->,orbteal,line width=.6pt] (2.23,.75) -- (3.42,.75);
\end{scope}
\begin{scope}[xshift=5.35cm]
  \fill[orbteal!7] (0,0) circle (1.5);
  \draw[orbteal!70,line width=.5pt] (0,0) circle (1.5);
  \draw[orbteal!55,line width=.4pt] (-1.5,0) arc (180:360:1.5 and .464);
  \draw[orbteal!55,line width=.4pt,densely dashed] (1.5,0) arc (0:180:1.5 and .464);
  \fill[orbteal!20] (0,0) circle (.45);
  \draw[orbteal!70,line width=.4pt] (0,0) circle (.45);
  \draw[orbteal!55,line width=.3pt] (-.45,0) arc (180:360:.45 and .139);
  \fill[orbink!60] (0,0) circle (.03);
  \draw[->,orbblue,line width=.8pt] plot[smooth] coordinates {(-0.474,-0.680) (-0.271,-0.696) (-0.062,-0.704) (0.148,-0.702) (0.355,-0.691) (0.554,-0.671) (0.743,-0.642) (0.916,-0.606) (1.071,-0.562) (1.205,-0.512) (1.262,-0.485)};
  \draw[->,orbblue,line width=.8pt] plot[smooth] coordinates {(1.314,-0.526) (1.271,-0.633) (1.217,-0.736) (1.152,-0.834) (1.078,-0.924) (0.996,-1.005) (0.906,-1.077) (0.811,-1.138) (0.711,-1.188) (0.607,-1.225) (0.555,-1.239)};
  \draw[->,orbrust,line width=.8pt] plot[smooth] coordinates {(-0.642,-0.564) (-0.651,-0.435) (-0.646,-0.304) (-0.626,-0.172) (-0.591,-0.041) (-0.543,0.086) (-0.481,0.209) (-0.407,0.325) (-0.322,0.432) (-0.226,0.530) (-0.175,0.575)};
  \draw[->,orbrust,line width=.8pt] plot[smooth] coordinates {(0.028,0.637) (0.183,0.642) (0.334,0.653) (0.478,0.671) (0.613,0.695) (0.735,0.725) (0.843,0.760) (0.933,0.799) (1.005,0.841) (1.056,0.887) (1.074,0.910)};
  \foreach \p in {(-0.624,-0.661),(1.339,-0.441),(0.473,-1.254),(-0.092,0.638),(1.091,0.947)}
    \node[pt] at \p {};
  \node[lbl,text=orbblue] at (0.05,-0.92) {$x$};
  \node[lbl,text=orbblue] at (0.84,-0.84) {$z$};
  \node[lbl,text=orbrust] at (-0.86,0.02) {$z$};
  \node[lbl,text=orbrust] at (0.5,0.9) {$x$};
  \node[lbl,anchor=north east,inner sep=1.5pt] at (-0.66,-0.72) {$h_0$};
  \node[lbl,text=orbblue,anchor=west,inner sep=2pt] at (1.56,-0.47) {$h_1$};
  \node[lbl,anchor=north west,text=orbblue,inner sep=1.5pt] at (0.50,-1.27) {$h_2$};
  \node[lbl,text=orbrust,anchor=south,inner sep=2pt] at (-0.17,0.70) {$h_1'$};
  \node[lbl,anchor=south west,text=orbrust,inner sep=1.5pt] at (1.11,0.96) {$h_2'$};
\end{scope}
\begin{scope}[xshift=8.75cm,yshift=-.83cm,scale=1.1]
  \draw[orbink!70,line width=.5pt] (0,0) rectangle (1.5,1.5);
  \foreach \i in {0,...,14}
    \fill[orbink!75] (.1*\i,1.5-.1*\i) rectangle (.1*\i+.1,1.4-.1*\i);
  \draw[<->,orbink!70,line width=.4pt] (-.2,0) -- node[lbl,left,inner sep=2pt] {$N$} (-.2,1.5);
  \node at (1.78,.75) {$-$};
  \fill[orbrust!55] (2.05,0) rectangle (2.23,1.5);
  \draw[orbrust,line width=.5pt] (2.05,0) rectangle (2.23,1.5);
  \fill[orbrust!55] (2.33,1.32) rectangle (3.83,1.5);
  \draw[orbrust,line width=.5pt] (2.33,1.32) rectangle (3.83,1.5);
  \node[lbl,text=orbrust,anchor=south,inner sep=1.5pt] at (2.14,1.5) {$k_t$};
  \node[lbl,text=orbrust,anchor=north west,inner sep=2.5pt] at (2.29,1.32) {$(\alpha_t\odot\beta_t\odot k_t)^\top$};
  \draw[orbink!70,line width=.4pt] (0,-.06) -- (0,-.12) -- (3.83,-.12) -- (3.83,-.06);
  \node[lbl,anchor=north] at (1.9,-.12) {$A_t$};
\end{scope}
\end{tikzpicture}}
\caption{The transition $A_t$ in $h_t=A_th_{t-1}+b_t$; entry $(i,j)$ is coloured if row $j$ of $h_{t-1}$ can contribute to row $i$ of $h_t$.
\emph{Left:} \orbitO{} of the orthogonal type, a direct sum of rotation blocks of size $k$ with decays.
\emph{Middle:} A block of size $3$ rotates its state on a sphere, an orbit of the rotation group. Decay and the write can move it to another orbit, such as the inner sphere. Rotations need not commute: $x$ then $z$ take $h_0$ to $h_2$, while $z$ then $x$ take it to $h_2'$.
\emph{Right:} For one column of the matrix state in Gated DeltaNet-2 \citep{hatamizadeh2026gdn2},
$A_t=\operatorname{Diag}(\alpha_t)-k_t(\alpha_t\odot\beta_t\odot k_t)^\top$ with unit key $k_t$, row decays $\alpha_t$ and erase gates $\beta_t$ in $(0,1)$: a diagonal decay matrix (grey) minus a rank-one erase term (orange) that fills all entries.}
\label{fig:intro_orbit}
\vspace{-14pt}%
\end{figure}

\begingroup\par  %
In \emph{state tracking} \citep{liu2023shortcuts}, a model updates a state with each token, however long the sequence.
Examples include a permutation after successive swaps, an automaton's state and a robot's pose.
In general the tokens generate a monoid. We focus on groups, where tokens name group elements and
the target at each step depends on their running product.

State-space models such as Mamba-2 and Mamba-3 \citep{dao2024transformers,lahoti2026mamba3} and the DeltaNet family
\citep{yang2024deltanet,siems2025deltaproduct,yang2025gateddelta} (Figure~\ref{fig:intro_orbit}, right) are
\emph{linear-recurrent}. Each layer is linear in its own state, $h_t=A_th_{t-1}+b_t$.
The \emph{transition} $A_t$ and \emph{write} $b_t$ depend on the tokens in a \emph{window} of bounded length,
or on just the current token in a \emph{token-local} layer. In a stack they may also depend on lower layers' outputs.
Many current state-space models, including Mamba-2 and Mamba-3, are \emph{diagonal-equivalent}. One change of basis
makes all transitions diagonal \citep{rochau2026diagonal}.

What constraints do the group and target impose on the transitions? Our main theorems bound
the number and sizes of diagonal blocks in a triangular form.
A stack \emph{decides} a finite group if its output identifies the running product with a uniform positive margin
after every nonempty word. Under boundedness and continuity assumptions, if each layer's transitions are
upper triangular in a common basis, only solvable groups can be decided at any depth.
This was known for complex-diagonal layers at finite precision \citep{shakerinava2026diagonal}.
A second limit concerns targets on which the effect of a token grows with the length, such as a turning robot's world-frame position:
a layer with transition norms at most one, as in Mamba-2 and Mamba-3, cannot track this position
with uniformly bounded error using a Lipschitz readout (Proposition~\ref{prop:world_frame}).

These results motivate \orbit{}, short for \emph{orthogonal rotation blocks in time}.
The layer arranges orthogonal blocks with decays in one level (\orbitO{}, Figure~\ref{fig:intro_orbit}, left)
or two coupled levels (\orbitT{}). A rotation moves the state along an orbit of the rotation group
(Figure~\ref{fig:intro_orbit}, middle). Decay and the write can move it to another orbit.

\paragraph{What was known.}
One layer with generalized Householder products as transitions can decide any finite group
\citep{grazzi2025negative}. Necessary conditions were known at logarithmic precision
\citep{merrill2024illusion} and at finite precision, where $d$ complex-diagonal layers decide exactly
the solvable groups of derived length at most $d$ \citep{shakerinava2026diagonal}.
Concurrent work treats one layer and restricted stacks in exact arithmetic
\citep{shikder2026symmetry,jia2026beyonddiagonal}. Section~\ref{sec:related} compares the results and their assumptions.

\paragraph{The cascade theorem.}
In exact arithmetic, a stack is \emph{continuous} if its reachable states form a bounded set and its updates and readout
are continuous on the closure of that set.

\par\endgroup

\begingroup\par  %

\smallskip\noindent\textbf{Cascade theorem (informal; Theorem~\ref{thm:cascade}).} \emph{For a finite group $G$, fix the diagonal block sizes $k_{i,1},\ldots,k_{i,m_i}$ for each of $d$ layers.
Require all transitions of layer $i$ to be block upper triangular in a common real basis (automatic for $m_i=1$).
There exists a continuous stack of this form that decides $G$ if and only if $G$ has a subgroup chain
$G=L_0\ge L_1\ge\cdots\ge L_d=1$ such that each \textup{stage} $i$ is a quotient of a finite subgroup of
$\mathrm O(k_{i,1})\times\cdots\times\mathrm O(k_{i,m_i})$. Stage $i$ is the permutation group induced by
left multiplication of $L_{i-1}$ on the cosets of $L_i$ in $L_{i-1}$.}

\smallskip
For sufficiency we adapt the classical coset construction \citep[see][Thm.~1.6]{praeger2006seminormal} to orthogonal blocks (Figure~\ref{fig:cascade_s5}).
The proof of necessity is new. For one layer, our assumptions neither imply nor follow from those of
concurrent work (Section~\ref{sec:related}). Each layer's block sizes constrain its stage
even if the lower layers have a continuum of states. If we drop either boundedness or continuity on the closure,
any finite group can be decided by one or two layers of dimension at most two (Section~\ref{sec:cascade_sec}).

\paragraph{Depth, block size and decay.}
Continuous stacks of $d$ layers whose transitions are upper triangular in one complex basis
decide exactly the finite solvable groups of derived length at most $d$
(Corollary~\ref{cor:cascade}(ii)). Layers with commuting transitions, among them the diagonal-equivalent Mamba-2 and Mamba-3, are a special case, so their stacks decide only such groups.
\citet{shikder2026symmetry} prove the criterion for commuting layers without writes and decay above layers with finitely many states and leave the case without this finiteness open (Section~\ref{sec:related}); the corollary settles it for continuous stacks. At any depth, real blocks of size at most two suffice only for solvable groups.
Deciding $A_5$ requires a block of size at least three (Corollary~\ref{cor:cascade}(iii)).
For $S_5$ the minimum in one layer is four, or five if the blocks are rotations in $\mathrm{SO}(k)$
(Corollary~\ref{cor:block_size}). In \emph{component form}, each transition is an orthogonal direct sum of
orthogonal blocks scaled by \emph{decays} in $[0,1]$. Components whose decay is at most $a<1$ at every
token can be omitted from the characterization of each stage. If all decays satisfy this bound, a single
layer with bounded writes and a Lipschitz readout can decide a nontrivial group with margin $\gamma$
only up to lengths of order $\log(1/\gamma)$ (Corollary~\ref{cor:cascade_decay}).

\paragraph{Transition levels.}
In the \emph{robot task}, each token specifies a bounded step in the robot's frame followed by a turn.
The \emph{home vector} points from the robot to its starting point in the robot's current frame.
The \emph{world-frame position} gives the robot's location in its initial frame.
A turn can change the direction of every subsequent step in the initial frame.
For a layer with transition norms at most one and a Lipschitz readout, the error in the world-frame position
therefore grows at least linearly with the number of steps on some words (Proposition~\ref{prop:world_frame}).
If one basis makes all transitions of a layer block upper
triangular with $m$ diagonal blocks, each with bounded products, the layer has $m$ \emph{transition levels} (triangular levels). A direct sum of orthogonal blocks forms one level. A level \emph{decays uniformly} if its block products shrink geometrically.
Suppose a token-local model with bounded transitions and uniformly Lipschitz readouts tracks an unbounded
target $f$ on a group with uniformly bounded error. In every such form, at least $\alpha'(f)+1$ levels
do not decay uniformly (Theorem~\ref{thm:levels}). The \emph{increment degree}
$\alpha'(f)$ measures how fast the effect of a fixed prefix on the target grows with the suffix length.
It is the supremum of the polynomial growth degrees over all prefixes. It equals zero for the home vector and one for the world-frame position.

For exact tracking, let $U_f$ be the span of the \emph{translates} $f(\,\cdot\,g)$ of $f$ and $U_f'$ the span of their differences from $f$.
The \emph{flag length} $\lambda(W)$ of a finite-dimensional invariant space $W$ is the minimum length of
a chain of invariant subspaces from $0$ to $W$ on whose successive quotients the translations are uniformly bounded (Definition~\ref{def:flag_length}).

\smallskip\noindent\textbf{Least number of levels (informal; Theorem~\ref{prop:exact_levels}).}
\emph{Suppose a token-local model with an affine state readout tracks a nonconstant target $f$ on a group exactly.
In every such form, at least $\lambda(U_f')$ levels do not decay uniformly. Without a write the lower bound is
$\lambda(U_f)$. When finite, both bounds are attained by trackers with orthogonal diagonal blocks. A write saves at most one level.}

\smallskip
With a write, such a tracker exists as a single layer with \orbitO{} transitions exactly when $\lambda(U_f')\le1$,
and with \orbitT{} transitions exactly when $\lambda(U_f')\le2$ (Corollary~\ref{cor:one_layer}).
The home vector has $\lambda(U_f')=1$ and the world-frame position $\lambda(U_f')=2$.
In \orbitT{}, one level stores the heading and the other the position. The coupling rotates each step by the
current heading and adds it to the position. Token-local layers in matrix form connected by token-local
linear maps admit a single-layer representation with as many levels as the original layers combined (Proposition~\ref{prop:depth}).

\par\endgroup

\begingroup\par  %
\paragraph{The layer and the experiments.}
The \orbit{} layer (Section~\ref{sec:orb}, Figure~\ref{fig:orb_layer}) uses the \emph{fold} to run \orbitO{} and \orbitT{} on the
\emph{scalar-decay scan} of \citet{rochau2026diagonal}.
The fold moves the prefix products of the transitions without decay into the read maps and their
inverses into the write maps, leaving a scalar recurrence. Mamba-3 uses it for commuting planar rotations.
\orbitO{} has rotation blocks of general size $k$ ($k\le8$ in our experiments), and \orbitT{} couples two levels of them through an input-dependent matrix; independent concurrent work uses quaternion rotations \citep{anonymous2026caracal,anonymous2026icosian}. For invertible transitions with one scalar decay,
square read and write factors can be uniformly bounded over all sequences if and only if the transitions
are scaled orthogonal or unitary in a common basis (Theorem~\ref{thm:exec}).
Up to scaling and basis, the orthogonal blocks of the cascade theorem are exactly the invertible transitions that the scan runs at every length with bounded amplification of errors in its operands;
on the triangular rows of \orbitT{} the factors can grow with the length, and we fold per chunk.
For general sequences we add several learned decays per head (Mamba-2 and Mamba-3 have one) and, as in Mamba-3, writes, gates, heads, normalization and the MIMO lift.

At length $16384$, one \orbitO{} layer trained without decay \emph{solved} $A_5$ and $S_5$ (at least $95\%$ of test words correct at every position) in all five seeds
at each tested rotation block size at or above the one-layer minimum ($k=3$ for $A_5$, $k=5$ for $S_5$),
and in no seed at smaller tested sizes (Table~\ref{tab:exp_groups_element}).
At length $4096$, neither jointly trained two-layer \orbitO{} stack, for $S_5$ or for $A_4$, met the criterion in any seed (Section~\ref{sec:exp_depth}).
At the same length, both \orbit{} variants achieved relative error below $0.05$ on the home vector in all five seeds;
on the world-frame position, \orbitT{} did in all five seeds and \orbitO{} in none (Table~\ref{tab:exp_se}).

In $250$M- and $500$M-parameter language models, \orbitO{} with commuting rotation blocks and the MIMO lift
had the lowest test loss and the highest zero-shot mean against Mamba-3, Gated DeltaNet-2, a Transformer and, at $250$M, Mamba-2; the Transformer had the highest retrieval mean.
Without the lift, non-commuting blocks of size $4$ did not lower test loss relative to size $2$, and their zero-shot and retrieval means were within one point
(one seed per row, Table~\ref{tab:exp_lm}). Code: \codeurl.
\par\endgroup

\section{Setting}\label{sec:background}
\label{sec:continuous}\label{sec:system_types}

\subsection{State-Space Models}\label{sec:setting}
\begingroup\par  %

We use the framework of \citet{rochau2026diagonal} and restate what is used.
Tokens lie in a nonempty set $\mathcal X\subseteq\R^q$, and $\mathbb F\in\{\R,\C\}$ is
the state field. A \emph{word} is a finite sequence of tokens, written
$x_1\cdots x_t$; $\mathcal X^m$ is the set of words of length
$m$, and $\mathcal X^*=\bigcup_{m\ge0}\mathcal X^m$ includes the empty word $\emptyset$. For $\ell\ge1$,
$\mathcal W_\ell=\bigcup_{m=1}^{\ell}\mathcal X^m$, and the \emph{window} at step $t$ is
$x_{t;\ell}=(x_{\max(1,t-\ell+1)},\ldots,x_t)\in\mathcal W_\ell$.

\begin{definition}
\label{def:stok}
A \emph{state-space model} $\Sigma$ over $\mathbb F$ with state space
$\mathbb F^S$ and \emph{window bound} $\ell$
\citep[Def.~4]{rochau2026diagonal} consists of maps
\[
 A:\mathcal W_\ell\to\mathbb F^{S\times S},\qquad
 b:\mathcal W_\ell\to\mathbb F^S,\qquad
 \psi:\mathcal W_\ell\times\mathbb F^S\to\R^O
\]
and an initial state $h_0\in\mathbb F^S$. For tokens
$x_t\in\mathcal X\subseteq\R^q$, its states $h_t\in\mathbb F^S$
and outputs $y_t\in\R^O$ satisfy
\begin{equation}
 h_t=A(x_{t;\ell})h_{t-1}+b(x_{t;\ell}),\qquad y_t=\psi(x_{t;\ell},h_t).
 \label{eq:p1_general}
\end{equation}
Its \emph{realized transition family} is
$\mathcal A_\Sigma=A(\mathcal W_\ell)$. It is \emph{token-local} if its maps
depend only on the current token, so that window bound $\ell=1$ suffices
and $\mathcal A_\Sigma=A(\mathcal X)$.
\end{definition}

We write $\mathcal S^{\mathbb F}(\ell,S)$ for the class of these models.
Most results use the general form~\eqref{eq:p1_general}; those that need a readout affine in the state use, with
$A_t=A(x_{t;\ell})$ and similarly for the other coefficient maps, the \emph{matrix form}: a
\emph{preprocessing map} $\varphi:\mathcal W_\ell\to\R^R$, such as a short convolution followed by a nonlinearity,
gives the drive $u_t=\varphi(x_{t;\ell})\in\R^R$, and $B_t\in\mathbb F^{S\times R}$, $C_t\in\mathbb F^{S\times O}$ and
$D_t\in\R^{O\times R}$ give
\begin{equation}
 h_t=A_t h_{t-1}+B_tu_t,\qquad y_t=\operatorname{Re}(C_t^*h_t)+D_tu_t .
 \label{eq:p2_recurrence}
\end{equation}
For each window this readout is affine in the state, with offset $D_tu_t$ ($\operatorname{Re}$ is the identity over
$\R$); we call it an \emph{affine state readout}.
For token-local transitions write $A(w)=A(x_t)\cdots A(x_1)$ for $w=x_1\cdots x_t$ and $A(\emptyset)=I$: later tokens act
on the left; initial states carry the index $0$.

\emph{Complex models.} For $v\in\C^n$ let $r(v)=(\operatorname{Re}v_1,\operatorname{Im}v_1,\ldots,\operatorname{Re}v_n,\operatorname{Im}v_n)\in\R^{2n}$,
and for $A\in\C^{n\times n}$ let $\iota(A)\in\R^{2n\times2n}$ be the matrix of $v\mapsto Av$ in these coordinates: it replaces
each entry $a$ by the block $\bigl(\begin{smallmatrix}\operatorname{Re}a&-\operatorname{Im}a\\\operatorname{Im}a&\operatorname{Re}a\end{smallmatrix}\bigr)$,
so $\iota(e^{i\phi})$ is the planar rotation through $\phi$.
The \emph{realification} of a model over $\C$ has state $r(h_t)$, transitions $\iota(A_t)$, write
$r(b_t)$ and the same readout, taken through $r$, so it has the same outputs.
The map $r$ preserves Euclidean norms, and $\iota$ is multiplicative and preserves spectral norms.
Also $\det\iota(A)=\abs{\det A}^2$.
One invertible $T\in\C^{2n\times2n}$ gives $T^{-1}\iota(A)T=\operatorname{diag}(A,\overline
A)$ for all $A$.
In~\eqref{eq:p2_recurrence} the linear part of the readout is real-linear: $\operatorname{Re}(C^*h)=r(C)^\top r(h)$, where $r$ acts on each column of $C$.

\emph{Affine maps.} The affine map $v\mapsto Bv+\beta$ of $\mathbb F^n$ can be written as the matrix
\[
 H(B,\beta)=\begin{pmatrix}B&\beta\\0&1\end{pmatrix}\in\mathbb F^{(n+1)\times(n+1)},
\]
which maps $(v,1)$ to $(Bv+\beta,1)$; so $H(B_2,\beta_2)H(B_1,\beta_1)=H(B_2B_1,B_2\beta_1+\beta_2)$ is the matrix of the
composition. Thus $H$ is an isomorphism of the monoid of affine maps of $\mathbb F^n$ onto the matrices with last row
$(0,\ldots,0,1)$, and its entries are the coefficients $B,\beta$, so statements about one carry over to the other.

\paragraph{Notation.}
$A^*$ is the (conjugate) transpose, $\mathrm{GL}(n,\mathbb F)$ the group of invertible $n\times n$ matrices,
$\mathrm U(n,\mathbb F)=\{A\in\mathbb F^{n\times n}:A^*A=I\}$ the group of isometries of $\mathbb F^n$, with
$\mathrm U(n,\R)=\mathrm O(n)$ and $\mathrm U(n,\C)=\mathrm U(n)$, and $\mathrm{SO}(n)$ the members of $\mathrm O(n)$
of determinant one. For $k_1+\cdots+k_m=n$, $\Tri(k_1,\ldots,k_m)$ is the group of real block upper-triangular
$n\times n$ matrices whose diagonal blocks, of sizes $k_1,\ldots,k_m$, lie in $\mathrm O(k_1),\ldots,\mathrm O(k_m)$;
$m$ is its number of \emph{levels} (a diagonal block may itself be a direct sum of orthogonal blocks; these add no levels), $\Tri(n)=\mathrm O(n)$, and $\Tri^+(k_1,\ldots,k_m)$ consists of the members whose
diagonal blocks have determinant one. We identify $\prod_j\mathrm O(k_j)$ with the group of block diagonal matrices
$\operatorname{diag}(U_1,\ldots,U_m)$, $U_j\in\mathrm O(k_j)$, a subgroup of $\mathrm O(n)$; likewise for $\mathrm{SO}$ and $\mathrm U$. $\norm\cdot$ is the Euclidean norm on vectors and the induced spectral norm on
matrices, $\kappa_2$ the spectral condition number, and
$\mathcal R(\theta)=\bigl(\begin{smallmatrix}\cos\theta&-\sin\theta\\\sin\theta&\cos\theta\end{smallmatrix}\bigr)$
the planar rotation through $\theta$. Vectors are columns, and for vectors $v_j\in\mathbb F^{n_j}$ the tuple
$(v_1,\ldots,v_k)$ is the vector of $\mathbb F^{n_1+\cdots+n_k}$ with the entries of $v_1,\ldots,v_k$ in this order.

\begin{definition}[Component form]
\label{def:head}
A model with state space $\R^S$ is in \emph{component form} if there is one orthogonal decomposition
$\R^S=\bigoplus_\eta\R^{k_\eta}$, independent of input and step, such that every transition is
$\operatorname{diag}(a_\eta U_\eta)_\eta$ with $a_\eta\in[0,1]$ and $U_\eta\in\mathrm O(k_\eta)$. Each summand $\eta$, with its
\emph{decay} $a_\eta$ and its matrix $U_\eta$, is a \emph{component}; it \emph{decays} at a step where its decay is below
one, and is \emph{without decay} where it is one.
\end{definition}
The form constrains only the transitions: on each component, every transition is a scalar times an orthogonal matrix.
Writes, readouts and the practical split of a state into heads and channels play no role, and complex models enter
through their realification.

\label{sec:classification}

\begin{definition}[Diagonal- and triangular-equivalent models]
\label{def:dtok}
Let $\Sigma\in\mathcal S^{\mathbb F}(\ell,S)$; a real recurrence is classified over $\C$ through its complexification.
\begin{enumerate}
\item[\textnormal{(i)}] $\Sigma$ is \emph{diagonal-equivalent over $\mathbb F$}, in the class $\mathcal D^{\mathbb F}(\ell,S)$ of
  \citet{rochau2026diagonal}, if one $T\in\mathrm{GL}(S,\mathbb F)$, independent of input and step, makes $T^{-1}AT$
  diagonal for every $A\in\mathcal A_\Sigma$.
\item[\textnormal{(ii)}] $\Sigma$ is \emph{triangular-equivalent}, in the class $\mathcal T(\ell,S)$, if one
  $T\in\mathrm{GL}(S,\C)$, independent of input and step, makes $T^{-1}AT$ upper triangular for every $A\in\mathcal A_\Sigma$.
  As diagonal matrices are upper triangular, $\mathcal D^{\R}(\ell,S)\cup\mathcal D^{\C}(\ell,S)\subseteq\mathcal T(\ell,S)$,
  strictly for $S\ge2$.
\end{enumerate}
\end{definition}
With such a $T$, the states $g_t=T^{-1}h_t$ satisfy $g_t=(T^{-1}A_tT)g_{t-1}+T^{-1}b_t$, and $\psi(x_{t;\ell},Tg_t)$ gives the
same outputs: $\Sigma$ behaves exactly as a diagonal, respectively triangular, model, with its states up to $T$. By
\citet[Thm.~8]{rochau2026diagonal}, (i) is equivalent to pairwise commutation and diagonalizability over $\mathbb F$, for
every window bound. Orthogonal transitions, also scaled, are in $\mathcal T$ only if they commute pairwise: for
$T=QR$ with $Q$ unitary and $R$ upper triangular, $Q^*AQ=R\,(T^{-1}AT)\,R^{-1}$ is upper triangular and a scalar times a
unitary matrix, hence diagonal. So non-commuting rotations are outside $\mathcal T$.

\par\endgroup

\subsection{Growth of Transition Products}
\label{sec:structure}
\label{sec:orb_canonical}
\label{sec:invertible}
\label{sec:polybounded}
\label{sec:growth}
\begingroup\par  %

\begin{definition}[Monoids]
\label{def:monoid_gen}
A \emph{monoid} $M$ is a set with an associative product and an identity element $1$; its \emph{units}, the $m$ with
$mm'=m'm=1$ for some $m'\in M$, form its \emph{group of units} $M^\times$. A set $\mathcal F$ of $n\times n$ matrices
\emph{generates} the monoid $\langle\mathcal F\rangle$ of all finite products of members of $\mathcal F$, including the
empty product $I$.
\end{definition}

\begin{theorem}
\label{thm:bounded}
\label{thm:orb_canonical}
\label{cor:orb_conditioning}
Let $\mathcal F\subseteq\mathrm{GL}(n,\mathbb F)$ and
$\mathcal M=\langle\mathcal F\rangle$.
\begin{enumerate}
\item[\textnormal{(i)}] There are $0<c\le C$ with
  $c\norm v\le\norm{Sv}\le C\norm v$ for all $S\in\mathcal M$ and
  $v\in\mathbb F^n$ if and only if there is $T\in\mathrm{GL}(n,\mathbb F)$
  with $T^{-1}\mathcal FT\subseteq\mathrm U(n,\mathbb F)$. Then $T$ can be chosen
  with $\kappa_2(T)\le C/c$.
\item[\textnormal{(ii)}] The condition numbers $\kappa_2(S)$, $S\in\mathcal M$,
  are uniformly bounded if and only if there is $T\in\mathrm{GL}(n,\mathbb F)$ such that, with
  $a(A)=|\det A|^{1/n}$,
  \[
   U(A):=a(A)^{-1}\,T^{-1}AT\in\mathrm U(n,\mathbb F)\qquad\text{for every }A\in\mathcal F .
  \]
  Over $\R$, if every $\det A>0$, then $U(A)\in\mathrm{SO}(n)$.
\end{enumerate}
\end{theorem}
\begin{proof}
See Appendix~\ref{app:proofs_structure}.
\end{proof}

For groups, part~(i) without the constant is classical
\citep[Thm.~3.6]{deutsch1974bounded}; the proof in Appendix~\ref{app:proofs_structure} reduces monoids to groups, giving
the constant.

\begin{definition}
\label{def:growth}
Let $\mathcal F$ be a nonempty set of $n\times n$ matrices. If $\mathcal F$ is bounded, put for $t\ge1$
\[
 N_t(\mathcal F)=\sup\{\norm{A_t\cdots A_1}:A_1,\ldots,A_t\in\mathcal F\}.
\]
$\mathcal F$ is \emph{polynomially bounded} if there are $d\ge0$ and a constant $C\ge0$, which may depend on $d$, with
$N_t(\mathcal F)\le C(1+t)^d$ for all $t$; its \emph{growth exponent} is the infimum of such $d$. Bounded or not,
$\mathcal F$ has \emph{$m$ levels with bounded diagonal products} if there is $T\in\mathrm{GL}(n,\mathbb F)$ such that every
$T^{-1}AT$, $A\in\mathcal F$, is block upper-triangular with $m$ diagonal blocks of sizes $k_1,\ldots,k_m$, the same for all $A$, and for each $i=1,\ldots,m$ the products
of finitely many $i$-th diagonal blocks of such matrices are bounded in norm.
\end{definition}

\begin{lemma}[Growth bound]
\label{lem:growth_bound}
\label{thm:polybounded}
\label{thm:polygroup}
Let $\mathcal F\subset\mathbb F^{n\times n}$ be bounded with $m$ levels with bounded diagonal products. Then there is $C$ with
\[
 N_t(\mathcal F)\le C(1+t)^{m-1}\qquad(t\ge1),
\]
so $\mathcal F$ is polynomially bounded with growth exponent at most $m-1$. This holds in particular if
$T^{-1}\mathcal FT\subseteq\Tri(k_1,\ldots,k_m)$ for some $T$.
\end{lemma}
\begin{proof}
See Appendix~\ref{app:proofs_structure}.
\end{proof}

For a compact family with joint spectral radius one in block triangular form with $r$ irreducible diagonal blocks, the
largest norm of a product of $t$ members is $O(t^{r-1})$ (see \citealp[Sec.~2]{protasov2015resonance}, and the
references there).
Lemma~\ref{lem:growth_bound} is this bound with bounded diagonal products in place of irreducibility, with explicit
constants.

\par\endgroup
\subsection{The \orbit{} Transitions}
\label{sec:orb_transitions}
\label{sec:orb_chart}
\begingroup\par  %

The \orbit{} transitions are built from rotations learned from the tokens: a token gives unconstrained parameters,
and a chart maps them into $\mathrm{SO}(k)$. For $\theta\in\R^{k(k-1)/2}$ let
$\operatorname{skew}(\theta)=\sum_{i<j}\theta_{ij}(E_{ij}-E_{ji})$, with $E_{ij}$ the matrix units, be the real
skew-symmetric matrix with entries $\theta_{ij}$ above the diagonal, and, for $s\in\{0,1,2,\ldots\}$,
\begin{equation}
 \operatorname{Cay}_s(X)=\bigl[(I-2^{-s-1}X)^{-1}(I+2^{-s-1}X)\bigr]^{2^s}.
 \label{eq:sq_cayley}
\end{equation}
The \emph{chart} is $\theta\mapsto\operatorname{Cay}_s(\operatorname{skew}(\theta))$. The Cayley transform of
$2^{-s-1}X$ agrees with $e^{X/2^s}$ to second order, so its $2^s$-th power approximates $e^X$ for small $X$ (scaling and squaring;
\citealp[Sec.~10.3]{higham2008functions}). The layer uses $s=2$.

\begin{lemma}
\label{lem:cayley_chart}
\label{prop:orbit_groups}%
Let $s\in\{0,1,2,\ldots\}$, $k\ge2$ and $X=\operatorname{skew}(\theta)$. Then
$I-2^{-s-1}X$ is invertible, $\operatorname{Cay}_s(X)\in\mathrm{SO}(k)$, and
the chart is onto $\mathrm{SO}(k)$ if and only if $s\ge1$.
\end{lemma}
\begin{proof}
See Appendix~\ref{app:proofs_layer}.
\end{proof}

\begin{definition}
\label{def:orbit_classes}
\label{def:orbittri}
Let $N\ge1$ and $s\ge1$. An \emph{\orbit{} transition} with $N$ real \emph{rows}, the coordinates of the state, on $\R^N$ or, for $\mathbb F=\C$, on
$\C^{N/2}$ through $\iota$, is $A=aU$ with one \emph{shared decay} $a\in[0,1]$, or $A=\operatorname{blockdiag}_j(a^{(j)}V^{(j)})$
with \emph{one decay per block}, $a^{(j)}\in[0,1]$, where $U=\operatorname{blockdiag}_jV^{(j)}$ is in one of two classes;
the first is the case where all $a^{(j)}$ agree. The classes are:
\begin{enumerate}
\item[\textnormal{(O)}] the \emph{orthogonal class}, \orbitO{}, with a block size $k$, $k\mid N$ over $\R$ and $2k\mid N$ over $\C$:
  blocks
  \begin{equation}
   V^{(j)}=\begin{cases}Q^{(j)}\in\mathrm{SO}(k)&\text{if }\mathbb F=\R\text{ (orthogonal type)},\\
   Q^{(j)}\Lambda(\phi^{(j)})\in\mathrm U(k)&\text{if }\mathbb F=\C\text{ (unitary type)},\end{cases}
   \label{eq:orb_blocks}
  \end{equation}
  with $Q^{(j)}=\operatorname{Cay}_s(\operatorname{skew}(\theta^{(j)}))\in\mathrm{SO}(k)$ for angles $\theta^{(j)}\in\R^{k(k-1)/2}$, phases $\phi^{(j)}\in\R^k$ and
  $\Lambda(\phi)=\operatorname{diag}(e^{i\phi_1},\ldots,e^{i\phi_k})$. A block of the unitary type has $k$ complex rows,
  that is, $2k$ real rows, and enters the real state as $\iota(Q\Lambda(\phi))=\iota(Q)\,\iota(\Lambda(\phi))\in\mathrm{SO}(2k)$,
  which rotates each pair $(\operatorname{Re}z_j,\operatorname{Im}z_j)$ by $\phi_j$ and then applies $Q$ to both parts;
\item[\textnormal{(T)}] the \emph{triangular class}, \orbitT{}, with $\mathbb F=\R$, two
  levels $k_1,k_2\ge1$ and a block size $k=k_1+k_2$ with $k\mid N$:
  blocks
  \begin{equation}
   V^{(j)}=\begin{pmatrix}Q_1^{(j)}&X^{(j)}\\0&Q_2^{(j)}\end{pmatrix}\in\Tri^+(k_1,k_2),
   \qquad Q_i^{(j)}=\operatorname{Cay}_s\bigl(\operatorname{skew}(\theta^{(i,j)})\bigr)\in\mathrm{SO}(k_i),
   \label{eq:orb_tri_blocks}
  \end{equation}
  angles $\theta^{(i,j)}\in\R^{k_i(k_i-1)/2}$, $Q_i^{(j)}=1$ if $k_i=1$, and arbitrary couplings $X^{(j)}\in\R^{k_1\times k_2}$.
\end{enumerate}
\end{definition}

With orthogonal or unitary blocks (unitary ones realified), \orbit{} transitions are in component form
(Definition~\ref{def:head}), one component per block; on the rows that share one decay $a>0$ they have the form of
Theorem~\ref{thm:bounded}(ii), and $a=0$ resets these rows. Products of \orbitT{} transitions grow at most linearly
(Lemma~\ref{lem:growth_bound}) when the couplings are bounded.
Blocks
with $Q=I$, the \emph{phase-only} blocks, are diagonal over $\C$, and orthogonal-type blocks of size one, the
\emph{plain rows}, are diagonal over $\R$. By Section~\ref{sec:setting}, a family of \orbitO{} transitions lies in $\mathcal T$, and then in
$\mathcal D^{\C}$, exactly when it commutes; it can leave both with blocks of size $k\ge3$ (unitary type: $k\ge2$ complex
rows). A family of \orbitT{} transitions lies in $\mathcal T$ exactly when, for each block $j$ and level $i$, the diagonal blocks
$a^{(j)}Q_i^{(j)}$ of its values commute pairwise: triangularizability passes to invariant subspaces and quotients and
back, and these blocks are scaled orthogonal (Section~\ref{sec:setting}). It lies in $\mathcal D^{\mathbb F}$ only if its
values commute, which the couplings can break, and even commuting values can leave $\mathcal D^{\mathbb F}$: for $k_1=k_2=1$ the shears
$\bigl(\begin{smallmatrix}1&x\\0&1\end{smallmatrix}\bigr)$, $x\ne0$, commute and are not diagonalizable.
\par\endgroup

\section{Deciding Finite Groups}
\label{sec:expressivity}
\label{sec:exp_tracking}
\label{sec:structure_tracking}
\label{sec:tasks}
\label{sec:exp_width}

\begingroup\par  %

Models in this section and in Section~\ref{sec:exp_tri} are real: a complex model is realified (Section~\ref{sec:setting}),
and sizes count real rows unless complex rows are named. In the coordinates $r$, a complex block triangular form with
diagonal blocks of sizes $k_1,\ldots,k_m$ is a real one with diagonal blocks of sizes $2k_1,\ldots,2k_m$; so a real
block size $k$ forced for real models (Theorem~\ref{thm:cascade}(ii), Corollary~\ref{cor:block_size}) forces at least
$\lceil k/2\rceil$ complex rows, a bound that need not be sharp.

\par\endgroup
\subsection{Tasks}
\label{sec:tasks_sub}

\begingroup\par  %
State tracking is the simulation of a semiautomaton
\citep[Sec.~2]{liu2023shortcuts} or a word problem on a monoid
\citep[Sec.~3.1]{merrill2024illusion}: each token performs a map of a
state set, and these maps generate a monoid (Definition~\ref{def:monoid_gen}).

\begin{definition}
\label{def:group_tracking}
A \emph{task} $(M,\pi,f)$ consists of a monoid $M$, its \emph{transition
monoid}; a surjective map $\pi:\mathcal X^*\to M$ with $\pi(\emptyset)=1$ and $\pi(wv)=\pi(v)\pi(w)$; and a map
$f:M\to V$; $f\circ\pi$ is the \emph{target}. A token $x$ is \emph{reversible} if $\pi(x)$ lies in the group of
units $M^\times$. A \emph{model} here is a state-space model (Definition~\ref{def:stok}) or a stack of such layers
(Section~\ref{sec:cascade_sec}). For a nonempty word $w=x_1\cdots x_t$, $y(w)\in\R^O$ is its output at the final step and
$h(w)$ its state there (for a stack, the states of all layers), started from its initial state, and $h(\emptyset)$ is the
initial state.
\begin{enumerate}
\item[\textnormal{(i)}] \emph{Tracking a value.} For $V=\R^O$ and $\varepsilon\ge0$, it
  \emph{$\varepsilon$-tracks} $(M,\pi,f)$ if
  $\norm{y(w)-f(\pi(w))}\le\varepsilon$ for every nonempty word $w$.
\item[\textnormal{(ii)}] \emph{Decision readout.} For pairwise disjoint sets $D_v\subseteq\R^O$,
  $v\in V$, and $\gamma>0$, it \emph{$\gamma$-decides} $(M,\pi,f)$
  through $(D_v)$ if the open ball of radius $\gamma$ about $y(w)$ lies in
  $D_{f(\pi(w))}$ for every nonempty word $w$; it \emph{$\gamma$-decides} $(M,\pi,f)$ if it does so through some
  such sets.
\end{enumerate}
\end{definition}

When $M$ is finite and
$f$ is the identity, the standard decision readout is the argmax of $|M|$
scores: take $O=|M|$, index the output coordinates by the elements of $M$,
so that $y(w)_m$ is the score of $m$, and use the convex regions
$D_m=\{y\in\R^O:y_m>y_{m'}\ \forall m'\ne m\}$. For $|M|\ge2$, a \emph{score
margin} $y(w)_{\pi(w)}-\max_{m\ne\pi(w)}y(w)_m\ge\sigma>0$ gives the margin
$\gamma=\sigma/\sqrt2$, since a perturbation of norm $r$ changes a difference of
two coordinates by at most $\sqrt2\,r$.

\paragraph{Finite groups.}
In the \emph{word problem} of a finite group $G$, each token names an element of a generating set of $G$ (in our
experiments, of all of $G$), $\pi$ maps it to that element, so $M=G$, and the target is the running product $\pi(w)$,
decided among the elements of $G$ ($f=\mathrm{id}$), as by the argmax of linear scores; every token is reversible. A model
\emph{decides} the word problem if it $\gamma$-decides it for some $\gamma>0$. The running example is $S_5$, the $120$
permutations of five objects, with its subgroup $A_5$ of the $60$ even permutations, the smallest non-solvable group.

\label{def:classifier_head}%

\par\endgroup

\subsection{Stacks and the Cascade Theorem}
\label{sec:cascade_sec}
\begingroup\par  %

A \emph{stack} of $d$ \emph{linear-recurrent layers}, each a state-space recurrence that is linear in its own state,
has states $h_{i,t}\in\R^{S_i}$ and outputs $y_{i,t}\in\R^{O_i}$, $i=1,\ldots,d$, with
\begin{equation}
 h_{i,t}=A_i(y_{i-1,t})\,h_{i,t-1}+b_i(y_{i-1,t}),\qquad y_{i,t}=\psi_i(y_{i-1,t},h_{i,t}),\qquad y_{0,t}=x_t ,
 \label{eq:stack}
\end{equation}
and output $y(x_1\cdots x_t)=y_{d,t}$: each layer is linear in its own state, and its transition, write and output
depend on the token and on the layers below through arbitrary maps, but not on its own previous output. Everything
between two such layers, such as normalization, MLPs and residual connections, is part of the maps $\psi_i$; below,
``layer'' is short for linear-recurrent layer. The \emph{state} of the stack after a word $w=x_1\cdots x_t$ is
$h(w)=(h_{1,t},\ldots,h_{d,t})$, the layer states read as one vector of $\R^S$, $S=S_1+\cdots+S_d$, and $h(\emptyset)=(h_{1,0},\ldots,h_{d,0})$ is the initial state. For a token $x$, $F_x$ is the map that
takes the state before $x$ to the state after it: $F_x(h_1,\ldots,h_d)$ is the tuple of new states that~\eqref{eq:stack}
computes, layer by layer from $i=1$, from $x_t=x$ and the old states $h_{i,t-1}=h_i$, so that $h(wx)=F_x(h(w))$
for every word $w$. For a word $u=x_1\cdots x_t$ put $F_u=F_{x_t}\circ\cdots\circ F_{x_1}$, and $F_\emptyset=\mathrm{id}$;
then $h(wu)=F_u(h(w))$ and $F_{wu}=F_u\circ F_w$, so the maps $F_u$ form a monoid under composition. In the same way~\eqref{eq:stack} gives a map $\Psi$ with $y(w)=\Psi(x_t,h(w))$. These are maps $F_x:\R^S\to\R^S$ and
$\Psi:\mathcal X\times\R^S\to\R^{O_d}$, defined where the maps of~\eqref{eq:stack} are; $\mathcal H=\{h(w):w\in\mathcal X^*\}$
is the set of reached states.

\emph{Windows.} A stack has \emph{window bound} $\ell\ge1$ if in~\eqref{eq:stack} the maps $A_i$, $b_i$ and $\psi_i$ of every layer take, in place of $y_{i-1,t}$, the window $y_{i-1,t;\ell}$ of the outputs below, formed as $x_{t;\ell}$ in Section~\ref{sec:setting}; every layer is then a model~\eqref{eq:p1_general} of window bound $\ell$ with the outputs below as tokens, and for $\ell=1$ this is~\eqref{eq:stack}. For $\ell\ge2$ the stack is \emph{windowed}, and its state $h(w)$, its maps $F_x$ and $\Psi$ and its set $\mathcal H$ are those of its unfolded stack (Remark~\ref{rem:unfold}), a stack of $2d$ layers of the form~\eqref{eq:stack} with the same outputs. From here on a stack has any window bound unless one is named.

\begin{remark}[Unfolded stack]
\label{rem:unfold}
Let a windowed stack have $d$ layers and window bound $\ell$; put $O_0=q$. Its \emph{unfolded stack} has $2d$ layers of the form~\eqref{eq:stack}, with states in $\R^{\ell(1+O_{i-1})}$ for layer $2i-1$ and in $\R^{S_i}$ for layer $2i$. Layer $2i-1$ stores the window in $\ell$ slots $z_{i,t}^1,\ldots,z_{i,t}^\ell\in\R^{1+O_{i-1}}$, with $z_{i,0}=0$ and $z_{i,t}=((1,y_{i-1,t}),z_{i,t-1}^1,\ldots,z_{i,t-1}^{\ell-1})$: its transition is the constant shift of the slots, which drops the last, its write puts $(1,y_{i-1,t})$ into the first, and its output is $z_{i,t}$. So after step $t$ the first $\min(t,\ell)$ slots hold the entries of $y_{i-1,t;\ell}$, newest first and each behind an entry $1$, and the other slots are zero. Layer $2i$ is layer $i$, with its state, its initial state and its maps $A_i$, $b_i$, $\psi_i$, applied to the window that $z_{i,t}$ holds. By Definition~\ref{def:stok} these maps are defined on the windows of every length $m\le\ell$, and the lengths $m<\ell$ occur only at the steps $t<\ell$; the entries $1$ tell which length is present, which zeros alone would not, as an output may be zero. (At $z_{i,t}=0$, before the first token, the maps take any fixed values.) By induction on $t$ and $i$, layer $2i$ has the states and outputs of layer $i$, so the unfolded stack has the outputs of the given stack.
\end{remark}

\begin{definition}[Continuous stack]
\label{def:continuous_stack}
A stack is \emph{continuous} if $\mathcal H$ is bounded and, for every token $x$, the maps $F_x$ and $\Psi(x,\cdot)$ are
defined and continuous on the closure $\overline{\mathcal H}$. The \emph{values of $A_i$} are its values at the arguments
that arise in computing $F_x(h)$, for tokens $x$ and $h\in\overline{\mathcal H}$.
\end{definition}

For window bound $1$, the argument of $A_i$ is the output $y_{i-1,t}$ of the layer below. If $\mathcal H$ is bounded, continuity holds when all $A_i$, $b_i$ and $\psi_i$ are continuous on the closures of the sets of their arguments. For a windowed stack the arguments are the windows, for $\psi_i$ together with the state, and the closures are taken in Euclidean space for each window length separately. The added layers $2i-1$ have continuous updates and outputs, but they store the windows as part of the state. So bounded $\mathcal H$ requires bounded tokens, and continuity on $\overline{\mathcal H}$ is also asked in the stored tokens: for $F_x$ in the earlier ones, for $\Psi(x,\cdot)$ in all of them. For a finite token set the stored tokens form a finite set, and these two requirements on the tokens are void; boundedness and continuity of the stack remain hypotheses. The token
set $\mathcal X$ may be infinite: no proof in Appendix~\ref{app:cascade_thm} uses its finiteness. The stack is in
\emph{component form} if every layer is in component form (Definition~\ref{def:head}) for all values of $A_i$, with components
$\eta$ of sizes $k_{i,\eta}$, decays $a_\eta$ and matrices $U_\eta\in\mathrm O(k_{i,\eta})$.

\paragraph{The group theory in the statement.}
A \emph{subgroup} $L\le G$ is a nonempty subset closed under products and inverses, and a \emph{chain}
$G=L_0\ge L_1\ge\cdots\ge L_d=1$ is a decreasing sequence of subgroups that ends at the trivial group $1$. For
$L'\le L$, the \emph{cosets} $aL'=\{a\ell:\ell\in L'\}$, $a\in L$, cut $L$ into pieces of equal size; $L/L'$ denotes the set of
these cosets. If $L'$ is \emph{normal} in $L$, $L'\trianglelefteq L$, that is $aL'a^{-1}=L'$ for all $a\in L$, then $L/L'$
is a group, with $(aL')(bL')=abL'$; otherwise it is only a set. Left multiplication by $s\in L$ permutes the cosets,
$aL'\mapsto saL'$; $P(L,L')$ is the group of these permutations. It is a group for every $L'$, and it is isomorphic to
$L/L'$ when $L'$ is normal, in general to $L/N$ for the largest subgroup $N\le L'$ that is normal in $L$; so the
statement uses $P(L,L')$ where one would like to use the quotient $L/L'$. A
\emph{quotient} of a group is its image under a homomorphism; the action on the cosets is one, so $P(L,L')$ is a quotient of $L$. That ``$P$ is a
quotient of a finite subgroup of $\mathrm O(S)$'' means that some finite group of orthogonal $S\times S$ matrices maps
homomorphically onto $P$; the matrices may distinguish more elements than $P$ does. The \emph{stage} of layer $i$
is $P(L_{i-1},L_i)$. For the chain $S_5>A_5>1$ the stages are $P(S_5,A_5)\cong\mathbb Z_2$, the image of
$\mathrm O(1)=\{\pm1\}$, and $P(A_5,1)\cong A_5$, the rotation group of the icosahedron in $\mathrm{SO}(3)$.

\begin{theorem}[Cascade theorem]
\label{thm:cascade}
Let $G$ be a finite group with $\pi$ onto $G$ on words, and let $S_1,\ldots,S_d\ge1$.
\begin{enumerate}
\item[\textnormal{(i)}] \emph{Necessity.} If a continuous stack of $d$ linear-recurrent layers (of any window bound) with states in $\R^{S_1},\ldots,\R^{S_d}$ $\gamma$-decides $(G,\pi,\mathrm{id})$ for some $\gamma>0$, there is a chain of subgroups
  \[
   G=L_0\ge L_1\ge\cdots\ge L_d=1
  \]
  such that, for every $i$, the group $P(L_{i-1},L_i)$ is a quotient of a finite subgroup of $\mathrm O(S_i)$.
\item[\textnormal{(ii)}] \emph{Blocks.} Call a layer $i$ \emph{block triangular} with sizes $k_{i,1},\ldots,k_{i,m}$ if some $T_i\in\mathrm{GL}(S_i,\R)$ makes every value of $T_i^{-1}A_iT_i$ block upper triangular with diagonal blocks of these sizes. The chain in~(i) can be chosen such that, in addition, the following holds.
  \begin{itemize}\setlength{\itemsep}{0pt}\setlength{\topsep}{1pt}
  \item For every layer $i$ that is block triangular, $P(L_{i-1},L_i)$ is a quotient of a finite subgroup of $\prod_j\mathrm O(k_{i,j})$.
  \item It is a quotient of a finite subgroup of $\prod_j\mathrm{SO}(k_{i,j})$ if, in addition, the diagonal blocks of all values have nonnegative determinant.
  \end{itemize}
\item[\textnormal{(iii)}] \emph{Sufficiency.} Conversely, let $G=L_0\ge\cdots\ge L_d=1$ be a chain of subgroups, and for every $i$ let $F_i\le\mathrm O(S_i)$ be a finite group with a homomorphism onto $P(L_{i-1},L_i)$. Then some continuous stack of $d$ linear-recurrent layers with $A_i$ taking values in $F_i$, $b_i=0$ and finitely many states $\gamma$-decides $(G,\pi,\mathrm{id})$ for some $\gamma>0$. The stack is in component form without decay: one component of size $S_i$ in layer~$i$, or components of sizes $k_{i,\eta}$ if $F_i\le\prod_\eta\mathrm O(k_{i,\eta})$.
\end{enumerate}
\end{theorem}
\begin{proof}
See Appendix~\ref{app:cascade_thm}.
\end{proof}

\begin{figure}[t]
\centering
\definecolor{orbink}{HTML}{26364A}\definecolor{orbteal}{HTML}{178478}
\begin{minipage}[c]{0.52\linewidth}\centering
\adjustbox{max width=\linewidth}{%
\begin{tikzpicture}[font=\small,text=orbink,>=stealth,
  pt/.style={circle,fill=orbink,inner sep=1.3pt},
  lbl/.style={font=\footnotesize},
  ttl/.style={font=\footnotesize,align=center,text width=6cm},
  lay/.style={draw=orbteal,line width=.6pt,fill=orbteal!7,rounded corners=2pt,align=center,font=\footnotesize,
    inner sep=3pt,minimum width=6.2cm}]
\begin{scope}
  \node[lbl] (tok) at (0,2.05) {token $\sigma_t\in S_5$};
  \node[lay] (l1) at (0,1.05) {layer 1: \ $s_t=\operatorname{sgn}(\sigma_t)\,s_{t-1}\in\{\pm1\}$\\[1pt]
    \textcolor{orbteal}{stage $\mathbb Z_2$ (even or odd), block of size $1$}};
  \node[lay] (l2) at (0,-0.45) {layer 2: \ $r_t=\rho\bigl(\tau^{e_t}\sigma_t\tau^{e_{t-1}}\bigr)\,r_{t-1}\in\R^3$\\[1pt]
    \textcolor{orbteal}{stage $A_5$ (rotations of the icosahedron), block of size $3$}};
  \node[lbl] (out) at (0,-1.55) {decision: $\pi(w)=\tau^{e_t}a_t$};
  \draw[->,orbink,line width=.5pt] (tok) -- (l1);
  \draw[->,orbink,line width=.5pt] (l1) -- node[lbl,right] {$\sigma_t,\ s_t$} (l2);
  \draw[->,orbink,line width=.5pt] (l2) -- node[lbl,right] {$r_t,\ s_t$} (out);
\end{scope}
\end{tikzpicture}}
\end{minipage}\hfill
\begin{minipage}[c]{0.45\linewidth}
\caption{Two layers that decide $S_5$ (Theorem~\ref{thm:cascade}(iii)): the running product is $\tau^{e_t}a_t$, $\tau=(1\,2)$ the swap of two points, $e_t\in\{0,1\}$ the parity, $s_t=(-1)^{e_t}$, $a_t\in A_5$; $r_t=\rho(a_t)v$, $\rho$ onto the icosahedral rotations.}
\label{fig:cascade_s5}
\end{minipage}
\end{figure}
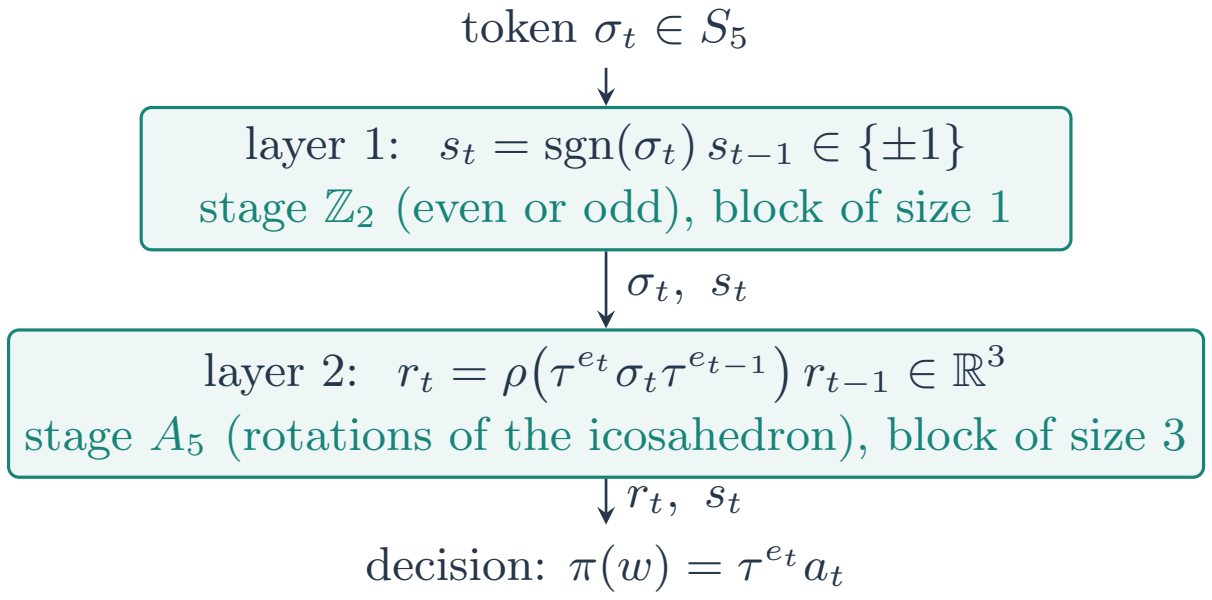

In words: each layer contributes one stage, bounded by its block sizes by~(ii). The index $i$ ties stage $i$ to layer $i$ in both directions. In~(i) the chain is read off the stack: $L_i$ consists of the elements that the first $i$ layers do not register (the image of the stabilizer of their states in the proof). In~(iii) it is a design: with fixed representatives of the cosets of each $L_{i-1}$, layer $i$ encodes which coset of
$L_i$ the running product $g$ occupies relative to the representative of $gL_{i-1}$ (Appendix~\ref{app:cascade_thm}), and
updates it from the token and the cosets held below. On $S_5>A_5>1$ with two layers of state dimensions $1$ and $3$
(Figure~\ref{fig:cascade_s5}), write $g=\tau^ea$ with $\tau=(12)$, $e\in\{0,1\}$ and $a\in A_5$: layer~1 holds the
sign $(-1)^e$, and layer~2 holds $\rho(a)v$, with $\rho$ an isomorphism of $A_5$ onto the rotation group of the icosahedron
and $v$ fixed only by the identity. A token $\sigma$ gives $\sigma g=\tau^{e'}(\tau^{e'}\sigma\tau^e)a$ with
$(-1)^{e'}=\operatorname{sgn}(\sigma)(-1)^e$, so layer~2 applies $\rho(\tau^{e'}\sigma\tau^e)$, chosen by $\sigma$ and the
new sign that layer~1 passes up. For these state dimensions this chain is the only one that~(i) allows. Component form is
the special case of block diagonal values $a_\eta U_\eta$, $a_\eta\in[0,1]$, with an orthogonal $T_i$
(Definition~\ref{def:head}), where the determinant condition holds for $a_\eta U_\eta$ with
$U_\eta\in\mathrm{SO}(k_{i,\eta})$. One chain serves all block triangular layers.

Classical are the coset construction underlying~(iii) \citep[see][Thm.~1.6]{praeger2006seminormal} and, for finite automata, the decomposition into
cascades of resets and of finite simple groups \citep{krohn1965algebraic,eilenberg1976automata}. New is the necessity for
stacks whose layers have a continuum of states and whose maps need not be invertible or finite: the step from a continuous
stack to a finite cascade (Section~\ref{sec:related}).

The proof of~(i), in Appendix~\ref{app:cascade_thm}, is an argument on the enveloping semigroup of the state maps
\citep{ellis1969lectures,auslander1988minimal}. In plain words, the margin extends the decision to the closure of the reached states, and the pointwise limits of the state maps contain a group with a homomorphism onto $G$; the elements fixing the first $i$ layers of one point give $L_i$.
The elements fixing the first $i-1$ layers act on layer $i$ by affine maps of a compact group, and by the margin their action on the cosets of $L_i$ in $L_{i-1}$ is the same at nearby points, so a finite subgroup maps onto the stage.

\par\endgroup
\begingroup\par
\begingroup\par  %
\paragraph{The hypotheses are needed.}
With $k$ tokens numbered $1,\ldots,k$, a
first layer that counts, $h_{1,t}=t$ from $h_{1,0}=0$, with output $(x_t,h_{1,t})$, and a second scalar layer from $h_{2,0}=0$ with all transitions one
and the bounded writes $x_t(k+1)^{-t}$, so $h_{2,t}=\sum_{j\le t}x_j(k+1)^{-j}$, decide every finite group: the first
coordinate gives the length and the digits of the second the word, so the reached states form a closed discrete set, on
which a one-hot readout of $\pi(w)$ is continuous, with margin $1/2$:
boundedness cannot be dropped. With $h_{1,t}=2^{-t}$ from $h_{1,0}=1$ and the writes $x_t\,h_{1,t}^{\log_2(k+1)}=x_t(k+1)^{-t}$
instead, the states are bounded, the maps $F_x$ are continuous on $\overline{\mathcal H}$ and every reached state is isolated, so
the one-hot readout is continuous on $\mathcal H$ and decides every finite group; for $G\ne1$ it is not continuous on
$\overline{\mathcal H}$, as along the words $x^t$ with $\pi(x)\ne1$ the states converge and the readout does not: continuity on
$\overline{\mathcal H}$ cannot be dropped. Nor can linearity in the own state be dropped. If the transition may depend on the layer's previous state, as when its previous output is fed back, the update is no longer affine in the state, and one rotation block of size two, without decay and writes, decides every finite group $G$ with a margin. Choose pairwise distinct points $\zeta_g$, $g\in G$, on the unit circle, with angles $\phi_g$, and for each token $x$ a continuous function $\vartheta_x$ on the circle with $\vartheta_x(\zeta_g)=\phi_{\pi(x)g}-\phi_g$. The recurrence $h_t=R(\vartheta_{x_t}(h_{t-1}))h_{t-1}$ in $\R^2$, with $R(\vartheta)$ the rotation by $\vartheta$ and $h_0=\zeta_1$, has $h(w)=\zeta_{\pi(w)}$, and the one-hot readout of $\pi(w)$ on these $\abs G$ points decides with margin $1/2$.

\paragraph{Group theory for the corollaries.}
A \emph{section} of $G$ is a quotient of a subgroup. Set $G^{(0)}=G$; $G^{(i+1)}$, the \emph{commutator subgroup} of $G^{(i)}$, consists of the finite products of commutators $aba^{-1}b^{-1}$, $a,b\in G^{(i)}$. $G$ is \emph{solvable} if $G^{(d)}=1$ for some $d$, and
\emph{non-solvable} otherwise; the \emph{derived length} of a solvable $G$ is the least such $d$, $0$ for $G=1$, and $G$ is
\emph{solvable of derived length at most $d$} if $G^{(d)}=1$. A group $C\ne1$ is \emph{simple} if its only normal subgroups are $1$ and $C$. The \emph{composition factors} of a finite group
$G$ are the quotients $N_j/N_{j-1}$ of a chain $1=N_0\trianglelefteq N_1\trianglelefteq\cdots\trianglelefteq N_r=G$
in which every quotient is simple; such a chain exists, and by the Jordan--H\"older theorem the list of its quotients does not depend on the chain, up to reordering and isomorphism. For $S_5$ the chain is $1\trianglelefteq A_5\trianglelefteq S_5$, and its quotients, the
composition factors, are $A_5$ and $S_5/A_5\cong\mathbb Z_2$.

\par\endgroup
\begingroup\par  %
\begin{corollary}
\label{cor:cascade}
Let $G$ be a finite group with $\pi$ onto $G$ on words. For continuous stacks that $\gamma$-decide $(G,\pi,\mathrm{id})$ for
some $\gamma>0$:
\begin{enumerate}
\item[\textnormal{(i)}] \emph{One layer.} A stack of one layer with state in $\R^S$ exists if and only if $G$ is a quotient of a finite subgroup of $\mathrm O(S)$.
\item[\textnormal{(ii)}] \emph{Triangular-equivalent layers.} If in every layer the values of $A_i$ are simultaneously triangularizable over $\C$, on the complexification $\C^{S_i}$, the condition that defines $\mathcal T$ (Section~\ref{sec:setting}), as when they commute pairwise, then $G$ is solvable of derived length at most $d$. Conversely, every such $G$ is decided by a stack of $d$ layers whose values of $A_i$ commute pairwise and are diagonalizable over $\C$.
\item[\textnormal{(iii)}] \emph{Block size at every depth.} Let every layer $i$ be block triangular with sizes $k_{i,1},\ldots,k_{i,m}$, with the change of basis $T_i$ of Theorem~\ref{thm:cascade}(ii). Then every composition factor of $G$ is, for some layer $i$ and block $j$, a section of a finite subgroup of $\mathrm O(k_{i,j})$. In particular, at any depth $d$, $G$ is solvable if all $k_{i,j}\le2$; and if $G=A_5$, then $k_{i,j}\ge3$ for some $i,j$.
\end{enumerate}
\end{corollary}
\par\endgroup
\begingroup\par  %
\begin{proof}
See Appendix~\ref{app:cascade_thm}.
\end{proof}

By~(ii), continuous stacks of $d$ layers whose values are simultaneously triangularizable over $\C$, the condition that defines $\mathcal T$, decide at any window bound only solvable groups of derived length at most $d$, and with window bound $1$ all of them; so for $G\ne1$ the least depth is the derived length: $1$ for a nontrivial abelian group, $2$ for $S_3$, $3$ for $S_4$ ($S_4^{(1)}=A_4$, $S_4^{(2)}$ the Klein four-group), none for $A_5$ or $S_5$. The converse uses commuting orthogonal transitions, which lie in $\mathcal D^{\C}$; so $\mathcal T$, though it contains $\mathcal D^{\C}$ strictly (Section~\ref{sec:setting}), decides with $d$ layers no more groups. The bound applies in particular to continuous stacks of $d$ real-diagonal Mamba-2 or complex-diagonal Mamba-3 layers. Non-commuting rotations, such as the rotations of the icosahedron, which form $A_5$ in $\mathrm{SO}(3)$, are outside $\mathcal T$ (Section~\ref{sec:setting}). \citet{shakerinava2026diagonal} prove the same criterion for complex-diagonal layers at finite precision (Section~\ref{sec:related}, Table~\ref{tab:related_assumptions}). Part~(iii) covers all block triangular layers; those of~(ii) have commuting diagonal blocks of size at most $2$ (proof of~(ii)). With all diagonal blocks of size at most $2$, commuting or not, no depth gives more than the solvable groups, and $A_5$ needs a block of size at least $3$ however deep the stack. Such blocks may contain reflections, so a stage of Theorem~\ref{thm:cascade}(ii) can have derived length $2$, as for $S_3$, which one layer with one block of size $2$ decides by~(i), but not more, since it is a quotient of a finite subgroup of $\prod_j\mathrm O(k_{i,j})$, whose commutators lie in the abelian group $\prod_j\mathrm{SO}(k_{i,j})$; so $d$ such layers give derived length at most $2d$.

\par\endgroup
\begingroup\par  %
\begin{corollary}[Block size in one layer]
\label{cor:block_size}
\label{ext:resources}
Let $G$ be a finite group with $\pi$ onto $G$ on words, let a continuous stack of one layer $\gamma$-decide
$(G,\pi,\mathrm{id})$ for some $\gamma>0$, and let one real invertible $T_1$ make every value of $T_1^{-1}A_1T_1$ block upper triangular with diagonal blocks of the sizes
$k_1,\ldots,k_m$, as in Theorem~\ref{thm:cascade}(ii).
\begin{enumerate}
\item[\textnormal{(i)}] \emph{One block.} If $G$ has a non-abelian normal subgroup that lies in every nontrivial
  normal subgroup of $G$, as $A_5$ and $S_5$ do, then for some $j\in\{1,\ldots,m\}$, $G$ is a quotient of a finite subgroup of
  $\mathrm O(k_j)$, and of $\mathrm{SO}(k_j)$ if the diagonal blocks of all values have nonnegative determinant.
\item[\textnormal{(ii)}] \emph{$A_5$ and $S_5$.}
  \begin{itemize}\setlength{\itemsep}{0pt}\setlength{\topsep}{1pt}
  \item If $G=A_5$, then $k_j\ge3$ for some $j$.
  \item If $G=S_5$, then $k_j\ge4$ for some $j$.
  \item If $G=S_5$ and the diagonal blocks of all values have nonnegative determinant, as in component form with all $U_\eta\in\mathrm{SO}(k_\eta)$, then $k_j\ge5$ for some $j$.
  \item If $G=S_5$ and the layer is in component form with components $a_\eta\iota(Q_\eta\Lambda(\phi_\eta))$ of the unitary type of
  Definition~\ref{def:orbit_classes}, with $n_\eta$ complex rows, then $n_\eta\ge3$ for some $\eta$.
  \end{itemize}
\item[\textnormal{(iii)}] \emph{Sufficiency.} One layer with one block of size $3$ and values in $\mathrm{SO}(3)$ decides
  $A_5$, and one with one block of size $5$ and values in $\mathrm{SO}(5)$, and one with one block of size $4$ and values
  in $\mathrm O(4)$, decide $S_5$, all without decay and write; so does a stack of
  two layers in component form with one component each, of sizes $2$ and $3$, with values in $\mathrm{SO}(2)$ and $\mathrm{SO}(3)$.
\end{enumerate}
\end{corollary}
\par\endgroup
\begingroup\par  %
\begin{proof}
See Appendix~\ref{app:cascade_thm}.
\end{proof}

The bound $k_j\ge5$ for $S_5$ and its attainment are concurrent under different hypotheses: \citet[Thm.~2(a)(i),(iii)]{jia2026beyonddiagonal} proves both for one layer of rotation heads with decay and without writes, read out from the state alone by a map definable in an o-minimal structure, which need not be continuous; Section~\ref{sec:related} gives the precise statements.

\par\endgroup
\begingroup\par  %
\begin{corollary}[Decay]
\label{cor:cascade_decay}
Let $G$ be a finite group with $\pi$ onto $G$ on words as in Definition~\ref{def:group_tracking}, and let $0\le a<1$.
\begin{enumerate}
\item[\textnormal{(i)}] \emph{Components that decay at every token.} Let a continuous stack in component form $\gamma$-decide $(G,\pi,\mathrm{id})$ for some $\gamma>0$. Let $\mathcal C$ be a set of its components, with $a_\eta\le a$ in every value of the transition of its layer, for every $\eta\in\mathcal C$. Then there is a chain as in Theorem~\ref{thm:cascade}(i), with the properties of Theorem~\ref{thm:cascade}(ii), such that for every layer $i$ the group $P(L_{i-1},L_i)$ is a quotient of a finite subgroup of $\prod_{\eta\notin\mathcal C}\mathrm O(k_{i,\eta})$, and of $\prod_{\eta\notin\mathcal C}\mathrm{SO}(k_{i,\eta})$ if all these blocks $a_\eta U_\eta$ have nonnegative determinant in every value. Here the products run over the components $\eta\notin\mathcal C$ of layer $i$, and are the trivial group if there are none. Consequently $L_i=L_{i-1}$ for every layer $i$ all of whose components lie in $\mathcal C$, and $G=1$ if $\mathcal C$ contains every component.
\item[\textnormal{(ii)}] \emph{One layer, components that decay at some token.} Let a continuous stack of one layer and window bound $1$ in component form $\gamma$-decide $(G,\pi,\mathrm{id})$ for some $\gamma>0$. Let $\mathcal B$ be the set of its components $\eta$ with $a_\eta=1$ in every value of $A_1$. Then $G$ is a quotient of a finite subgroup of $\prod_{\eta\in\mathcal B}\mathrm O(k_{1,\eta})$, and of $\prod_{\eta\in\mathcal B}\mathrm{SO}(k_{1,\eta})$ if all these blocks $a_\eta U_\eta$ have nonnegative determinant in every value.
\item[\textnormal{(iii)}] \emph{Horizon.} Let a stack of one layer and window bound $\ell$ in component form have $a_\eta\le a$ on every component of $A_1(u)$ and $\norm{b_1(u)}\le\beta$, for every window $u\in\mathcal W_\ell$; then every state $h_{1,t}$ lies in the ball $\norm h\le R=\max(\norm{h_{1,0}},\beta/(1-a))$. Let the maps $\psi_1(u,\cdot)$, $u$ a window, be $L$-Lipschitz on this ball; let $x$ be a token with $\pi(x)\ne1$, $n\ge\ell+1$ an integer and $\gamma>0$, and let the open ball of radius $\gamma$ about $y(w)$ lie in $D_{\pi(w)}$, for pairwise disjoint sets $D_g$, for every nonempty word $w$ with $\abs w\le n$. Then $\gamma\le LRa^{n-\ell}$; so $a>0$, $LR>0$ and
\[
 n\le \ell+\frac{\log(LR/\gamma)}{\log(1/a)} .
\]
\end{enumerate}
\end{corollary}
\par\endgroup
\begingroup\par  %
\begin{proof}
See Appendix~\ref{app:cascade_thm}.
\end{proof}

So with every decay at most some $a<1$, as the decay law of Section~\ref{sec:orb_layer} gives on a compact set of
inputs, a continuous stack in component form decides no nontrivial group by~(i), and one layer of window bound $\ell$ keeps a margin $\gamma$ beyond length $\ell$ only
to length $\ell$$+\log(LR/\gamma)/\log(1/a)$ by~(iii) (Figure~\ref{fig:group_plane}). Part~(ii) excludes every component that decays at some token, (i) only those that decay at every token, uniformly; for one layer with finitely many tokens the uniform bound $a<1$ is automatic. Part~(ii) extends
\citet[Suppl.\ Lemma~3]{shikder2026symmetry}, which removes channels of norm at most $\lambda<1$ at every symbol, to components decaying at some tokens
only, open there. Part~(ii) needs window bound $1$: in a windowed layer the transition at the first steps, where the window is short, may differ from the later ones, so a component may decay only there and carry the group afterwards.

\begin{figure}[t]
\centering
\begin{minipage}[c]{0.36\linewidth}\centering
\adjustbox{max width=\linewidth}{\definecolor{orbink}{HTML}{26364A}
\definecolor{orbblue}{HTML}{367BB5}
\definecolor{orbteal}{HTML}{178478}
\definecolor{orbviolet}{HTML}{8161AB}
\definecolor{orbrust}{HTML}{AC552D}
\begin{tikzpicture}[font=\small,text=orbink,>=stealth,
  pt/.style={circle,fill=orbink,inner sep=1.3pt},
  lbl/.style={font=\footnotesize},
  ttl/.style={font=\footnotesize,align=center,text width=5.2cm}]
\begin{scope}
  \foreach \a in {0,60,...,300}
    \draw[orbink!45,line width=.4pt] (0,0) -- (\a:2.0);
  \fill[orbrust!30] (0,0) circle (.4);
  \draw[orbrust,line width=.5pt,densely dashed] (0,0) circle (.4);
  \draw[orbteal!70,line width=.5pt] (0,0) circle (1.45);
  \foreach \a in {30,90,...,330}
    \node[circle,draw=orbteal,fill=white,inner sep=1.1pt] at (\a:1.45) {};
  \draw[->,orbblue,line width=.7pt] plot[domain=30:1170,samples=240,smooth,variable=\t]
    (\t:{1.45*pow(0.85,(\t-30)/120)});
  \foreach \a/\ra in {30/1.450,150/1.232,270/1.048,30/0.890,150/0.757,270/0.643,30/0.547,150/0.465,270/0.395}
    \node[pt,inner sep=1pt] at (\a:\ra) {};
  \foreach \a/\g in {30/1,150/r,270/r^2,90/s,330/sr,210/sr^2}
    \node[lbl] at (\a:1.8) {$\g$};
  \draw[orbrust,line width=.4pt] (330:.4) -- (1.6,-1.25);
  \node[lbl,text=orbrust,anchor=west,align=left] at (1.55,-1.4) {vanishing\\[-2pt] score margin};
\end{scope}
\end{tikzpicture}}
\end{minipage}\hfill
\begin{minipage}[c]{0.61\linewidth}
\caption{$S_3$ with tokens $r$ (rotation) and $s$ (reflection). Without decay the tracker with linear scores (Section~\ref{sec:cascade_sec}) visits one point per element, and the largest score names
its sector. With decay $a=0.85$ and $r$ repeated, the states (dots) spiral inwards and the score
margin tends to zero (Corollary~\ref{cor:cascade_decay}(iii)).}
\label{fig:group_plane}
\end{minipage}
\end{figure}
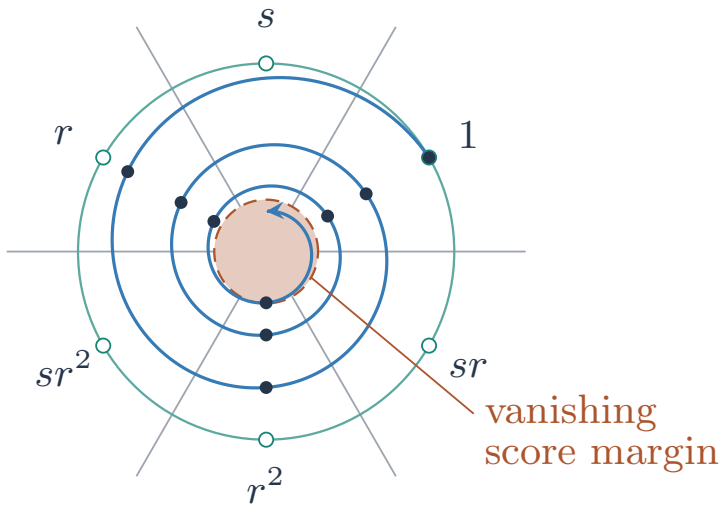

\paragraph{Linear scores.}
\label{prop:orbit_tracker}\label{sec:linear_head}
For $G=1$ every model decides, with $D_1=\R^O$; let $\abs G\ge2$. If $\rho$ is a faithful representation of $G$ by orthogonal $n\times n$ matrices, the layer with $A(x)=\rho(\pi(x))$,
$b=0$ and an initial state $h_0$ that no $\rho(g)$, $g\ne1$, fixes decides $(G,\pi,\mathrm{id})$ by argmax of the
linear scores $y(w)_g=\langle\rho(g)h_0,h(w)\rangle$, $g\in G$, with a score margin
\citep[after][App.~B, Thm.~4]{siems2025deltaproduct}; this applies to the faithful representations of the one-layer
constructions of Corollary~\ref{cor:block_size}(iii). Indeed $h(w)=\rho(\pi(w))h_0$, and for $g=\pi(w)$ and
$m\ne g$, $y_g-y_m=\tfrac12\norm{\rho(g)h_0-\rho(m)h_0}^2>0$, since $\rho$ is orthogonal and so
$\norm{\rho(g)h_0}=\norm{h_0}$; as $G$ is finite, the differences have a positive minimum, the score margin. A suitable
$h_0$ exists, because the fixed spaces of the finitely many $\rho(g)$, $g\ne1$, are proper subspaces.

\par\endgroup
\par\endgroup

\section{Growing Targets and Triangular Levels}
\label{sec:exp_tri}

\begingroup\par  %

How many levels does a model need to track a target that keeps growing along the sequence? A robot that reports its
moves in its own frame (Figure~\ref{fig:path_tasks}) has two such targets: its home vector, tracked by one orthogonal
level, and its position in the world frame, which one level with a Lipschitz readout cannot track at any fixed
error once the robot can turn and then step in a direction that the turn changes, and which two triangular levels track exactly (Propositions~\ref{prop:world_frame} and~\ref{prop:tri_world}). In general, on a group, the
growth of the change that a prefix causes forces levels (Theorem~\ref{thm:levels}), and for token-local exact
trackers with an affine state readout Theorem~\ref{prop:exact_levels} gives the least number of transition levels;
Corollary~\ref{cor:one_layer} states what one layer with \orbitO{} transitions and one with \orbitT{} transitions track.

\paragraph{A robot.}
A robot moves through $\R^n$, $n\ge2$, and reports each move in its body frame, before the move. Its \emph{world
frame} is its frame at time~$0$, fixed; its \emph{body frame} moves and turns with it.
The token $x_t=(R_t,d_t)$ steps by $d_t\in\R^n$, then turns by $R_t\in\mathrm O(n)$; as an element of the token
set $\mathcal X\subseteq\R^q$ of Section~\ref{sec:setting} it is the vector of the entries of $R_t$ and $d_t$, $q=n^2+n$.
The new body frame has its origin at $d_t$ and the columns of $R_t$ as its axes, both in the old body frame. So the
token is the map $y\mapsto R_ty+d_t$ from coordinates in the new body frame to coordinates in the old one.
Its pose $g_t=(R_{1:t},p_t)$, with heading $R_{1:t}=R_1\cdots R_t$ ($R_{1:0}=I$) and world-frame position $p_t$, maps
body coordinates $y$ at time~$t$ to the world coordinates $R_{1:t}y+p_t$.
Composing such maps gives the product $(R,p)(R',p')=(RR',p+Rp')$ of the Euclidean group $\mathrm E(n)$, and
$g_t=g_{t-1}x_t$: the token maps the new body frame to the old one, then $g_{t-1}$ maps this to the world frame.
The second component is the recurrence of the world-frame position. As a map, $g_t$ sends the body origin $0$ to
$g_t(0)=p_t$, and its inverse $y\mapsto R_{1:t}^\top(y-p_t)$ sends the world origin $0$ to the home vector
$o_t=g_t^{-1}(0)=-R_{1:t}^\top p_t$, the world origin in body coordinates:
\[
 p_t=p_{t-1}+R_{1:t-1}d_t,\qquad
 o_t=R_t^\top(o_{t-1}-d_t),\qquad p_0=o_0=0.
\]
The home vector is updated with the current token alone: the step shifts it by $-d_t$ and the turn re-expresses it by
$R_t^\top$. This is an orthogonal transition with the token-local write $-R_t^\top d_t$. For turns in
$\mathrm{SO}(n)$ it is an \orbitO{} recurrence without decay. For turns in $\mathrm O(n)$ the transition
$\operatorname{diag}(R_t^\top,\det R_t)$ acts on the padded state $(o_t,0)$ and gives the same readout.
The world-frame position needs each step turned by the whole earlier heading $R_{1:t-1}$, which no token carries.

The pose map $\pi$ sends a word $w=x_1\cdots x_t$ to the pose $\pi(w)=g_t$ after its last token, the product of its
tokens in $\mathrm E(n)$. It takes values in $\mathrm E(n)^{\mathrm{op}}$, the same elements with the product
$g\ast g'=g'g$, because Definition~\ref{def:group_tracking} uses $\pi(wv)=\pi(v)\pi(w)$. For a closed subgroup $K\le\mathrm O(n)$ and
$D>0$, the \emph{robot task with turns in $K$} has the token set $\mathcal X=\{(R,d):R\in K,\ \norm d\le D\}\subset\R^{n^2+n}$; $\pi$ maps a
word to its pose $(Q,p)$ in $G_K=\{(Q,p):Q\in K,\ p\in\R^n\}\le\mathrm E(n)^{\mathrm{op}}$, with heading $Q$,
position $p$ and home vector $-Q^\top p$. The bound $D$ makes both targets grow at most linearly in~$t$.

\begin{figure}[t]
\centering
\adjustbox{max width=\linewidth}{\definecolor{orbink}{HTML}{26364A}
\definecolor{orbblue}{HTML}{367BB5}
\definecolor{orbteal}{HTML}{178478}
\definecolor{orbviolet}{HTML}{8161AB}
\definecolor{orbrust}{HTML}{AC552D}
\begin{tikzpicture}[scale=1.38,font=\small,text=orbink,>=stealth,
  pt/.style={circle,fill=orbink,inner sep=1.3pt},
  lbl/.style={font=\footnotesize},
  mv/.style={->,line width=.9pt,draw=orbblue},
  frm/.style={->,line width=.6pt,draw=orbteal},
  rob/.style={fill=orbteal!14,draw=orbteal!60,line width=.4pt,line join=round}]
\begin{scope}
  \coordinate (p0) at (0,0);
  \coordinate (p1) at (2.398,-.646);
  \coordinate (p2) at (4.777,-.631);
  \coordinate (p3) at (4.665,1.500);
  \draw[rob] (.52,0) -- (-.3,.3) -- (-.3,-.3) -- cycle;
  \foreach \p/\h in {p1/37.47,p2/7.47,p3/43.47}
    \draw[rob,shift={(\p)},rotate=\h] (.52,0) -- (-.3,.3) -- (-.3,-.3) -- cycle;
  \draw[->,line width=.6pt,draw=orbink!75] (0,0) -- (.8,0);
  \draw[->,line width=.6pt,draw=orbink!75] (0,0) -- (0,.8);
  \node[lbl,anchor=south west] at (-.12,.82) {world frame};
  \draw[mv] (p0) -- node[lbl,below,text=orbblue,inner sep=2.5pt,pos=.55] {$d_1$} (p1);
  \draw[mv] (p1) -- node[lbl,below,text=orbblue,inner sep=2.5pt] {$R_1d_2$} (p2);
  \draw[mv] (p2) -- node[lbl,right,text=orbblue,inner sep=3pt,pos=.45] {$R_{1:2}d_3$} (p3);
  \foreach \p/\h in {p1/37.47,p2/7.47,p3/43.47} {
    \draw[frm] (\p) -- ++(\h:.6);
    \draw[frm] (\p) -- ++(\h+90:.6);
    \node[pt] at (\p) {};
  }
  \node[lbl,text=orbteal,anchor=east] at (4.05,1.93) {body frame};
  \draw[->,line width=.9pt,draw=orbrust,densely dashed] (-.037,.114) --
    node[lbl,above left,text=orbrust,inner sep=1.5pt,pos=.55] {$p_3$} (4.514,1.578);
  \draw[->,line width=.9pt,draw=orbviolet] (4.588,1.349) --
    node[lbl,below right,text=orbviolet,inner sep=1.5pt,pos=.45] {$R_{1:3}o_3$} (.037,-.114);
\end{scope}
\begin{scope}[xshift=9.65cm,yshift=.63cm,scale=.66]
  \coordinate (r) at (0,0);
  \coordinate (g) at (-.166,-2.128);
  \coordinate (s) at (-4.821,-.881);
  \coordinate (o3) at (-4.418,2.121);
  \draw[rob,opacity=.55,shift={(g)}] (.66,0) -- (-.38,.38) -- (-.38,-.38) -- cycle;
  \draw[rob] (.66,0) -- (-.38,.38) -- (-.38,-.38) -- cycle;
  \draw[frm] (r) -- ++(0:.75);
  \draw[frm] (r) -- ++(90:.75);
  \node[lbl,text=orbteal,anchor=south] at (0,.78) {body frame};
  \draw[->,line width=.9pt,draw=orbviolet!70] (g) --
    node[lbl,below,text=orbviolet,inner sep=3pt,pos=.5] {$o_2$} (s);
  \draw[mv] (g) -- node[lbl,right,text=orbblue,inner sep=3pt,pos=.5] {$d_3$} (r);
  \draw[line width=.5pt,draw=orbviolet!60,densely dotted] (r) --
    node[lbl,below,text=orbviolet,inner sep=1.5pt,pos=.42] {$o_2-d_3$} (s);
  \draw[->,line width=.6pt,draw=orbteal,densely dashed] (s) arc[start angle=190.36,end angle=156.0,radius=4.901];
  \node[lbl,text=orbteal,anchor=west] at (-4.62,.62) {turn by $R_3^\top$};
  \draw[->,line width=.9pt,draw=orbviolet] (r) --
    node[lbl,above,text=orbviolet,inner sep=2.5pt,pos=.5] {$o_3$} (o3);
  \foreach \p in {r,g,o3}
    \node[pt] at (\p) {};
  \node[circle,draw=orbink,fill=white,inner sep=1.1pt] at (s) {};
  \node[lbl,anchor=north] at (-4.6,-1.0) {start};
\end{scope}
\end{tikzpicture}}
\caption{\emph{Left:} A robot in the plane steps by $d_t$ in its body frame, then turns by $R_t$; the wedge marks the robot and points along its first body axis. In world coordinates
the steps are $R_{1:t-1}d_t$, with sum the world-frame position $p_t$, and the home vector is $R_{1:t}o_t$. \emph{Right:} The token $(R_3,d_3)$ seen from the robot, before (light) and after the step $d_3$: the start is then at $o_2-d_3$,
and the turn gives $o_3=R_3^\top(o_2-d_3)$, in the coordinates after token~$3$.}
\label{fig:path_tasks}
\end{figure}
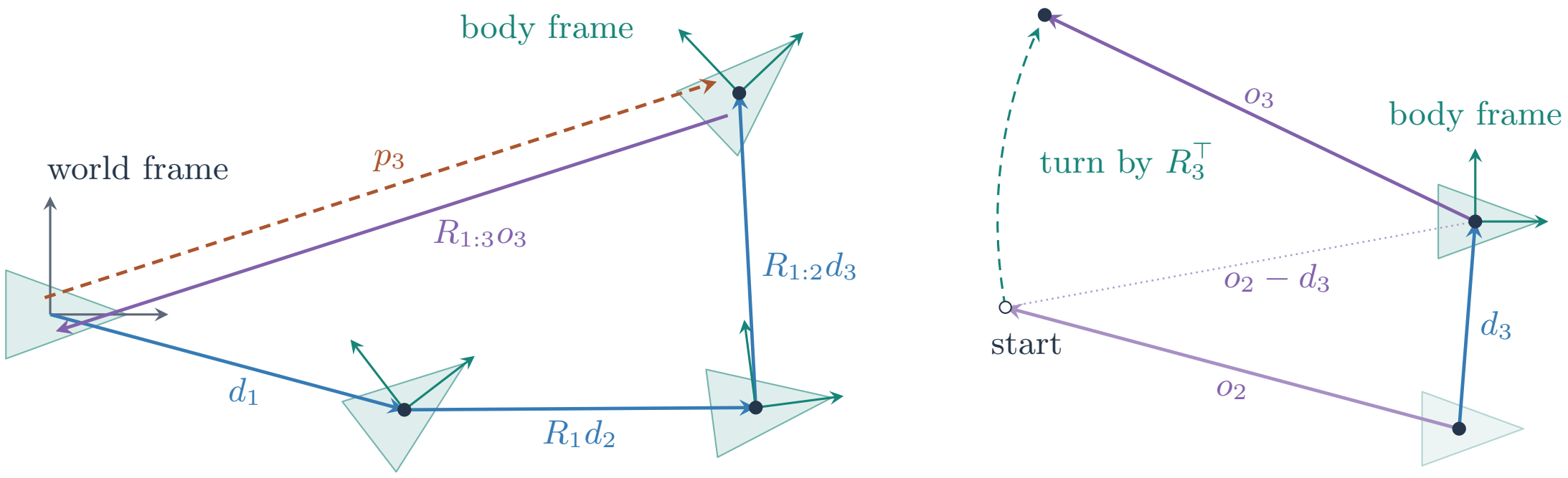

\paragraph{Levels.}
We use real states unless specified. The realification of Section~\ref{sec:setting} preserves the level count.
A model $\Sigma$ has $m$ \emph{transition levels} if its realized transition family $\mathcal A_\Sigma$
(Definition~\ref{def:stok}), the transitions at all tokens for a token-local model and at all windows in general,
has $m$ levels with bounded diagonal products (Definition~\ref{def:growth}): in
one basis of the state space, the same for all of them, they are block upper triangular with $m$ diagonal blocks, and
the products of each diagonal block stay bounded.
A family can have several level counts, and the statements below hold for each; the smallest is the informative one.
Orthogonal blocks side by side form one level: a model with \orbitO{} transitions
(Definition~\ref{def:orbit_classes}) has one transition level, for any number of blocks, because every product
of its transitions has norm at most one. A model with \orbitT{} transitions, with blocks
$a^{(j)}\bigl(\begin{smallmatrix}Q_1^{(j)}&X^{(j)}\\0&Q_2^{(j)}\end{smallmatrix}\bigr)$ and decays $a^{(j)}\in[0,1]$, has two: the permutation $T$ that
lists the first $k_1$ coordinates of all blocks before their last $k_2$ makes every transition
$\bigl(\begin{smallmatrix}D_1&X\\0&D_2\end{smallmatrix}\bigr)$, with the \orbitO{} transitions
$D_i=\operatorname{blockdiag}_j(a^{(j)}Q_i^{(j)})$ and $X=\operatorname{blockdiag}_j(a^{(j)}X^{(j)})$.
Level~$i$ \emph{decays uniformly} if, for some $C\ge1$ and $a_0\in[0,1)$, every product of $t\ge1$ $i$-th diagonal blocks
has norm at most $Ca_0^t$, as for blocks $aU$ with $U$ orthogonal and $0\le a\le a_0$. Throughout, for a form with $m$ levels, $m_*\le m$ denotes the
\emph{number of its levels that do not decay uniformly}. For a bounded family the other levels add no growth, which
sharpens Lemma~\ref{lem:growth_bound}; so the lower bounds below count only the levels that do not decay uniformly.

\begin{lemma}
\label{lem:growth_decay}
Let $\mathcal F\subset\mathbb F^{n\times n}$ be bounded with $m$ levels with bounded diagonal products, of which $m_*$
do not decay uniformly. Then there are $C\ge1$ and $a_1\in[0,1)$ such that, for all $t\ge1$,
\[
 N_t(\mathcal F)\le C(1+t)^{m_*-1}\ \text{ if }m_*\ge1,\qquad N_t(\mathcal F)\le Ca_1^t\ \text{ if }m_*=0.
\]
\end{lemma}
\begin{proof}
See Appendix~\ref{app:growth}.
\end{proof}

\paragraph{The world frame.}
Compare a turn $(R,0)$ followed by $k$ straight steps $(I,d)$ with the same $k$ steps alone. The positions are $kRd$
and $kd$, at distance $k\norm{(R-I)d}$. For a window bound $\ell$, once the last $\ell$ tokens of both words are straight steps, the model applies the same
transition and the same write to both, and the difference of its two states is multiplied at each step by
this transition. If its powers are bounded, the two states stay at a bounded distance, and with a Lipschitz readout so
do the two outputs, while the targets separate.

\begin{proposition}
\label{prop:world_frame}
\label{cor:world}
Let the token set contain $(R,0)$ and $(I,d)$ with $(R-I)d\ne0$, and let $f\circ\pi$ be the world-frame position,
$f(\pi(x_1\cdots x_t))=p_t$. Let $\Sigma\in\mathcal S^{\mathbb F}(\ell,S)$, of any window bound $\ell$ and state
dimension $S$; let $A_\star=A((I,d)^\ell)$ be its transition at the window of $\ell$ tokens $(I,d)$,
and let $\norm{A_\star^j}\le\beta$ for all $j\ge0$ and its readout at this window be an $L$-Lipschitz map of the state
($L=\norm C$ for an affine state readout). Let $u$ be the one-token word $(R,0)$ and $v_k=(I,d)^k$ the word of $k$ tokens $(I,d)$. There is $c_0$ independent of $k$ such
that, for every $k\ge\ell$,
\[
 \max\bigl\{\norm{y(uv_k)-f(\pi(uv_k))},\ \norm{y(v_k)-f(\pi(v_k))}\bigr\}
 \ge\tfrac12\bigl(k\norm{(R-I)d}-c_0\bigr).
\]
In particular, $\Sigma$ $\varepsilon$-tracks the world-frame position task
for no $\varepsilon\ge0$.
\end{proposition}
\begin{proof}
\emph{Two runs with a common suffix.} For any model of window bound $\ell$, let $u,u',z$ be any words with
$\abs z\ge\ell-1$, and let $w=x_1\cdots x_s$ be a nonempty word. For $1\le j\le s$, the window at the $j$-th step of
$w$ consists of the last $\ell$ tokens read. As $\abs z+j\ge\ell$, these lie in $zx_1\cdots x_j$, so the runs on $uzw$
and $u'zw$ have the same window at this step: they apply the same transition $A_j$ and the same write, and at the last
step the same readout. Hence, with $\bar A=A_s\cdots A_1$,
\begin{equation}
\label{eq:common_suffix}
 h(uzw)-h(u'zw)=\bar A\bigl(h(uz)-h(u'z)\bigr),\quad
 \norm{y(uzw)-y(u'zw)}\le L\norm{\bar A}\,\norm{h(uz)-h(u'z)},
\end{equation}
the inequality for a readout at the last window of $zw$ that is $L$-Lipschitz in the state.

\emph{The two runs of the proposition.} Fix $k\ge\ell$ and split $v_k=zw$ with $z=(I,d)^{\ell-1}$ and
$w=(I,d)^{k-\ell+1}$, which is nonempty. Apply~\eqref{eq:common_suffix} to $\Sigma$ with the word $u$ of the statement and $u'=\emptyset$.
Every window at a step of $w$ is $(I,d)^\ell$, so every $A_j$ is $A_\star$ and $\bar A=A_\star^{k-\ell+1}$, of norm at
most $\beta$. Hence $\norm{y(uv_k)-y(v_k)}\le c_0:=L\beta\norm{h(uz)-h(z)}$, and $c_0$ does not depend on $k$.
The poses are $\pi(uv_k)=(R,kRd)$ and $\pi(v_k)=(I,kd)$, so the targets are $kRd$ and $kd$, at distance
$k\norm{(R-I)d}$. By the triangle inequality the two errors sum to at least $k\norm{(R-I)d}-c_0$, and the larger is at
least half of it.
\end{proof}

So tracking the world-frame position within some error, with a Lipschitz readout, needs unbounded powers of this
transition, and in a form with bounded diagonal products at least two levels that do not decay uniformly: with at most
one, the powers of each transition are bounded (Lemma~\ref{lem:growth_decay} for this transition alone). Two levels track the position exactly:

\begin{proposition}
\label{prop:tri_world}
\label{ex:tri_world}
For tokens $x=(R,d)$, $R\in\mathrm O(n)$, $d\in\R^n$, let $A(R,d)=\bigl(\begin{smallmatrix}1&d^\top\\0&R^\top\end{smallmatrix}\bigr)\in\Tri(1,n)$;
let $e_i$ be the $i$-th standard basis vector of $\R^n$, $p_{i,t}$ the $i$-th coordinate of $p_t$ and $r_{i,t}=R_{1:t}^\top e_i\in\R^n$
the $i$-th row of $R_{1:t}$, as a column vector. The token-local model on $\R^{n(n+1)}$ with $n$ copies $h^{(i)}_t=A(x_t)h^{(i)}_{t-1}\in\R^{1+n}$, $h^{(i)}_0=(0,e_i)$,
no write, and the linear readout $y_t=\bigl((h^{(1)}_t)_1,\ldots,(h^{(n)}_t)_1\bigr)$ of the first entries of the copies after the update tracks the
world-frame position exactly, with $h^{(i)}_t=(p_{i,t},r_{i,t})$. For $R\in\mathrm{SO}(n)$, $A(R,d)$ is a block
of the triangular class with levels $(1,n)$ (Definition~\ref{def:orbit_classes}, Lemma~\ref{lem:cayley_chart}).
\end{proposition}
\begin{proof}
$A(R,d)(c,r)=(c+d^\top r,R^\top r)$ for $c\in\R$, $r\in\R^n$, and $r_{i,t}=R_t^\top r_{i,t-1}$,
$p_{i,t}=p_{i,t-1}+d_t^\top r_{i,t-1}$ by $R_{1:t}=R_{1:t-1}R_t$ and $p_t=p_{t-1}+R_{1:t-1}d_t$; induction
from $h^{(i)}_0=(0,e_i)$ gives $h^{(i)}_t=(p_{i,t},r_{i,t})$, and the readout gives $p_t$.
\end{proof}

The coupling of this tracker is the step $d^\top$, bounded for bounded steps. The construction needs its initial
state: from $r_{i,0}=0$ every $r_{i,t}$ stays $0$.

\paragraph{Growth and increment degrees.}
The general statements concern the size of a target and the size of the change that a prefix causes.
As in Section~\ref{sec:expressivity}, the transition monoid of a task is written $M$, and $G$ when it is assumed to be
a group. For a map $\varphi:M\to\R^O$ on the transition monoid $M$ of a task, define its degree by
\[
 \deg\varphi=\inf\{\nu\ge0:\ \exists C<\infty\ \forall w\ne\emptyset,\
            \norm{\varphi(\pi(w))}\le C(1+\abs w)^\nu\}.
\]
The infimum of the empty set is $\infty$. Let $(R_g\varphi)(k)=\varphi(kg)$ for $g,k\in M$; so
$(R_{\pi(u)}\varphi)(\pi(w))=\varphi(\pi(uw))$. The \emph{growth degree} $\alpha(f)=\deg f$ measures how fast the
target grows. The \emph{increment degree} $\alpha'(f)=\sup_{g\in M}\deg(R_gf-f)$ measures the growth of
$(R_{\pi(u)}f-f)(\pi(w))=f(\pi(uw))-f(\pi(w))$, the change that a fixed prefix $u$ causes, as the suffix $w$ grows.

For the robot task with turns in $K\ne\{I\}$, let the prefix $u$ have the pose $(Q_u,p_u)$ and the suffix $w$ the
pose $(Q,p)$; then $uw$ has the pose $(Q_u,p_u)(Q,p)=(Q_uQ,\,p_u+Q_up)$, the product taken in $\mathrm E(n)$. So the
prefix changes the world-frame position by $p_u+(Q_u-I)p$, of norm at most $\norm{p_u}+2D\abs w$. For $u=(R,0)$ with
$R\in K$, $R\ne I$, and $w=(I,d)^k$ with $(R-I)d\ne0$, $\norm d\le D$, this change is $k(R-I)d$, which grows linearly
in $k$. The prefix changes the home vector $-Q^\top p$ to $-Q^\top Q_u^\top(p_u+Q_up)$, that is, by $Q^\top o_u$:
the home vector $o_u=-Q_u^\top p_u$ of the prefix, re-expressed in the final body frame by $Q^\top$, of the fixed
length $\norm{p_u}$. Both targets have the norm $\norm p\le D\abs w$, equal to $k\norm d$ on $(I,d)^k$. So both have
growth degree one, and the increment degree is one for the world-frame position and zero for the home vector.
\begin{theorem}
\label{thm:levels_target}
\label{thm:levels}
\label{prop:growing_levels}
Let $(G,\pi,f)$ be a task on a group $G$ with $V=\R^O$ and $f$ unbounded. Let a token-local $\Sigma$
with $\sup_x\norm{A(x)}<\infty$ and $L$-Lipschitz readouts $\psi(x,\cdot)$ $\varepsilon$-track it, $\varepsilon\ge0$.
If $\Sigma$ has $m$ transition levels, $m_*$ of which do not decay uniformly, then $m\ge m_*\ge\alpha'(f)+1$.
\end{theorem}
\begin{proof}
For $g=\pi(u)$, $w\ne\emptyset$ and $N_t=N_t(\{A(x)\})$, \eqref{eq:common_suffix} ($\ell=1$,
$z=u'=\emptyset$) gives
\begin{equation}
\label{eq:increment_bound}
 \norm{(R_gf-f)(\pi(w))}=\norm{f(\pi(uw))-f(\pi(w))}\le2\varepsilon+LN_{\abs w}\norm{h(u)-h_0}.
\end{equation}
If $m_*\ge1$, Lemma~\ref{lem:growth_decay} gives $N_t\le C(1+t)^{m_*-1}$, so $\deg(R_gf-f)\le m_*-1$ for every $g$ and
$\alpha'(f)+1\le m_*$. It remains to exclude $m_*=0$. In that case Lemma~\ref{lem:growth_decay} gives
$N_t\le Ca_1^t$ with $a_1<1$, so $N_t\to0$. Every element of $G$ is the image of a nonempty word: $\pi$ is onto, and the identity $1=\pi(\emptyset)$ is also
$\pi(xv')$ for a token $x$ and a word $v'$ with $\pi(v')=\pi(x)^{-1}$. For $g,k\in G$ take a word $u$ with
$\pi(u)=k^{-1}g$ and nonempty words $w_0$, $w$ with $\pi(w_0)=1$, $\pi(w)=k$. Then $\pi(w_0^rw)=k$ and
$\pi(uw_0^rw)=g$ for every $r\ge1$, and the words $w_0^rw$ get arbitrarily long, so~\eqref{eq:increment_bound} gives
$\norm{f(g)-f(k)}\le2\varepsilon$ in the limit $r\to\infty$, for all $g,k$: $f$ would be bounded. So $m_*\ge1$.
\end{proof}

So, by~\eqref{eq:increment_bound}, with one level that does not decay uniformly the change caused by each fixed prefix stays
bounded over all suffixes, and with two it grows at most linearly: under these hypotheses a model with \orbitO{} transitions tracks only targets of increment degree
zero, and one with \orbitT{} transitions only targets of increment degree at most one.

To count the write as well, the update of a token-local model, transition and write, is written as one linear map:
the matrices $\widehat A(x)=H(A(x),b(x))=\bigl(\begin{smallmatrix}A(x)&b(x)\\0&1\end{smallmatrix}\bigr)$ of
Section~\ref{sec:setting} act on the \emph{homogenized state} $(h_t,1)$ by $(h_t,1)=\widehat A(x_t)(h_{t-1},1)$. The
model has $m$ \emph{homogenized levels} if the family $\{\widehat A(x)\}$ has $m$ levels with bounded diagonal
products; $m_*$ is then counted for this family. In this count the growth degree of the target itself forces levels:

\begin{proposition}[Growth degree]
\label{thm:homogenized_growth}
\label{thm:tracking_isometry}
Let $(M,\pi,f)$ be a task on a monoid $M$ with $V=\R^O$ and $f$ unbounded. Let a token-local $\Sigma$ with
$\sup_x\norm{\widehat A(x)}<\infty$ and $\norm{\psi(x,h)}\le L(1+\norm h)$ for all tokens $x$ and states $h$
$\varepsilon$-track it, $\varepsilon\ge0$. If $\Sigma$ has $m$ homogenized levels, then
$m\ge m_*\ge\max(\alpha(f)+1,2)$.
\end{proposition}
\begin{proof}
See Appendix~\ref{app:growth}.
\end{proof}

The home vector, tracked by $o_t=R_t^\top(o_{t-1}-d_t)$ from $0$, shows the
two counts side by side: it has one transition level, and two homogenized levels, one for the vector and one for the
constant coordinate through which the write enters. For the robot the
proposition, under its hypotheses, gives the lower bound two for both targets, as both have growth degree one. For
$K\ne\{I\}$ the increment degrees separate them: under the hypotheses of Theorem~\ref{thm:levels} the world-frame position needs at least two
transition levels and the home vector at least one.

\paragraph{Exact tracking.}
For a nonconstant target on a group, the target determines the least numbers of levels of the token-local exact
trackers with an affine state readout. Recall $(R_{\pi(u)}f)(\pi(w))=f(\pi(uw))$: the \emph{translate} $R_{\pi(u)}f$ is the target's future after the prefix
$u$, as a function of the suffix.
Let $U_f=\operatorname{span}\{R_gf:g\in M\}$ and $U_f'=\operatorname{span}\{R_gf-f:g\in M\}$. Each $R_g$ is a linear
map on functions and preserves both spaces, since $R_gR_{g'}=R_{gg'}$ and $R_g(R_{g'}f-f)=(R_{gg'}f-f)-(R_gf-f)$.

\begin{definition}
\label{def:flag_length}
A linear space $W$ of maps $M\to\R^O$ is \emph{invariant} if $R_gW\subseteq W$ for all $g\in M$. A \emph{flag} of length
$m$ of a finite-dimensional invariant space $W$ is a chain of invariant subspaces
\[
 0=W_0\subsetneq W_1\subsetneq\cdots\subsetneq W_m=W
\]
with $\sup_{g\in M}\norm{\overline R_{g,i}}<\infty$ for every $i$, in some and hence every norm on the quotient
$W_i/W_{i-1}$, where $\overline R_{g,i}$ is the linear map that $R_g$
induces on this quotient, $\overline R_{g,i}(v+W_{i-1})=R_gv+W_{i-1}$; it is well defined, as $R_g$ is
linear and maps $W_{i-1}$ into itself. The \emph{flag length}
$\lambda(W)$ is the least length of a flag of $W$; $\lambda(0)=0$, and $\lambda(W)=\infty$ if $W$ has no flag or is
infinite-dimensional.
\end{definition}

Below, $W$ is $U_f$ or $U_f'$: a space of functions on $M$, on which the operators $R_g$ act. The quotient $W_i/W_{i-1}$ holds the
coordinates that step $i$ adds when those of the earlier steps are ignored, and the $R_g$ act boundedly on each. In a
basis adapted to a flag, the $R_g$ are block upper triangular with $m$ levels with bounded diagonal products.

The operators $R_{\pi(x)}$ on $U_f$ and on $U_f'$ serve as the transitions of two models:

\begin{definition}
\label{def:translate_models}
Let $U_f$ be finite-dimensional, and let bases identify $U_f$ with $\R^{\dim U_f}$ and $U_f'$ with $\R^{\dim U_f'}$.
The \emph{translate model} on $U_f$ is the token-local state-space model (Definition~\ref{def:stok}) with state space
$\R^{\dim U_f}=U_f$, initial state $h_0=f$, transitions $A(x)=R_{\pi(x)}|_{U_f}$, no write, and readout
$h\mapsto h(1)$. The \emph{translate model with a write} on $U_f'$ is the one with state space
$\R^{\dim U_f'}=U_f'$, initial state $h_0=0$, transitions $A(x)=R_{\pi(x)}|_{U_f'}$, writes $b(x)=R_{\pi(x)}f-f$, and
readout $h\mapsto h(1)+f(1)$.
\end{definition}

So a state is the coordinate vector of a function on $M$, and a transition is the matrix of $R_{\pi(x)}$. The levels
of the models do not depend on the bases chosen, as Definition~\ref{def:growth} asks only for some basis $T$. After a
word $w$ the states are $R_{\pi(w)}f$ and $R_{\pi(w)}f-f$
(Appendix~\ref{app:growth}): the state of the translate model is the target's future after $w$, and its value at the
identity is $f(\pi(w))$. So both models track the task exactly.

\begin{theorem}
\label{prop:exact_levels}
\label{thm:exact_levels_full}
Let $(G,\pi,f)$ be a task on a group $G$ with $V=\R^O$ and $f$ nonconstant.
\begin{enumerate}
\item[\textnormal{(i)}] Let a token-local $\Sigma$ with state in $\R^S$ and an affine state readout track the task
  exactly, and let $Z\subseteq\R^{S+1}$ be the span of its homogenized states $z(w)=(h(w),1)$,
  $w\in\mathcal X^*$. There is a linear map $\Phi$ of $Z$ onto $U_f$ with
  \[
   \Phi(z(w))=R_{\pi(w)}f\qquad\text{and}\qquad\Phi\,\widehat A(x)=R_{\pi(x)}\,\Phi\ \text{ on }Z
  \]
  for all words $w$ and tokens $x$; in particular $\dim U_f'\le S$. If $\Sigma$ has $m$ transition levels, then
  $m\ge m_*\ge\lambda(U_f')$. If it has $m$
  transition levels and no write, or $m$ homogenized levels, then $m\ge m_*\ge\lambda(U_f)$.
\item[\textnormal{(ii)}] If $\lambda(U_f')<\infty$, the translate model with a write on $U_f'$ tracks the task exactly
  with $\lambda(U_f')$ transition levels. If $\lambda(U_f)<\infty$, the translate model on $U_f$ tracks it exactly with
  $\lambda(U_f)$ transition levels and as many homogenized levels. In suitable bases both have orthogonal diagonal
  blocks, so none of their levels decays uniformly.
\item[\textnormal{(iii)}] $1\le\lambda(U_f')\le\lambda(U_f)\le\lambda(U_f')+1$, with $\infty+1=\infty$.
\end{enumerate}
\end{theorem}
\begin{proof}
See Appendix~\ref{app:growth}.
\end{proof}

The states of a token-local exact tracker with an affine state readout are vectors of $\R^S$; the map $\Phi$ sends their homogenized states $(h,1)$ to the translates and the
update at a token $x$ to $R_{\pi(x)}$. So the translate model on $U_f$ is a linear image of every such tracker, and $\Phi$ maps the transition levels of the tracker to a flag of $U_f'$, the span of the differences of the
translates. A tracker with $m$
levels thus gives a flag of length at most $m$, and the translate model with a write attains the least length: the least number
of transition levels of such a tracker is $\lambda(U_f')$. Without a write it is $\lambda(U_f)$, where the translates take the place of their differences; by~(iii) a write saves
at most one level. Theorem~\ref{thm:exact_levels_full} asks only for bounded products of the diagonal blocks, so it covers \orbitT{} transitions
with any couplings; Theorem~\ref{thm:levels} assumes bounded transitions, for \orbitT{} bounded couplings. The affine readout is needed: on $\mathbb Z$ with tokens $x_t\in\{-1,1\}$, the recurrence $h_t=h_{t-1}+x_t$ from $h_0=0$ with
the readout $\abs{h_t}$ tracks
$f(k)=\abs k$ exactly, although $\lambda(U_f')=\infty$ for this target: $R_1f+R_{-1}f-2f\in U_f'$ equals $2$ at $0$ and $0$ elsewhere, and for every
$j\in\mathbb Z$ its image under $R_{-j}$ lies in $U_f'$ and equals $2$ at $j$ and $0$ elsewhere. These
functions are linearly independent, as the value at $j$ of a finite linear combination of them is twice the coefficient
of the $j$-th. So $U_f'$ is infinite-dimensional.

\paragraph{One layer and stacks.}
A stack of token-local layers in matrix form whose joins between the layers are token-local and linear, for example one in which each layer reads the
output of the layer below or a sum of the outputs of all layers below, is one layer, in a form with the sum of the
levels of its layers (proof in Appendix~\ref{app:growth}):

\begin{proposition}
\label{prop:depth}
\label{prop:levels_depth}
\label{cor:prenorm_stack}
Let $\Sigma_1,\ldots,\Sigma_r$ be token-local layers in matrix form~\eqref{eq:p2_recurrence} on $\R^{S_i}$, with states $h_{i,t}$, transitions
$A_i(x)$, write maps $B_i(x)$, readout matrices $C_i(x)$, feedthroughs $D_i(x)$ and outputs $y_{i,t}$. Let layer~$1$ receive $u_1(x_t)$ and
layer $i\ge2$ the input $J_i(x_t)(y_{1,t},\ldots,y_{i-1,t})$, with a token-local matrix $J_i(x)$, the \emph{join}. The
stack with the output $y_{r,t}$ is a token-local layer on $\R^{S_1+\cdots+S_r}$ with an affine state readout; for the state
$(h_{r,t},\ldots,h_{1,t})$, the top layer first, its transition is block upper
triangular with the diagonal blocks $A_r(x),\ldots,A_1(x)$, and it has no write if $B_1(x)u_1(x)=D_1(x)u_1(x)=0$ for every $x$. If each family $\{A_i(x)\}$ has $m_i$ levels with bounded diagonal products, the stack admits
a form with $m_1+\cdots+m_r$ transition levels.
\end{proposition}

\begin{corollary}
\label{cor:one_layer}
Let $(G,\pi,f)$ be a task on a group $G$ with $V=\R^O$ and $f$ nonconstant.
\begin{enumerate}
\item[\textnormal{(i)}] If a stack as in Proposition~\ref{prop:depth} whose layers have $m_1,\ldots,m_r$ transition levels
  tracks $(G,\pi,f)$ exactly, then $\lambda(U_f')\le m_1+\cdots+m_r$.
\item[\textnormal{(ii)}] There exists a token-local layer with \orbitO{} transitions and an affine state readout,
  allowing a write, that tracks $(G,\pi,f)$ exactly if and only if $\lambda(U_f')\le1$. For \orbitT{}
  transitions the corresponding condition is $\lambda(U_f')\le2$. In each case a single block without decay
  suffices.
\item[\textnormal{(iii)}] The robot task with turns in a closed $K\le\mathrm O(n)$, $K\ne\{I\}$, is a task on the
  group $G_K$, that is, $\pi$ is onto $G_K$. Its world-frame position $f(Q,p)=p$ has $\lambda(U_f')=\lambda(U_f)=2$, and its home vector
  $f(Q,p)=-Q^\top p$ has $\lambda(U_f')=1$ and $\lambda(U_f)=2$.
\end{enumerate}
\end{corollary}

See Appendix~\ref{app:growth} for the proof and Section~\ref{sec:exp_se} for the rigid-motion tests.
By~(ii) and~(iii), for turns in $K\ne\{I\}$, one layer with \orbitO{} transitions tracks the home vector exactly and, with an affine state readout,
not the world-frame position; one layer with \orbitT{} transitions tracks each of the two (for the world-frame position and turns in $\mathrm{SO}(n)$, explicitly Proposition~\ref{prop:tri_world}).
Without a write both targets need two transition levels: the write saves one for the home vector and none for the world-frame position, the two cases
of Theorem~\ref{thm:exact_levels_full}(iii).

For fixed-error tracking of an unbounded group target, Theorem~\ref{thm:levels} applies to the stack as one layer
(Proposition~\ref{prop:depth}): if its transition, with the blocks above the diagonal, is bounded and its readouts are
uniformly Lipschitz, then $m_1+\cdots+m_r\ge\alpha'(f)+1$.

For the world-frame position, depth can supply the second level: for turns in $\mathrm{SO}(n)$, the tracker of
Proposition~\ref{prop:tri_world} is also, up to the order of coordinates, a stack of two layers with \orbitO{}
transitions and without decay. The lower layer holds $H_t=R_{1:t}^\top$, and the upper layer sums
$H_t^\top R_t^\top d_t=R_{1:t-1}d_t$, linear in $H_t$ for each token. The $1+1$ levels of the stack are the two that
Corollary~\ref{cor:one_layer}(i) and~(iii) require. If each summand has error at most $\delta$, the error of the sum
can reach $t\delta$.

\par\endgroup

\begingroup\sloppy\begingroup\par\par\endgroup\endgroup
\begingroup\par
\section{The \orbit{} Layers}
\label{sec:orb}

\begingroup\par  %
This section builds a layer with the transition forms of Theorem~\ref{thm:bounded} and Lemma~\ref{lem:growth_bound} and runs it
on a scan with one scalar decay per head or per decay block, with the prefix products of the orthogonal or triangular factors of the transitions moved into the write and read maps. Code: \codeurl{} (experiments: \texttt{reproduction/orbit/}).

\par\endgroup
\subsection{Definition and Configurations}
\label{sec:orb_layer}

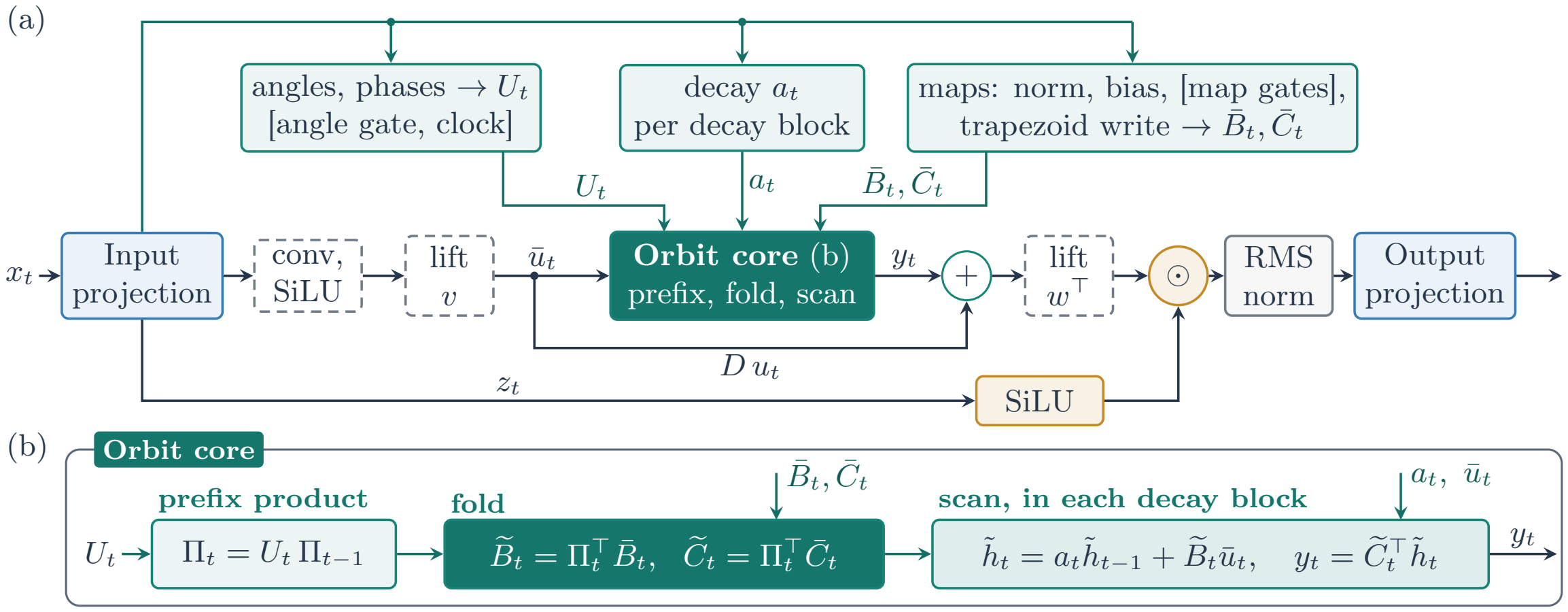
\begin{figure}[t]
\centering
\definecolor{mixink}{HTML}{26364A}
\definecolor{mixblue}{HTML}{367BB5}
\definecolor{mixteal}{HTML}{178478}
\definecolor{mixgold}{HTML}{C48A25}
\resizebox{\linewidth}{!}{%
\begin{tikzpicture}[
  font=\footnotesize, >=stealth, text=mixink,
  line/.style={->,draw=mixink,line width=.7pt},
  coeffline/.style={->,draw=mixteal!85!black,line width=.7pt},
  bus/.style={draw=mixteal!85!black,line width=.7pt},
  core/.style={draw=mixink!75,dashed,rounded corners=4pt,line width=.8pt},
  box/.style={rounded corners=2pt,minimum height=7mm,inner sep=3pt,align=center,line width=.7pt},
  projection/.style={box,draw=mixblue,fill=mixblue!10},
  coefficient/.style={box,draw=mixteal,fill=mixteal!8},
  activation/.style={box,draw=mixgold,fill=mixgold!12},
  optional/.style={box,draw=mixink!65,fill=white,densely dashed},
  edgeword/.style={inner sep=1.5pt},
  coeffword/.style={edgeword,text=mixteal!70!black},
  ttl/.style={font=\scriptsize\bfseries,text=mixteal!90!black,inner sep=1pt}
]
\path[use as bounding box] (-.05,-3.42) rectangle (16.0,2.80);
\node[anchor=north west,inner sep=0pt] at (0,2.78) {(a)};
\node[inner sep=1pt] (x) at (.15,0) {$x_t$};
\node[projection,minimum width=16mm] (inproj) at (1.40,0) {Input\\projection};
\node[optional,minimum width=11mm] (conv) at (3.10,0) {conv,\\SiLU};
\node[optional,minimum width=9mm] (liftv) at (4.55,0) {lift\\$v$};
\coordinate (drive) at (5.42,0);
\node[box,draw=mixteal,fill=mixteal!90!black,text=white,minimum width=27mm,minimum height=9mm] (corebox) at (7.55,0)
  {\textbf{\orbit{} core} (b)\\prefix, fold, scan};
\node[draw=mixteal,fill=white,circle,minimum size=5mm,inner sep=0pt,line width=.6pt] (plus) at (9.85,0) {$+$};
\node[optional,minimum width=9mm] (liftw) at (10.90,0) {lift\\$w^\top$};
\node[draw=mixgold,fill=mixgold!12,circle,minimum size=6mm,inner sep=0pt,line width=.7pt] (mul) at (12.02,0) {$\odot$};
\node[box,draw=mixink!65,fill=black!3,minimum width=11mm] (rms) at (13.05,0) {RMS\\norm};
\node[projection,minimum width=16mm] (outproj) at (14.65,0) {Output\\projection};
\node[activation,minimum width=13mm,minimum height=5mm] (silu) at (10.60,-1.28) {SiLU};
\draw[line] (x) -- (inproj);
\draw[line] (inproj) -- (conv);
\draw[line] (conv) -- (liftv);
\draw[line] (liftv) -- node[above,pos=.42,edgeword] {$\bar u_t$} (corebox);
\draw[line] (corebox) -- node[above,pos=.45,edgeword] {$y_t$} (plus);
\draw[line] (plus) -- (liftw);
\draw[line] (liftw) -- (mul);
\draw[line] (mul) -- (rms);
\draw[line] (rms) -- (outproj);
\draw[line] (outproj) -- (15.95,0);
\draw[line] (drive) -- (5.42,-.74) -- node[below,pos=.5,edgeword] {$D\,u_t$} (9.85,-.74) -- (plus.south);
\fill[mixink] (drive) circle (1.2pt);
\draw[line] (inproj.south) |- node[above,pos=.72,edgeword] {$z_t$} (silu.west);
\draw[line] (silu.east) -| (mul.south);
\node[coefficient,minimum width=30mm] (trans) at (3.95,1.72) {angles, phases $\to U_t$\\{}[angle gate, clock]};
\node[coefficient,minimum width=25mm] (decay) at (7.55,1.72) {decay $a_t$\\per decay block};
\node[coefficient,minimum width=40mm] (maps) at (11.55,1.72) {maps: norm, bias, [map gates],\\trapezoid write $\to\bar B_t,\bar C_t$};
\draw[bus] (inproj.north) -- (1.40,2.60) -- (11.55,2.60);
\draw[coeffline] (3.95,2.60) -- (trans.north);
\draw[coeffline] (7.55,2.60) -- (decay.north);
\draw[coeffline] (11.55,2.60) -- (maps.north);
\fill[mixteal!85!black] (3.95,2.60) circle (1.2pt);
\fill[mixteal!85!black] (7.55,2.60) circle (1.2pt);
\draw[coeffline] (decay.south) -- node[right,coeffword,pos=.4] {$a_t$} (corebox.north);
\draw[coeffline] (5.10,1.27) -- (5.10,.72) -- node[above,coeffword,pos=.55] {$U_t$} (6.75,.72) -- (6.75,.45);
\draw[coeffline] (10.05,1.27) -- (10.05,.72) -- node[above,coeffword,pos=.5] {$\bar B_t,\bar C_t$} (8.35,.72) -- (8.35,.45);
\draw[draw=mixink!75,rounded corners=4pt,line width=.6pt] (.62,-3.38) rectangle (15.95,-1.78);
\node[anchor=north west,inner sep=0pt] at (0,-1.60) {(b)};
\node[fill=mixteal!90!black,text=white,font=\scriptsize\bfseries,rounded corners=1.5pt,inner sep=2.5pt,anchor=west] at (.90,-1.78) {\orbit{} core};
\node[inner sep=1pt] (ut) at (.98,-2.85) {$U_t$};
\node[coefficient,minimum width=25mm] (prefix) at (2.75,-2.85) {$\Pi_t=U_t\,\Pi_{t-1}$};
\node[box,draw=mixteal,fill=mixteal!90!black,text=white,minimum width=45mm] (fold) at (6.75,-2.85)
  {$\widetilde B_t=\Pi_t^\top\bar B_t,\ \ \widetilde C_t=\Pi_t^\top\bar C_t$};
\node[coefficient,fill=mixteal!14,minimum width=57mm] (scan) at (12.35,-2.85)
  {$\tilde h_t=a_t\tilde h_{t-1}+\widetilde B_t\bar u_t,\quad y_t=\widetilde C_t^\top\tilde h_t$};
\node[ttl,anchor=south west] at (1.52,-2.47) {prefix product};
\node[ttl,anchor=south west] at (4.52,-2.47) {fold};
\node[ttl,anchor=south west] at (9.52,-2.47) {scan, in each decay block};
\draw[coeffline] (ut) -- (prefix);
\draw[coeffline] (prefix) -- (fold);
\draw[coeffline] (fold) -- (scan);
\draw[coeffline] (7.9,-2.02) node[above,coeffword,anchor=west,xshift=1pt,yshift=-1pt] {$\bar B_t,\bar C_t$} -- (7.9,-2.50);
\draw[coeffline] (14.3,-2.02) node[above,coeffword,anchor=west,xshift=1pt,yshift=-1pt] {$a_t,\ \bar u_t$} -- (14.3,-2.50);
\draw[line] (scan.east) -- node[above,pos=.5,edgeword] {$y_t$} (15.9,-2.85);
\end{tikzpicture}%
}
\caption{One \orbitO{} layer (Definition~\ref{def:orb_layer}) on its real state, without head and channel indices. \emph{(a)} The layer: the input projection stands for all quantities computed from $x_t$, and $\bar u_t$ stacks $u_t$ and $u_{t-1}$. Dashed boxes and brackets mark the convolution, the MIMO lift and the angle and map gates; these, the skip term, the output gate and the normalization are optional. \emph{(b)} The core: the fold (Lemma~\ref{lem:fold}) moves the prefix product $\Pi_t$ of the factors $U_t$ of the transitions into the write and read maps, and in each decay block the recurrence runs as a scan with the scalar decay $a_t$; $y_t$ sums over the decay blocks.}
\label{fig:orb_layer}
\end{figure}

\begingroup\par  %
The layer runs the \orbit{} transitions of Definition~\ref{def:orbit_classes} in groups of heads, one
factor $U_t^{(g)}$ per transition group, with a scalar decay per decay block. A single layer has the form of Figure~\ref{fig:orb_layer}: the recurrence of
Definition~\ref{def:orb_layer}, run through the fold of Section~\ref{sec:orb_fold}, between the usual outer parts of such a layer
\citep[Fig.~4]{rochau2026diagonal}: the input projection with an optional short convolution on the drive, the skip term, the SiLU output gate, the RMS
normalization and the output projection. Every column of a unitary-type block $Q\Lambda(\phi)$ of $k$ complex rows is a real
vector times one phase, so for $k\ge2$ these blocks form a proper subset of $\mathrm U(k)$.

\begin{definition}
\label{def:orb_layer}
\label{def:orb_groups}
Fix $H,P,N$, ranks $R=O$, $n_{\mathrm g}\mid H$ and a class of Definition~\ref{def:orbit_classes} with $N$ real rows; the layer is
an \orbitO{} layer for the class~(O) and an \orbitT{} layer for the class~(T). For each block it is fixed whether its angles are zero and, independently for the
unitary type, whether its phases are zero; $n_\theta$ and $n_\phi$ count the other angles and phases of one transition.
A layer has $H$ heads $\nu=0,\ldots,H-1$ of $P$ channels $p$ each; head $\nu$ belongs to the transition group
$g(\nu)=\lfloor \nu\,n_{\mathrm g}/H\rfloor$, whose heads share the factor $U_t^{(g)}$ of the
transition. The rows are partitioned, in the same way for all heads, into $J$ \emph{decay blocks} $j$, each a union of blocks of the
transition, and $V_t^{(g,j)}$ is the part of $U_t^{(g)}$ on decay block $j$. Each channel carries a state $h^{(\nu,p)}_t\in\R^N$
with initial state $h^{(\nu,p)}_0$, driven by
$u^{(\nu,p)}_t\in\R^R$ and read through $O$ outputs. One input projection of $x_t$, with an optional short causal depthwise convolution and SiLU on
the drive part, gives scalar drives $\hat u^{(\nu,p)}_t$, write and read maps $B_t\in\R^{N\times R}$ and $C_t\in\R^{N\times O}$ shared by all heads
(RMS-normalized over the $N$ rows, with a learned gain per row), scalars $r^\Delta_{t,\nu},r^A_{t,\nu},r^\lambda_{t,\nu},r^\gamma_t,s_{t,j}$, the inputs
$z^{(\nu,p)}_t$ of the output gate and, per transition group, raw angles $\omega_t^{(g)}\in\R^{n_\theta}$, raw phases $\psi_t^{(g)}\in\R^{n_\phi}$ and, for the class~(T), the couplings
of $U_t^{(g)}$. Further learned parameters are $b_\gamma,b_\Delta^{(\nu)},b_\lambda^{(\nu)},c_{\nu,j},D^{(\nu)}\in\R$, $b_\theta^{(g)}\in\R^{n_\theta}$,
$\zeta\in(-\pi,\pi)^{n_\phi}$, map biases $\beta_B^{(\nu)}\in\R^{N\times R}$, $\beta_C^{(\nu)}\in\R^{N\times O}$, one pair per head or one for all heads, and
the \emph{lift vectors} $v^{(\nu,p)}\in\R^R$, $w^{(\nu,p)}\in\R^O$, equal to $1$ if $R=O=1$. The drive is $u^{(\nu,p)}_t=v^{(\nu,p)}\hat u^{(\nu,p)}_t$, and $U_t^{(g)}$ is built as in Definition~\ref{def:orbit_classes} from the couplings, for the class~(T), and from the angles and phases
\begin{equation}
 \theta_t^{(g)}=\sigma(r^\gamma_t+b_\gamma)\,\kappa_t^{(g)}\bigl(\omega_t^{(g)}+b_\theta^{(g)}\bigr),\qquad
 \phi_t^{(g)}=\sigma(r^\gamma_t+b_\gamma)\,\kappa_t^{(g)}\,\zeta\odot\tanh\psi_t^{(g)},
 \label{eq:orb_angles}
\end{equation}
with $\sigma$ the logistic function (one angle gate per token), $\odot$ the entrywise product and $\kappa_t^{(g)}>0$ the clock: a constant times the mean
of the steps $\Delta_t^{(\nu)}$ of~\eqref{eq:orb_decay} over the heads of group $g$ or over all heads, or $1$ when it is off; the angle gate and the bias $b_\theta^{(g)}$ are optional: without the gate the factor $\sigma(r^\gamma_t+b_\gamma)$ is replaced by $1$, and without the bias $b_\theta^{(g)}=0$.
For every head $\nu$ with group $g=g(\nu)$ and channel $p$, the
\emph{\orbit{} layer} computes
\begin{align}
 \Delta_t^{(\nu)}&=\operatorname{softplus}(r^\Delta_{t,\nu}+b_\Delta^{(\nu)}),&
 \log a_t^{(\nu,j)}&=-\max\bigl(\varphi_A(r^A_{t,\nu}+c_{\nu,j}+s_{t,j}),10^{-4}\bigr)\,\Delta_t^{(\nu)},
 \label{eq:orb_decay}\\
 \hat B_t^{(\nu)}&=\Gamma_t^{B,\nu}\odot\bigl(B_t+\beta_B^{(\nu)}\bigr),&
 \bar C_t^{(\nu)}&=\Gamma_t^{C,\nu}\odot\bigl(C_t+\beta_C^{(\nu)}\bigr),
 \label{eq:orb_gated}\\
 A_t^{(\nu)}&=\operatorname{blockdiag}_j\bigl(a_t^{(\nu,j)}V_t^{(g,j)}\bigr),&
 \bar B_t^{(\nu)}&=\Delta_t^{(\nu)}\bigl[\lambda_t^{(\nu)}\hat B_t^{(\nu)},\ (1-\lambda_t^{(\nu)})\,A_t^{(\nu)}\hat B_{t-1}^{(\nu)}\bigr],
 \label{eq:orb_maps}\\
 h_t^{(\nu,p)}&=A_t^{(\nu)}h_{t-1}^{(\nu,p)}+\bar B_t^{(\nu)}\bar u_t^{(\nu,p)},&
 y_t^{(\nu,p)}&=\bar C_t^{(\nu)\top}h_t^{(\nu,p)}\in\R^O,
 \label{eq:orb_layer}
\end{align}
where $\varphi_A(v)=1+v$ for $v\ge0$ and $1/(1-v)$ otherwise, $10^{-4}$ is a floor on the rate and $s_{t,j}$ is shared by the heads;
a decay block can instead have no decay, $a_t^{(\nu,j)}=1$, and is then a \emph{tracking block}. The \emph{map gates}
$\Gamma_t^{B,\nu}\in\R^{N\times R}$, $\Gamma_t^{C,\nu}\in\R^{N\times O}$ are optional: on the rows of decay block $j$
every entry of $\Gamma_t^{B,\nu}$ is $1+\rho^B_{t,\nu}+\varsigma^B_{t,j}+\alpha^B_{\nu,j}$, with $\rho^B_t\in\R^H$, $\varsigma^B_t\in\R^J$ linear in $x_t$ and
$\alpha^B\in\R^{H\times J}$ learned, and $\Gamma_t^{C,\nu}$ has the same form with its own parameters; without them every entry is $1$.
The write is the trapezoid write, with
$\lambda_t^{(\nu)}=\sigma(r^\lambda_{t,\nu}+b_\lambda^{(\nu)})$, the stacked drive
$\bar u_t^{(\nu,p)}=\bigl(\begin{smallmatrix}u_t^{(\nu,p)}\\u_{t-1}^{(\nu,p)}\end{smallmatrix}\bigr)$, $u_0=0$ and $\hat B_0^{(\nu)}=0$, or the Euler write for
$\lambda_t^{(\nu)}=1$, where the second block vanishes and
$\bar B_t^{(\nu)}=\Delta_t^{(\nu)}\hat B_t^{(\nu)}$, $\bar u_t^{(\nu,p)}=u_t^{(\nu,p)}$. The initial state $h^{(\nu,p)}_0$ is zero by default and can be learned; on blocks whose write is switched off (the rows of $\hat B_t^{(\nu)}$ on them are zero) it is learned. The \emph{epilogue} forms the output
$w^{(\nu,p)\top}\bigl(y_t^{(\nu,p)}+D^{(\nu)}u_t^{(\nu,p)}\bigr)\operatorname{SiLU}\bigl(z^{(\nu,p)}_t\bigr)$ of channel $p$ of head $\nu$ and applies
one RMS normalization over the channels of all heads, with a learned gain per channel, and the output projection; the skip term $D^{(\nu)}u_t^{(\nu,p)}$, the output gate $\operatorname{SiLU}\bigl(z^{(\nu,p)}_t\bigr)$ and the normalization are optional. With \emph{one decay per head}, the decay blocks are the blocks of the transition,
$c_{\nu,j}=s_{t,j}=0$ and none or all of the blocks of a head are tracking blocks, so that all $a_t^{(\nu,j)}$ equal one decay $a_t^{(\nu)}$ and $A_t^{(\nu)}=a_t^{(\nu)}U_t^{(g)}$.
\end{definition}

With orthogonal or unitary blocks (unitary ones realified), an \orbit{} layer is in component form
(Definition~\ref{def:head}): its components are the triples of head, channel and block of the transition, each with the decay of its decay block,
and the results of Section~\ref{sec:expressivity} on decay and block sizes apply to them. The trapezoid write is that of Mamba-3 \citep{lahoti2026mamba3}. The map gates adapt the write and read gates of
\citet[Sec.~5.2]{rochau2026diagonal} to heads and decay blocks and multiply the biased maps.

\par\endgroup

\begingroup\par  %
\paragraph{Angles and phases along blocks and heads.}
A block of class~(O) with angles fixed to zero has $Q=I$. If it is of the unitary type and has free phases, it is a phase-only block; otherwise its factor is the identity,
and on its real rows the transition is the scalar decay alone, as on plain rows (Section~\ref{sec:orb_transitions}). In an \orbitO{} layer the vector $\theta_t^{(g)}\in\R^{n_\theta}$ of~\eqref{eq:orb_angles} stacks the angles of the blocks of $U_t^{(g)}$ with free angles, $k(k-1)/2$ per block, and
$\phi_t^{(g)}$ the phases of those with free phases, $k$ per block: each block is built from its own entries as in Definition~\ref{def:orbit_classes}, with $Q=\operatorname{Cay}_s(\operatorname{skew}(\cdot))$,
and $n_\theta=m\,k(k-1)/2$ for $m$ blocks with free angles. Every such block thus has its own entries of the raw angles $\omega_t^{(g)}$ and of the bias $b_\theta^{(g)}$, and all blocks of a
transition group share the angle gate and the clock. The $P$ channels of a head and the heads of a
transition group share all angles and phases, and the groups differ as follows. For the blocks of class~(O) the raw angles are linear in the input,
\[
 \omega_t^{(g)}=\bigl(\operatorname{diag}(\eta^{(g)})\,M^{(s(g))}+E^{(g)}F^{(g)}\bigr)x_t,\qquad s(g)=\lfloor g\,S/n_{\mathrm g}\rfloor,
\]
with $x_t\in\R^q$ the layer input, $S\mid n_{\mathrm g}$ \emph{angle projections} $M^{(s)}\in\R^{n_\theta\times q}$, gains $\eta^{(g)}\in\R^{n_\theta}$, equal to one for the first group of each projection and learned for the others, and
an optional term of rank at most $r$ with learned $E^{(g)}\in\R^{n_\theta\times r}$, $F^{(g)}\in\R^{r\times q}$. The $n_{\mathrm g}/S$ groups with the same $s(g)$
share one projection and can differ by gain, bias, low-rank term and clock; with $n_{\mathrm g}=H$ every head has its own transition. The raw phases
$\psi_t^{(g)}$ have the same form, with their own projections, gains and $E^{(g)}$, the same $F^{(g)}$ and, for $S<n_{\mathrm g}$, a learned bias per group.
Each transition group has its own prefix products
(Lemma~\ref{lem:fold}); for a fixed layout of blocks their cost is proportional to $n_{\mathrm g}$ and does not depend on the number of angle projections.
\par\endgroup

\begingroup\par  %
\paragraph{\orbitT{} layers.}
The class~(T) is for targets on which the effect of a prefix grows with the suffix (Theorem~\ref{thm:levels}), such as the world-frame position (Propositions~\ref{prop:world_frame} and~\ref{prop:tri_world}, Section~\ref{sec:exp_se}); the language configuration below uses the class~(O).
The library also has a mixed layer, with a transition of class~(O) on the
first $N_{\mathrm O}$ rows and one of class~(T) on the other rows; it uses the equations of Definition~\ref{def:orb_layer} with $R=O=1$ and without map gates, with write and read maps shared within each transition group.
The projection formula above then gives the raw angles of the rows of class~(O); those of the triangular blocks have their own projection per group, without gains and low-rank term, and both enter~\eqref{eq:orb_angles}.
\par\endgroup

\begingroup\par  %
\paragraph{Ranks and the lift.}
The default is $R=O=1$. For $R=O>1$ the lift vectors $v^{(\nu,p)}$ and $w^{(\nu,p)}$ of Definition~\ref{def:orb_layer} are the lift of Mamba-3
\citep{lahoti2026mamba3}, called MIMO there; every scalar drive then enters the state through a map of rank at most one \citep[Cor.~22]{rochau2026diagonal}.

\paragraph{Tracking configuration.}
In the tracking configuration the layer has tracking blocks, on which $a_t^{(\nu,j)}=1$. By Corollary~\ref{cor:cascade_decay}, in a continuous stack in component form that decides the word problem of a finite group, components with decay uniformly below one can be left out of the products of Theorem~\ref{thm:cascade}(ii), and for a stack of one layer and window bound one
so can every component with decay below one at some token.
With zero write, the readout of a tracking block is $y_t=\bar C_t^\top\Pi_th_0$ with $\Pi_t=U_t\cdots U_1$ (Lemma~\ref{lem:fold}),
so its accuracy depends on that of ordered prefix products over long sequences (Section~\ref{sec:orb_fold}).

\paragraph{Language configuration.}
In the language configuration the layer uses the learned decay law~\eqref{eq:orb_decay} on every decay block and the trapezoid write on every row. A head then has one decay per decay block:
between the one decay per head of Mamba-2 and Mamba-3 \citep{dao2024transformers,lahoti2026mamba3} and the one decay per state coordinate of Mamba \citep{gu2024mamba}.
The language rows of Section~\ref{sec:exp_lm} use it with these optional parts of Definition~\ref{def:orb_layer}: the convolution on the drive, the angle gate, the bias $b_\theta^{(g)}$ and
the clock per group, the map gates, the skip term, the output gate and the normalization.
Both configurations use the fold of Section~\ref{sec:orb_fold}, as Lemma~\ref{lem:fold} holds for every decay and write.
\par\endgroup

\begingroup\par  %
\paragraph{The constructions in the transition family.}
\label{prop:orbit_attains}%
For $k\ge2$ and $s\ge1$ the chart is onto $\mathrm{SO}(k)$ (Lemma~\ref{lem:cayley_chart}): every $Q\in\mathrm{SO}(k)$ has angles $\theta$ with
$\operatorname{Cay}_s(\operatorname{skew}(\theta))=Q$, and a direct sum of such matrices has them block by block. So when the finite groups $F_i$ of the stack of
Theorem~\ref{thm:cascade}(iii) consist of direct sums of rotations of size $k_i\ge2$ in a fixed block layout, every value of the transition map $A_i$ is an
\orbitO{} transition of orthogonal type without decay, with block size $k_i$
and such angles; the look-up of this value from the token and the lower layers, the zero write, the initial states and the readout are those of the construction.
For necessity, every value of the transition of an \orbitO{} layer
is block diagonal on fixed coordinates with blocks $aV$, where for the orthogonal type $V\in\mathrm{SO}(k)$ is a chart
value and, for the unitary type with $k$ complex rows, $V=\iota(Q\Lambda(\phi))\in\mathrm{SO}(2k)$. As
$\det(aV)\ge0$, Theorem~\ref{thm:cascade}(ii) applies to every continuous stack of \orbitO{} layers that decides the word problem of a finite group: for a suitable chain, the stage of each layer is
a quotient of a finite subgroup of the product of the groups $\mathrm{SO}(k)$ over the components of that layer (head, channel and block of the transition), with $k$ their sizes in real rows. If the decays of all decay blocks other than tracking blocks are uniformly below one, the product can be taken over the components of the tracking blocks alone (Corollary~\ref{cor:cascade_decay}(i)).
For the world-frame position with rotations in $\mathrm{SO}(n)$, $n\ge2$, the transitions of the model of Proposition~\ref{prop:tri_world} are \orbitT{}
transitions without decay, with levels $(1,n)$, as stated there.
\par\endgroup

\subsection{The Fold and the Forward Pass}
\label{sec:orb_fold}
\label{sec:value_rot}
\label{sec:orb_groups}
\label{sec:orb_reduction}

\begingroup\par  %
The recurrence of a head is treated one decay block at a time; decay blocks with the same decay at every token can be taken together, the whole head when it has one decay.
For one decay block or such a union, of $N'$ real rows, let $h_t\in\mathbb F^{n\times P}$ ($n=N'$ over $\R$, $N'/2$ over $\C$) hold these rows of the states of the $P$ channels, with
the part $U_t$ of the factor $U_t^{(g)}$ of the transition on these rows, their decay $a_t$, write maps $\bar B_t\in\mathbb F^{n\times R'}$, drives $\bar u_t\in\R^{R'\times P}$ and read
maps $\bar C_t\in\mathbb F^{n\times O}$:
\begin{equation}
 h_t=a_tU_th_{t-1}+\bar B_t\bar u_t,\qquad y_t=\operatorname{Re}(\bar C_t^*h_t).
 \label{eq:two_sided}
\end{equation}
In the layer of Definition~\ref{def:orb_layer}, $\bar B_t$ and $\bar C_t$ are these rows of the maps of~\eqref{eq:orb_maps} and~\eqref{eq:orb_gated} (over $\C$, pairs of real rows as complex rows, Section~\ref{sec:setting}). The columns of $\bar u_t$ are
the drives $\bar u_t^{(\nu,p)}$ of the $P$ channels, with $R'=R$ for the Euler write and $R'=2R$ for the trapezoid write, and the readouts $y_t^{(\nu,p)}$ of a head are the columns of the sum of the $y_t$ over its decay blocks.
The $U_t$ are invertible: orthogonal or unitary for the class~(O), block upper triangular with orthogonal diagonal blocks for the class~(T).

\begin{lemma}
\label{lem:fold}
\label{prop:value_fold}
Let $\Pi_0\in\mathrm{GL}(n,\mathbb F)$ and $U_t\in\mathrm{GL}(n,\mathbb F)$, and put
$\Pi_t=U_t\Pi_{t-1}$, $\alpha_{t,s}=\prod_{r=s+1}^ta_r$, $\widetilde B_t=\Pi_t^{-1}\bar B_t$ and
$\widetilde C_t=\Pi_t^*\bar C_t$. Then $\tilde h_t=\Pi_t^{-1}h_t$ satisfies
\begin{equation}
 \tilde h_t=a_t\tilde h_{t-1}+\widetilde B_t\bar u_t,\qquad
 \tilde h_0=\Pi_0^{-1}h_0,\qquad
 y_t=\operatorname{Re}\bigl(\widetilde C_t^*\tilde h_t\bigr),
 \label{eq:fold_scan}
\end{equation}
and $h_t=\Pi_t\tilde h_t$. The outputs of~\eqref{eq:two_sided} are
\begin{equation}
 y_t=\operatorname{Re}\Bigl(\alpha_{t,0}\widetilde C_t^*\tilde h_0+\sum_{s=1}^t\alpha_{t,s}\widetilde C_t^*\widetilde B_s\bar u_s\Bigr),
 \qquad \widetilde C_t^*\widetilde B_s=\bar C_t^*\,U_t\cdots U_{s+1}\,\bar B_s .
 \label{eq:fold_io}
\end{equation}
If $\Pi_0$ and every $U_t$ lie in $\mathrm U(n,\mathbb F)$, then $\Pi_t^{-1}=\Pi_t^*$ and
$\widetilde B_t=\Pi_t^*\bar B_t$.
\end{lemma}
\begin{proof}
$\Pi_t$ is invertible and $\Pi_t^{-1}U_t=\Pi_{t-1}^{-1}$. Multiplying~\eqref{eq:two_sided} by $\Pi_t^{-1}$ gives
$\tilde h_t=a_t\tilde h_{t-1}+\widetilde B_t\bar u_t$, with $\tilde h_0=\Pi_0^{-1}h_0$ and $h_t=\Pi_t\tilde h_t$ by definition, and
$\bar C_t^*h_t=\bar C_t^*\Pi_t\tilde h_t=\widetilde C_t^*\tilde h_t$. By induction, using $a_t\alpha_{t-1,s}=\alpha_{t,s}$ and
$\alpha_{t,t}=1$, $\tilde h_t=\alpha_{t,0}\tilde h_0+\sum_{s=1}^t\alpha_{t,s}\widetilde B_s\bar u_s$; applying $\widetilde C_t^*$ and
$\widetilde C_t^*\widetilde B_s=\bar C_t^*\Pi_t\Pi_s^{-1}\bar B_s$, $\Pi_t\Pi_s^{-1}=U_t\cdots U_{s+1}$, gives~\eqref{eq:fold_io}.
If $\Pi_0,U_t\in\mathrm U(n,\mathbb F)$, then $\Pi_t\in\mathrm U(n,\mathbb F)$, so $\Pi_t^{-1}=\Pi_t^*$ and
$\widetilde B_t=\Pi_t^*\bar B_t$.
\end{proof}

For the trapezoid write, $\Pi_t^{-1}U_t=\Pi_{t-1}^{-1}$ gives
$\widetilde B_t=\Delta_t\bigl[\lambda_t\Pi_t^{-1}\hat B_t,\ (1-\lambda_t)a_t\Pi_{t-1}^{-1}\hat B_{t-1}\bigr]$: its second block is a
multiple of the folded $\hat B_{t-1}$ of the previous token, so within one fold each folded $\hat B_t$ serves the write at $t$ and the lagged write at $t+1$.

For commuting phase-only blocks the fold is the rotation fold that Mamba-3 calls the
RoPE trick \citep{lahoti2026mamba3}; \orbit{} extends it to non-commuting prefixes. Figure~\ref{fig:orb_algorithm} gives the computation for \orbitO{}. The polar step in its step~3, one Newton--Schulz step, is the identity on orthogonal and unitary matrices and reduces a small deviation $\norm{E_c^*E_c-I}$ to second order; in fp32 it limits the growth of this deviation in the carried prefix, so that $\Pi_t^*$ stays close to $\Pi_t^{-1}$. \enlargethispage{\baselineskip}In a test with synthetic transitions, the largest absolute entry of $\Pi_t^*\Pi_t-I$ over all prefixes to length $16384$ is $2.4\cdot10^{-13}$ in double and $1.3\cdot10^{-5}$ in single precision (Appendix~\ref{app:exp_prefix}). The rounding and storage details of the box are in Appendix~\ref{app:proofs_layer}.
\par\endgroup

\begin{figure}[t]
\centering
\fbox{\begin{minipage}{\dimexpr\linewidth-2\fboxsep-2\fboxrule\relax}\small
\setlength{\abovedisplayskip}{3pt}\setlength{\belowdisplayskip}{3pt}\setlength{\abovedisplayshortskip}{2pt}\setlength{\belowdisplayshortskip}{2pt}
\textbf{Forward pass of one \orbitO{} layer} on $x_1,\ldots,x_L$ with $R=O=1$; chunks $c\ge0$ of $64$ tokens.
\begin{enumerate}\setlength{\itemsep}{2pt}\setlength{\parsep}{0pt}\setlength{\topsep}{2pt}
\item \emph{Maps}, all $t$ at once: $U_t$ (chart, fp32), $a_t$, $\Delta_t$, $\lambda_t$, $\hat B_t$, $\bar C_t$, $u_t$, $z_t$ by Definition~\ref{def:orb_layer}.
\item \emph{Prefix per chunk} (fp32), the chunks at once and the tokens of a chunk in order:
  $\Pi^c_t=U_t\Pi^c_{t-1}$, $\Pi^c=I$ before the first token of the chunk; $E_c$ is $\Pi^c_t$ at the last token of chunk $c$.
\item \emph{Prefix carry} (fp32), over the chunks in order: $\Psi_0=I$, $\Psi_{c+1}=\tfrac12(3E_c-E_cE_c^*E_c)\,\Psi_c$
  (one polar step on $E_c$).
\item \emph{Fold} (fp32): $\Pi_t=\Pi^c_t\Psi_c$ for $t$ in chunk $c$, $\Pi_t^*\hat B_t$ and $\widetilde C_t=\Pi_t^*\bar C_t$ (Lemma~\ref{lem:fold}).
\item \emph{Scan} with one scalar decay $a_t$ per head or per decay block:\newline \eqref{eq:fold_scan} with $\widetilde B_t=\Delta_t\bigl[\lambda_t\Pi_t^*\hat B_t,\ (1-\lambda_t)a_t\Pi_{t-1}^*\hat B_{t-1}\bigr]$ (Euler: the first block alone, $\bar u_t=u_t$).
\item \emph{Epilogue} of Definition~\ref{def:orb_layer}.
\end{enumerate}
\end{minipage}}
\caption{Forward pass of the \orbitO{} layer (code: \texttt{ssm/orbit.py}, \texttt{kernels/cumprod/}).}
\label{fig:orb_algorithm}
\label{fig:orb_fold}
\end{figure}

\begingroup\par  %
\paragraph{The fold in \orbitT{}.}
On its rows of class~(O) an \orbitT{} layer follows Figure~\ref{fig:orb_algorithm}. On the triangular rows no prefix is carried across chunks, since the condition number of a global prefix can grow with $t$
(Section~\ref{sec:orb_exec}): Lemma~\ref{lem:fold} is applied to each chunk by itself. For a chunk $c$ with the tokens $\tau+1,\ldots,\tau'$, omit step~3 of Figure~\ref{fig:orb_algorithm} and replace steps~2, 4 and~5:
\begin{enumerate}\setlength{\itemsep}{1pt}\setlength{\parsep}{0pt}\setlength{\topsep}{2pt}
\item[2.] $\Pi^c_t=U_t\cdots U_{\tau+1}$ with $\Pi^c_\tau=I$, and $(\Pi^c_t)^{-1}$ in closed form from the orthogonal prefix products $P_t,P'_t$ of the two levels and the running sum $Z_t$ (Proposition~\ref{thm:prefix}).
\item[4.] $\widetilde B_t=\Delta_t\bigl[\lambda_t(\Pi^c_t)^{-1}\hat B_t,\ (1-\lambda_t)a_t(\Pi^c_{t-1})^{-1}\hat B_{t-1}\bigr]$ and $\widetilde C_t=(\Pi^c_t)^\top\bar C_t$ (Euler: first block).
\item[5.] The scan~\eqref{eq:fold_scan} runs over the chunk on $\tilde h^c_t=(\Pi^c_t)^{-1}h_t$. It starts from $\tilde h^c_\tau=h_\tau$, the state at the end of the previous chunk ($h_0$ for the first chunk), in which the transitions up to $\tau$ are already applied (with one global prefix, $h_\tau=\Pi_\tau\tilde h_\tau$ in Lemma~\ref{lem:fold}). After its last token, $h_{\tau'}=\Pi^c_{\tau'}\tilde h^c_{\tau'}$ is formed for the next chunk, so no prefix over several chunks is formed or inverted.
\end{enumerate}
\par\endgroup{}

\subsection{Separable Forms and Bounded Factors}
\label{sec:orb_exec}
\label{sec:orb_tri}
\begingroup\par  %

For zero initial state, chunked scalar-decay kernels such as SSD \citep{dao2024transformers} evaluate
$y_t=\sum_{1\le s\le t}\alpha_{t,s}\,c_t^\top b_su_s$: a scalar mask $\alpha_{t,s}=\prod_{s<r\le t}a_r$ times the product of a real read operand $c_t$ and a real write operand $b_s$,
one per position and each of one column or, in the scan of \citet{rochau2026diagonal}, of several. Transitions $A_t$ run on such a kernel if, for fixed $V_t$, $W_s$ and $\alpha_{t,s}$,
$C_t^*A_t\cdots A_{s+1}B_s=\alpha_{t,s}(V_t^*C_t)^*(W_sB_s)$ for all
read and write maps $C_t,B_s$, that is, if $A_t\cdots A_{s+1}=\alpha_{t,s}V_tW_s$, a \emph{separable form}. Over $\R$ the kernel is then called with the read $c_t=V_t^\top C_t$ and the write $b_s=W_sB_s$; a model over $\C$ runs through its realification (Section~\ref{sec:setting}), whose factors $\iota(V_t)$ and $\iota(W_s)$ have the norms of $V_t$ and $W_s$. For $A_t=a_tU_t$ the fold of Lemma~\ref{lem:fold} is a separable form,
with $V_t=\Pi_t$ and $W_s=\Pi_s^{-1}$: this is~\eqref{eq:fold_io}, whose first term, the contribution of the initial state, is the case $s=0$. The norms of $V_t$ and $W_s$ bound the amplification of
absolute errors in $C_t$ and $B_s$ when the operands $V_t^*C_t$ and $W_sB_s$ of the scan are formed.

\begin{theorem}
\label{thm:exec}
\label{thm:orb_execution}
\label{prop:output_bound}
\label{cor:decay}
\label{prop:lyapunov_scalar}
\label{lem:separable_frame}
\label{cor:ssd_amplification}
Let
  $\mathcal F\subset\mathrm{GL}(n,\mathbb F)$ and $K_*\in[1,\infty]$ be the
  supremum of $\kappa_2$ over products of members of $\mathcal F$. If, for a
  sequence $A_1,A_2,\ldots\in\mathcal F$, square $V_t,W_t$ and scalars
  $\alpha_{t,s}>0$ with $\alpha_{t,t}=1$ satisfy
  $A_t\cdots A_{s+1}=\alpha_{t,s}V_tW_s$ for $0\le s\le t$, then $W_t=V_t^{-1}$, $\alpha_{t,s}=\prod_{s<r\le t}a_r$ with
  $a_r=\alpha_{r,r-1}$, and $A_tV_{t-1}=a_tV_t$. There is $\mu<\infty$ such that
  every sequence in $\mathcal F$ admits such $V_t$, $W_t$ and $\alpha_{t,s}$ with $\norm{V_t},\norm{V_t^{-1}}\le\mu$ for all $t$
  if and only if $K_*<\infty$, that is, by Theorem~\ref{thm:bounded}(ii),
  if and only if $\mathcal F$ is scaled orthogonal or unitary in one fixed
  basis $T$; then one may take $V_t=TU(A_t)\cdots U(A_1)$ and
  $\mu=\max(\norm T,\norm{T^{-1}})$.
\end{theorem}
\begin{proof}
For $s=t$ the identity gives $V_tW_t=I$, so $W_t=V_t^{-1}$; for $s=t-1$,
$A_t=a_tV_tV_{t-1}^{-1}$, that is, $A_tV_{t-1}=a_tV_t$. Comparing $A_t(A_{t-1}\cdots A_{s+1})$ with $A_t\cdots A_{s+1}$ gives
$\alpha_{t,s}=a_t\alpha_{t-1,s}$, so $\alpha_{t,s}=\prod_{s<r\le t}a_r$ from $\alpha_{s,s}=1$.
If $\norm{V_t},\norm{V_t^{-1}}\le\mu$, then $\kappa_2(A_t\cdots A_{s+1})=\kappa_2(V_tV_s^{-1})\le\mu^4$ for every sequence and all $s\le t$, and every product of members of $\mathcal F$ is of this form, so $K_*<\infty$. Conversely, let $K_*<\infty$; by
Theorem~\ref{thm:bounded}(ii), $T^{-1}AT=a(A)U(A)$ with $U(A)$ unitary for all $A\in\mathcal F$. Then $V_0=T$,
$V_t=TU(A_t)\cdots U(A_1)$, $W_t=V_t^{-1}$ and $\alpha_{t,s}=\prod_{s<r\le t}a(A_r)$ satisfy
$A_t\cdots A_{s+1}=\alpha_{t,s}V_tV_s^{-1}$ and $\norm{V_t},\norm{V_t^{-1}}\le\max(\norm T,\norm{T^{-1}})$.
\end{proof}

For the repeated transition $A=\operatorname{diag}(\tfrac12,\tfrac14)$, $\kappa_2(A^t)=2^t$, so with one mask for both coordinates the two factors cannot both stay bounded,
while with one mask per coordinate they can be $1$. For \orbitO{} the theorem holds with $T=I$, $V_t=\Pi_t$ ($\Pi_0=I$) and $\mu=1$, for a head with one positive decay and, with
several decays, for each decay block. For \orbitT{} with couplings of norm at most $c$, $\kappa_2(\Pi_t)\le(1+ct)^2$ (Proposition~\ref{thm:prefix}), of this order for the repeated shear $Q_1=Q_2=1$, $X=c>0$.
Under a global fold the product of the norms of the folded read and write maps at token $t$ can be $\kappa_2(\Pi_t)$ times that of the maps, and the bound on the absolute error from rounding the
operands grows with it, which is why the inverse prefixes on the triangular rows are formed within chunks.
\par\endgroup

\par\endgroup

\section{Experiments}
\setcounter{topnumber}{3}\renewcommand\topfraction{.9}\renewcommand\bottomfraction{.7}\renewcommand\textfraction{.1}\renewcommand\floatpagefraction{.6}
\label{sec:experiments}
\label{sec:orb_experiments}
\begingroup\par  %
We test the predictions of Sections~\ref{sec:expressivity} and~\ref{sec:exp_tri} on word problems of finite groups (Section~\ref{sec:exp_groups}) and on rigid motion (Section~\ref{sec:exp_se}), and train the layer as a language model at $250$M and $500$M parameters (Section~\ref{sec:exp_lm}).

\par\endgroup

\subsection{Finite Groups}
\label{sec:exp_groups}

\begingroup\par  %
\paragraph{Protocol.}
Each token is a group element, and the output after every token is the running product, a classification among the elements of the group \citep{liu2023shortcuts, merrill2024illusion}. All trained models have width $128$ and one training recipe: a curriculum over the lengths $8$ to $128$, then $3000$ steps at length $512$ with a smaller rate decaying to zero, a fifth of the steps or less (Appendix~\ref{app:exp_groups}); seeds $0$ to $4$ of every cell are reported. A seed is \emph{solved at length $n$} if at least $95\%$ of its $64$ test words of length $n$ are correct at every position; Table~\ref{tab:exp_groups_element} gives $n=512$, the longest training length, and $n=4096$ and $16384$, $8$ and $32$ times longer. Appendix~\ref{app:exp_groups} gives the baseline implementations and their changes from the default settings; \orbitO{} is the tracking configuration (Section~\ref{sec:orb_layer}) with the changes stated in each set-up. The statements concern a decision margin on all words (Definition~\ref{def:group_tracking}), the experiments the accuracy on sampled words of finite length; the trained \orbitO{} layers and stacks are continuous stacks in component form (Definitions~\ref{def:head} and~\ref{def:continuous_stack}).

\paragraph{One layer.}
\emph{Prediction.} A continuous one-layer stack whose blocks have size $k$ and values in $\mathrm{SO}(k)$ decides $A_5$ only if $k\ge3$ and $S_5$ only if $k\ge5$ (necessity), and one block of these \emph{least sizes} suffices, without decay and write (existence; Corollary~\ref{cor:block_size}(ii),(iii)). The transitions of Mamba-2 are real diagonal and those of Mamba-3 complex diagonal, so they commute, and continuous stacks of such layers decide neither $A_5$ nor $S_5$ at any depth (necessity, Corollary~\ref{cor:cascade}(ii)). One DeltaProduct layer with $n_h$ generalized Householder steps per token that allows exact reflections ($\beta=2$) and identity steps ($\beta=0$) decides $A_5$ for $n_h\ge2$ and $S_5$ for $n_h\ge4$ (existence, \citealp[App.~B, Thm.~4]{siems2025deltaproduct}), the least numbers of reflections per token in a faithful orthogonal representation (Appendix~\ref{app:exp_groups}).
\emph{Set-up.} \orbitO{} is one layer in the tracking configuration (Section~\ref{sec:orb_layer}) without output gate, output normalization and normalization layer, with $8$ blocks of size $k$ and values in $\mathrm{SO}(k)$, decay one, zero write and a learned initial state. DeltaNet applies one generalized Householder step per token (Appendix~\ref{app:exp_groups}).
\emph{Result} (Table~\ref{tab:exp_groups_element}, upper part). From the least size on \orbitO{} is solved at all three lengths in every seed, and below it at none of them in any seed. Mamba-2 and Mamba-3 solve neither group. DeltaProduct is solved at length $512$ in every seed from the $n_h$ of these constructions on, $n_h\ge2$ for $A_5$ and $n_h=4$ for $S_5$, and at length $16384$ in at most two seeds.

\begin{table}[!tb]
\centering\footnotesize\renewcommand{\arraystretch}{0.92}
\caption{\footnotesize Word problems of $A_5$ and $S_5$ under the protocol: seeds, of five, solved at lengths $512$, $4096$ and $16384$; a row that names several models holds for each of them. \emph{Two and eight layers}: normalization and an MLP in every layer, all layers trained together.}
\label{tab:exp_groups_element}\label{tab:exp_blocksize}\label{tab:exp_inhyp}
\scriptsize
\setlength{\tabcolsep}{3pt}
\begin{tabular}{@{}l|ccc|ccc@{}}
\toprule
 & \multicolumn{3}{c|}{$A_5$} & \multicolumn{3}{c}{$S_5$} \\
Model & $512$ (train) & $4096$ & $16384$ & $512$ (train) & $4096$ & $16384$ \\
\midrule
\multicolumn{7}{@{}l}{\emph{One layer}} \\
\orbitO{}, $k=2$ & $0$ & $0$ & $0$ & $0$ & $0$ & $0$ \\
\orbitO{}, $k=3,4$ & $5$ & $5$ & $5$ & $0$ & $0$ & $0$ \\
\orbitO{}, $k=5,6,8$ & $5$ & $5$ & $5$ & $5$ & $5$ & $5$ \\
DeltaProduct, $n_h=2$ & $5$ & $3$ & $0$ & $0$ & $0$ & $0$ \\
DeltaProduct, $n_h=3$ & $5$ & $5$ & $1$ & $0$ & $0$ & $0$ \\
DeltaProduct, $n_h=4$ & $5$ & $5$ & $2$ & $5$ & $3$ & $0$ \\
LSTM & $3$ & $1$ & $0$ & $0$ & $0$ & $0$ \\
DeltaProduct $n_h=1$, DeltaNet & $0$ & $0$ & $0$ & $0$ & $0$ & $0$ \\
Mamba-2, Mamba-3, Transformer & $0$ & $0$ & $0$ & $0$ & $0$ & $0$ \\
\midrule
\multicolumn{7}{@{}l}{\emph{Two layers}} \\
Mamba-2, Mamba-3, DeltaNet, Transformer & $0$ & $0$ & $0$ & $0$ & $0$ & $0$ \\
\midrule
\multicolumn{7}{@{}l}{\emph{Eight layers}} \\
Mamba-2, Mamba-3, DeltaNet, Transformer & $0$ & $0$ & $0$ & $0$ & $0$ & $0$ \\
\orbitO{}, $k=2$ & $0$ & $0$ & $0$ & $0$ & $0$ & $0$ \\
\bottomrule
\end{tabular}
\end{table}

\paragraph{Depth.}
\label{sec:exp_depth}
\emph{Prediction.} A continuous stack of $d$ layers whose transitions commute pairwise within each layer decides only solvable groups of derived length at most $d$ (necessity), and some such stack decides each of them (existence; Corollary~\ref{cor:cascade}(ii)): the least depth is $2$ for $A_4$, and there is none for $A_5$ and $S_5$; a continuous stack whose blocks all have size at most $2$ decides neither at any depth (Corollary~\ref{cor:cascade}(iii)). Some two-layer stack in component form with one component each, of sizes $2$ and $3$ with values in $\mathrm{SO}(2)$ and $\mathrm{SO}(3)$, decides $S_5$ (existence, Corollary~\ref{cor:block_size}(iii)); on the chain $S_5>A_5>1$ its layer~$1$ holds the sign and its layer~$2$ the factor of the product in $A_5$ (Theorem~\ref{thm:cascade}(iii); Figure~\ref{fig:cascade_s5}, with the sign as a rotation by $0$ or $\pi$ in $\mathrm{SO}(2)$).
\emph{Set-up.} Stacks with normalization and an MLP in every layer, all layers trained together under the protocol: Mamba-2, Mamba-3, DeltaNet and the transformer with two and with eight layers; \orbitO{} with blocks of size $2$, whose transitions commute, with eight layers on $A_5$ and $S_5$ and with one and two layers on $A_4$; and for $S_5$ the \orbitO{} stack with sizes $2$ and $3$ in layers~$1$ and~$2$.
\emph{Result} (Table~\ref{tab:exp_groups_element}, lower part). No two- or eight-layer stack in the table is solved on $A_5$ or $S_5$ in any seed at any of the three lengths, nor is the \orbitO{} stack for $S_5$ with sizes $2$ and $3$. On $A_4$ one layer with blocks of size $2$ is solved in no seed, and two such layers at length $512$ in $4$ of $5$ seeds and at $4096$ in none. With a hand-written first layer that gives the sign $s_{t-1}$ before each token $\sigma_t$ (given $\sigma_t$, equivalent to the sign $s_t$ of Figure~\ref{fig:cascade_s5}), the one-layer model with $k=3$ as layer~$2$ is solved on $S_5$ at lengths $512$ and $4096$ in every seed and at $16384$ in none, and without the sign at no length (Appendix~\ref{app:exp_groups}).

\par\endgroup

\begingroup\par  %
\paragraph{Decay.}
\emph{Prediction.} A continuous stack in component form whose decays are all at most some $a<1$ decides no nontrivial finite group, and in one layer of window bound $1$ only the components with decay one at every token carry the group (necessity, Corollary~\ref{cor:cascade_decay}(i),(ii)). One layer in component form and of window bound $\ell$ with zero write, decay at most $a<1$ on every component at every window and $L$-Lipschitz readouts keeps a margin $\gamma$ on all nonempty words of length at most $n>\ell$ of a nontrivial group only if $\gamma\le L\norm{h_0}a^{n-\ell}$ (Corollary~\ref{cor:cascade_decay}(iii)).
\emph{Set-up.} The layer of Table~\ref{tab:exp_groups_element} with $k=3$ on $A_5$ ($\ell=1$), with the decay law~\eqref{eq:orb_decay} on its blocks, learned or capped at $c=0.999$ or $c=0.99$.
\emph{Result.} With the learned law $4$ of $5$ seeds are solved at length $16384$; the product of their decays over a word of the last test batch is at least $0.989$, on average at least $1-7\cdot10^{-7}$ per token. With $c=0.999$, $3$ seeds are solved at length $4096$ and none at $16384$; with $c=0.99$ all $5$ at length $512$ and none at $2048$. In the eight capped runs solved at length $512$, the decay equals the cap at every token of the last test batch, and the smaller cap gives the shorter solved length, in agreement with the dependence of the margin bound on the decay in Corollary~\ref{cor:cascade_decay}(iii). The three other seeds of the first two arms have a geometric mean of their decay factors below $0.65$ and are not solved at length $512$.

\par\endgroup

\subsection{Rigid Motion}
\label{sec:exp_se}

\begingroup\par  %
\paragraph{Home vector and world-frame position.}
The robot of Section~\ref{sec:exp_tri} moves in the plane and in space, with poses in $\mathrm{SE}(n)$ for $n=2$ and $n=3$ and Gaussian steps and turns, and its move $j$ is reported as two tokens, the \emph{step token} $x_{2j-1}=(I,d_j)$ and then the \emph{turn token} $x_{2j}=(R_j,0)$, the two token types of Proposition~\ref{prop:world_frame}; lengths count tokens. Every model reads a token as the vector of the entries of $(R-I)/0.1$ and $d/0.1$, and the targets, given after every token and learned separately, are the home vector $o_t$, the start in the robot's frame, and the world-frame position $p_t$.
\emph{Prediction.} On the task of Section~\ref{sec:exp_tri}, with bounded steps, both targets have growth degree one, and the increment degree is zero for $o_t$ and one for $p_t$: a token-local model with transition levels, bounded transitions and uniformly Lipschitz readouts that $\varepsilon$-tracks $o_t$ has at least one level that does not decay uniformly, and one that $\varepsilon$-tracks $p_t$ at least two (Theorem~\ref{thm:levels}). For exact token-local tracking with an affine state readout these numbers are attained with a write, and without a write the least number is two for both targets (Theorem~\ref{thm:exact_levels_full}(i),(ii), Corollary~\ref{cor:one_layer}(iii)). So some layer with \orbitO{} transitions and a write tracks $o_t$ exactly, and some layer with \orbitT{} transitions tracks each target exactly (Corollary~\ref{cor:one_layer}(ii)), $p_t$ by $n$ blocks of the triangular class with levels $(1,n)$ and no write (Proposition~\ref{prop:tri_world}). No model of finite window with bounded powers of its transition at repeated step tokens and a Lipschitz readout $\varepsilon$-tracks $p_t$, for any $\varepsilon$, on all words in tokens $(R,0)$ and $(I,d)$ with $(R-I)d\ne0$ (Proposition~\ref{prop:world_frame}); these hypotheses hold for one \orbitO{} layer and, among the baselines, for Mamba-2, Mamba-3 and DeltaProduct, whose transitions have norm at most one (Appendix~\ref{app:exp_se}).
\emph{Models.} Both \orbit{} layers are library layers in the tracking configuration with the angle gate, and all their maps are learned. The \orbitO{} layer has one block in $\mathrm{SO}(n)$ and a write. The \orbitT{} layer, the mixed layer of Section~\ref{sec:orb_layer}, has $n$ triangular blocks with two levels of sizes $(n,n)$, without a write and with a learned initial state whose second level is fixed to $e_p$ in channel~$p$, and two blocks of class~(O) in $\mathrm{SO}(n)$ with a write (Section~\ref{sec:orb_layer}); the block of Proposition~\ref{prop:tri_world} is such a triangular block with transitions $I$ and $R^\top$ of its two levels and coupling $e_1d^\top$ at a token $(R,d)$, restricted to the first coordinate of its first level. The baselines are Mamba-2, Mamba-3, DeltaProduct, an LSTM, a GRU and a one-layer transformer, each of width $32$ between an affine input map and an affine output map. All models are trained by one protocol, with the rate chosen per cell on a pilot seed that is not reported (Appendix~\ref{app:exp_se}).
The statements above hold for every $D>0$, and with $D$ the largest step norm in the data every sampled word is a word of the robot task. Tracking bounds the error uniformly over all nonempty words (Definition~\ref{def:group_tracking}); the experiments measure the relative position error over the last quarter of sampled words of finite length, and a seed is \emph{accurate} if this error at length $4096$ is below $0.05$.
\emph{Result} (Table~\ref{tab:exp_se}). The \orbit{} rows agree with the prediction: \orbitO{} is accurate on $o_t$ in every seed and on $p_t$ in none; \orbitT{} is accurate on both in every seed, in the plane and in space. The mean errors of the accurate cells grow with the length, up to $65536$, $128$ times the training length. No baseline is accurate on either target, on $p_t$ for Mamba-2, Mamba-3 and DeltaProduct consistent with Proposition~\ref{prop:world_frame}.

\begin{table}[!tb]
\centering\footnotesize\renewcommand{\arraystretch}{0.92}
\caption{\footnotesize Rigid motion, step and turn tokens, five seeds: accurate seeds (relative position error below $0.05$ at length $4096$); in parentheses the mean error over the seeds at lengths $4096$ and $65536$. Model parameters, $\mathrm{SE}(2)$ / $\mathrm{SE}(3)$: \orbitO{} $147$ / $553$, \orbitT{} $391$ / $1{,}614$, baselines $6.6$k to $10.8$k.}
\label{tab:exp_se}\label{tab:exp_library}
\scriptsize
\setlength{\tabcolsep}{3pt}
\begin{tabular}{@{}lcccc@{}}
\toprule
 & \multicolumn{2}{c}{$\mathrm{SE}(2)$} & \multicolumn{2}{c}{$\mathrm{SE}(3)$} \\
\cmidrule(lr){2-3}\cmidrule(lr){4-5}
Model & $o_t$ & $p_t$ & $o_t$ & $p_t$ \\
\midrule
\orbitO{} & $5$ ($0.0023$; $0.021$) & $0$ ($2.0$; $5.1$) & $5$ ($0.028$; $0.11$) & $0$ ($1.7$; $2.9$) \\
\orbitT{} & $5$ ($0.0031$; $0.073$) & $5$ ($0.0037$; $0.036$) & $5$ ($0.010$; $0.043$) & $5$ ($0.015$; $0.057$) \\
\midrule
Mamba-2 & $0$ ($0.99$; $1.0$) & $0$ ($0.98$; $1.0$) & $0$ ($0.99$; $1.0$) & $0$ ($1.0$; $1.0$) \\
Mamba-3 & $0$ ($0.72$; $0.99$) & $0$ ($1.3$; $1.0$) & $0$ ($0.98$; $1.0$) & $0$ ($1.2$; $1.0$) \\
DeltaProduct & $0$ ($0.77$; $0.98$) & $0$ ($0.68$; $1.0$) & $0$ ($0.99$; $1.0$) & $0$ ($1.0$; $1.0$) \\
LSTM & $0$ ($0.59$; $0.98$) & $0$ ($1.0$; $1.0$) & $0$ ($0.73$; $0.98$) & $0$ ($1.1$; $1.0$) \\
GRU & $0$ ($0.65$; $0.98$) & $0$ ($0.99$; $1.0$) & $0$ ($0.77$; $0.98$) & $0$ ($1.1$; $1.0$) \\
Transformer & $0$ ($1.0$; $1.0$) & $0$ ($0.99$; $1.0$) & $0$ ($1.0$; $1.0$) & $0$ ($1.0$; $1.0$) \\
\bottomrule
\end{tabular}
\end{table}

\par\endgroup

\subsection{Language Modelling}
\label{sec:exp_lm}
\label{sec:exp_fineweb}
\begingroup\par  %
The three \orbit{} models use the language configuration with $24$ heads ($32$ at $500$M), one transition group per head and decay blocks of four rows: half of the $128$ rows are in orthogonal-type blocks of size $2$ or $4$ and half have the scalar decay alone, and the third model adds the MIMO lift with $R=O=2$ to block size $2$ (Definitions~\ref{def:orbit_classes} and~\ref{def:orb_layer}).
Table~\ref{tab:exp_lm} gives the loss on the held-out test shard and the downstream scores at $250$M parameters after $10$B tokens of FineWeb-Edu \citep{penedo2024fineweb} and at $500$M parameters after $20$B tokens (Llama-3.1 tokenizer; Appendix~\ref{app:exp_lm}).
{}

\begin{table}[!tb]
\centering\footnotesize\setlength{\tabcolsep}{2.1pt}\renewcommand{\arraystretch}{0.92}
\caption{\footnotesize Language modelling, one seed per row: loss in nats per token on the test shard with its perplexity, accuracy (\%) on seven zero-shot tasks with their mean, and mean accuracy (\%) on six retrieval tasks (per task in Table~\ref{tab:app_lm_tasks}). The best value of a size is bold, the second underlined.}
\label{tab:exp_lm}
\begin{tabular}{@{}lccccccccccc@{}}
\toprule
 & \multicolumn{2}{c}{Test} & \multicolumn{8}{c}{Zero-shot} & Retr. \\
\cmidrule(lr){2-3}\cmidrule(lr){4-11}
Model & loss & ppl. & LMB. & Hella. & PIQA & ARC-E & ARC-C & Wino. & OBQA & Mean & mean \\
\midrule
\multicolumn{12}{@{}l}{$250$M parameters, $10$B tokens}\\
Transformer & $2.8930$ & $18.05$ & $31.36$ & $36.45$ & $65.34$ & $56.31$ & $27.13$ & $48.46$ & $20.40$ & $40.78$ & $\mathbf{29.30}$ \\
Gated DeltaNet-2 & $2.8265$ & $16.89$ & $\mathbf{34.62}$ & $39.09$ & $67.25$ & $58.75$ & $27.47$ & $50.91$ & $22.40$ & $42.93$ & \underline{$24.67$} \\
Mamba-2 & $2.8415$ & $17.14$ & $31.36$ & $39.42$ & $66.76$ & \underline{$60.10$} & $26.88$ & $49.72$ & \underline{$22.80$} & $42.43$ & $22.69$ \\
Mamba-3 SISO & $2.8304$ & $16.95$ & $32.39$ & $39.53$ & \underline{$67.30$} & $59.09$ & $26.11$ & $50.43$ & $22.40$ & $42.47$ & $22.96$ \\
Mamba-3 MIMO & $2.8239$ & $16.84$ & $32.51$ & $39.40$ & $66.49$ & $59.85$ & \underline{$28.41$} & $\mathbf{54.54}$ & $21.00$ & $43.17$ & $24.66$ \\
\orbit{}, block size $2$ & \underline{$2.8220$} & \underline{$16.81$} & $33.50$ & \underline{$40.14$} & $66.92$ & $59.39$ & $27.73$ & $53.12$ & \underline{$22.80$} & \underline{$43.37$} & $23.31$ \\
\orbit{}, block size $4$ & $2.8243$ & $16.85$ & \underline{$34.08$} & $39.81$ & $66.70$ & $60.02$ & $\mathbf{29.01}$ & $50.75$ & $22.40$ & $43.25$ & $23.61$ \\
\orbit{}, block size $2$, lift & $\mathbf{2.8168}$ & $\mathbf{16.72}$ & $33.30$ & $\mathbf{40.31}$ & $\mathbf{67.41}$ & $\mathbf{60.23}$ & $28.07$ & \underline{$53.28$} & $\mathbf{24.60}$ & $\mathbf{43.89}$ & $23.10$ \\
\midrule
\multicolumn{12}{@{}l}{$500$M parameters, $20$B tokens}\\
Transformer & $2.6786$ & $14.56$ & $37.45$ & $45.07$ & $69.21$ & $63.59$ & $31.48$ & $52.57$ & $23.40$ & $46.11$ & $\mathbf{39.22}$ \\
Gated DeltaNet-2 & $2.6255$ & $13.81$ & $39.69$ & $47.58$ & $69.86$ & \underline{$67.93$} & $\mathbf{33.79}$ & \underline{$55.09$} & $24.80$ & $48.39$ & $29.82$ \\
Mamba-3 SISO & $2.6242$ & $13.79$ & $39.74$ & $48.13$ & $70.18$ & $67.00$ & $32.34$ & $53.83$ & $26.00$ & $48.18$ & $27.94$ \\
Mamba-3 MIMO & \underline{$2.6149$} & \underline{$13.67$} & \underline{$41.28$} & $48.65$ & $70.13$ & $\mathbf{68.35}$ & $32.76$ & $53.75$ & $23.80$ & $48.39$ & $29.59$ \\
\orbit{}, block size $2$ & $2.6209$ & $13.75$ & $39.82$ & \underline{$48.79$} & $\mathbf{70.40}$ & $67.34$ & \underline{$33.45$} & $54.46$ & $\mathbf{27.40}$ & \underline{$48.81$} & $29.01$ \\
\orbit{}, block size $4$ & $2.6213$ & $13.75$ & $39.69$ & $48.46$ & $69.31$ & $66.92$ & $32.68$ & $53.04$ & \underline{$26.20$} & $48.04$ & $29.90$ \\
\orbit{}, block size $2$, lift & $\mathbf{2.6131}$ & $\mathbf{13.64}$ & $\mathbf{41.82}$ & $\mathbf{48.90}$ & \underline{$70.35$} & $67.63$ & $32.94$ & $\mathbf{55.49}$ & $25.00$ & $\mathbf{48.88}$ & \underline{$30.85$} \\
\bottomrule
\end{tabular}
\end{table}
\begin{table}[!tb]
\centering\scriptsize\setlength{\tabcolsep}{3.2pt}\renewcommand{\arraystretch}{0.92}
\caption{\footnotesize Accuracy (\%) on the three single-needle tasks of RULER (columns $1$, $2$, $3$) and their mean at the nominal lengths $1024$, $2048$ and $4096$ tokens for the models of Table~\ref{tab:exp_lm}; the training context is $2048$. Per size and length the best mean is bold, the second underlined.}
\label{tab:app_lm_needle}
\begin{tabular}{@{}lcccccccccccc@{}}
\toprule
 & \multicolumn{4}{c}{$1024$} & \multicolumn{4}{c}{$2048$} & \multicolumn{4}{c}{$4096$} \\
\cmidrule(lr){2-5}\cmidrule(lr){6-9}\cmidrule(l){10-13}
Model & $1$ & $2$ & $3$ & Mean & $1$ & $2$ & $3$ & Mean & $1$ & $2$ & $3$ & Mean \\
\midrule
\multicolumn{13}{@{}l}{$250$M}\\
Transformer & $100.0$ & $100.0$ & $96.8$ & $\mathbf{98.9}$ & $99.6$ & $98.6$ & $95.2$ & $\mathbf{97.8}$ & $0.0$ & $0.0$ & $0.0$ & $0.0$ \\
Gated DeltaNet-2 & $100.0$ & $99.8$ & $59.0$ & $86.3$ & $90.4$ & $22.8$ & $37.2$ & $50.1$ & $30.8$ & $6.2$ & $10.6$ & $15.9$ \\
Mamba-2 & $99.8$ & $100.0$ & $54.2$ & $84.7$ & $49.0$ & $23.4$ & $24.0$ & $32.1$ & $22.2$ & $9.0$ & $7.4$ & $12.9$ \\
Mamba-3 SISO & $100.0$ & $100.0$ & $58.2$ & $86.1$ & $90.2$ & $75.4$ & $29.6$ & \underline{$65.1$} & $39.2$ & $26.0$ & $5.6$ & \underline{$23.6$} \\
Mamba-3 MIMO & $100.0$ & $100.0$ & $2.6$ & $67.5$ & $80.4$ & $40.6$ & $7.6$ & $42.9$ & $32.2$ & $27.0$ & $0.2$ & $19.8$ \\
\orbit{}, block size $2$ & $100.0$ & $100.0$ & $75.6$ & \underline{$91.9$} & $60.8$ & $50.0$ & $49.0$ & $53.3$ & $23.0$ & $38.6$ & $13.4$ & $\mathbf{25.0}$ \\
\orbit{}, block size $4$ & $100.0$ & $100.0$ & $61.0$ & $87.0$ & $59.2$ & $29.6$ & $9.6$ & $32.8$ & $18.4$ & $28.8$ & $2.0$ & $16.4$ \\
\orbit{}, block size $2$, MIMO lift & $100.0$ & $99.8$ & $60.8$ & $86.9$ & $54.2$ & $35.0$ & $23.0$ & $37.4$ & $20.4$ & $26.6$ & $6.0$ & $17.7$ \\
\midrule
\multicolumn{13}{@{}l}{$500$M}\\
Transformer & $100.0$ & $100.0$ & $92.4$ & $\mathbf{97.5}$ & $100.0$ & $100.0$ & $92.8$ & $\mathbf{97.6}$ & $0.0$ & $0.0$ & $0.0$ & $0.0$ \\
Gated DeltaNet-2 & $100.0$ & $100.0$ & $81.4$ & $93.8$ & $99.8$ & $39.0$ & $67.8$ & $68.9$ & $94.0$ & $36.8$ & $25.6$ & $\mathbf{52.1}$ \\
Mamba-3 SISO & $100.0$ & $100.0$ & $67.6$ & $89.2$ & $100.0$ & $66.4$ & $58.0$ & \underline{$74.8$} & $59.2$ & $35.2$ & $6.2$ & $33.5$ \\
Mamba-3 MIMO & $100.0$ & $100.0$ & $52.2$ & $84.1$ & $100.0$ & $15.8$ & $19.2$ & $45.0$ & $99.4$ & $26.0$ & $17.6$ & \underline{$47.7$} \\
\orbit{}, block size $2$ & $100.0$ & $100.0$ & $72.2$ & $90.7$ & $99.4$ & $21.4$ & $46.6$ & $55.8$ & $48.4$ & $15.6$ & $3.0$ & $22.3$ \\
\orbit{}, block size $4$ & $100.0$ & $100.0$ & $83.6$ & \underline{$94.5$} & $92.2$ & $75.6$ & $47.0$ & $71.6$ & $54.0$ & $44.6$ & $21.2$ & $39.9$ \\
\orbit{}, block size $2$, MIMO lift & $100.0$ & $100.0$ & $77.8$ & $92.6$ & $79.6$ & $66.8$ & $41.2$ & $62.5$ & $31.2$ & $45.2$ & $16.2$ & $30.9$ \\
\bottomrule
\end{tabular}
\end{table}

At both sizes the \orbit{} model with the MIMO lift has the lowest test loss of the table, $0.0071$ nats below the lowest baseline, Mamba-3 MIMO, at $250$M parameters and $0.0018$ at $500$M, and the highest mean on the zero-shot tasks. On retrieval it is $1.6$ points below Gated DeltaNet-2 and Mamba-3 MIMO at $250$M and highest among the state-space models at $500$M; the Transformer is highest at both sizes. Without the lift, block size $2$ is below every baseline in test loss at $250$M and between Mamba-3 MIMO and Mamba-3 SISO at $500$M. At the nominal lengths $1024$ and $2048$ the Transformer also has the highest mean on the single-needle tasks of RULER \citep{hsieh2024ruler} (Table~\ref{tab:app_lm_needle}), $97.5\%$ to $98.9\%$ against $32.1\%$ to $94.5\%$ for the state-space models; at $4096$, twice the training context, it scores zero and the state-space models average $12.9\%$ to $52.1\%$.

\paragraph{Commuting and non-commuting transitions.} \looseness=-1 To decide the word problems of $A_5$ and $S_5$ of Section~\ref{sec:exp_groups}, a continuous stack needs non-commuting transitions in at least one layer (Corollary~\ref{cor:cascade}(ii)). The transitions of Mamba-3 and of \orbit{} with block size $2$ commute, whereas those of Gated DeltaNet-2 and of \orbit{} with block size $4$ need not (Figure~\ref{fig:intro_orbit}). Within \orbit{} without the lift, block size $4$ is $0.0024$ nats above block size $2$ in test loss at $250$M and $0.0004$ at $500$M; its zero-shot mean is lower and its retrieval mean higher, each by less than one point, and its single-needle mean is lower at all three lengths at $250$M and higher at all three at $500$M. Gated DeltaNet-2 is $0.0026$ and $0.0106$ nats above Mamba-3 MIMO in test loss; against Mamba-3 SISO it is $0.0039$ below at $250$M and $0.0013$ above at $500$M. Its zero-shot mean is within half a point of both Mamba-3 models, and its retrieval mean is within $0.3$ points of Mamba-3 MIMO and $1.7$ and $1.9$ points above Mamba-3 SISO. Its single-needle mean is above that of Mamba-3 MIMO except at $4096$ at $250$M, and above that of Mamba-3 SISO at $1024$ at both sizes and at $4096$ at $500$M. Thus, in these runs non-commuting transitions give no lower test loss than the best model with commuting ones, among the baselines and within \orbit{} without the lift; against it the zero-shot and retrieval means differ by less than one point, and the single-needle order changes with size or length. Between the two block sizes the test-loss gap narrows and the single-needle order reverses from $250$M to $500$M; whether block size $4$ gains further in larger models is open (Section~\ref{sec:conclusion}). Our main language model adds the MIMO lift to block size $2$; its test loss is $0.0052$ and $0.0078$ nats below that of block size $2$ without the lift.

\paragraph{Limitations.}
\looseness=-1 The language comparison has one seed per row; the \orbit{} language configuration was chosen in shorter runs at $124$M and $250$M, the state-space baselines use the layer settings of their papers, and all models share one training recipe, not tuned per model; its learning rate is larger than that of the Gated DeltaNet-2 paper (Appendix~\ref{app:exp_lm}).
\par\endgroup

\section{Related Work}\label{sec:related}

\begingroup\par  %

\paragraph{Constructions.} \looseness=-1
Given a subgroup chain, the classical coset construction in Theorem~\ref{thm:cascade}(iii) embeds the group
in the iterated wreath product of the stages. The subgroups need not be normal. Every finite automaton divides
a cascade of resets and simple groups dividing its transition monoid \citep{krohn1965algebraic}.
One layer of generalized Householder products decides any finite group if the finite data type represents
the construction's values \citep[Thm.~3]{grazzi2025negative}. DeltaProduct with $n$ Householder factors
per token decides all finite subgroups of $\mathrm O(n)$ \citep[App.~B, Thm.~4]{siems2025deltaproduct}.
One PD-SSM layer emulates any finite automaton \citep[Prop.~2]{pdssm2025}. With a start symbol and
logarithmic precision, one input-dependent non-diagonal layer recognizes any regular language
\citep[Thm.~5.2]{merrill2024illusion}.

\paragraph{Necessity.}
For arbitrary state sets, \citet[Eq.~(3.1), Prop.~3.21, Cor.~3.22]{nowak2026algebraic} give conditions
on transition monoids independent of layer dimensions.
Concurrent work on the one-layer case of Theorem~\ref{thm:cascade} (Corollary~\ref{cor:cascade}(i))
uses different assumptions (Table~\ref{tab:related_assumptions}).
\citet[Thm.~1]{shikder2026symmetry} also treat compact target groups.
\citeauthor{jia2026beyonddiagonal} (Thms.~1--2 in v6) gives a margin criterion for spherically
normalized states (Thm.~1(c)(i)).
For commuting stacks without writes or decay, \citeauthor{shikder2026symmetry} (Prop.~2) prove the
derived-length criterion for finitely many states below the top layer, leaving the general case open
(Suppl.\ Note~7). Jia's classification of finite-dividing cascades over $\mathrm{SO}(3)$, $\mathrm{SU}(2)$
and $\mathrm{SO}(4)$ (Thms.~1(a), 2(a)(iii)) agrees with Corollary~\ref{cor:cascade}(iii) and
Theorem~\ref{thm:cascade}(iii) for block sizes $3$ and $4$. Theorem~\ref{thm:cascade} allows infinitely
many states and arbitrary transitions and maps between layers under the stack's continuity assumptions, and each layer's block sizes constrain its stage.

\begin{table}[t]
\centering\scriptsize\hypersetup{pdfborder={0 0 0}}%
\newcolumntype{L}[1]{>{\raggedright\arraybackslash}p{#1}}
\setlength{\tabcolsep}{3pt}
\caption{\footnotesize Necessary conditions for deciding finite groups (C: with matching construction).}
\label{tab:related_assumptions}
\begin{tabular}{@{}L{0.17\linewidth}L{0.19\linewidth}L{0.15\linewidth}L{0.12\linewidth}L{0.29\linewidth}@{}}
\toprule
Work & Arithmetic, states & Layers & Depth & Groups decided \\
\midrule
\citeauthor{merrill2024illusion}\newline(\citeyear{merrill2024illusion}), Thm.~4.4, Cor.~4.7 & log precision;\newline $\mathrm{TC}^0$ coefficients & diagonal, as convolutions & fixed & no $\mathrm{NC}^1$-hard word problem ($S_5$) unless $\mathrm{TC}^0=\mathrm{NC}^1$ \\
\specialrule{.2pt}{1pt}{1pt}
\citeauthor{grazzi2025negative}\newline(\citeyear{grazzi2025negative}), Thm.~1 & exact products, cast to finite precision & linear-recurrent & finite & parity needs an eigenvalue that is not a nonnegative real \\
\specialrule{.2pt}{1pt}{1pt}
\citeauthor{shakerinava2026diagonal}\newline(\citeyear{shakerinava2026diagonal}), Sec.~4.2 & finite precision & complex diagonal & $d$ & derived length at most $d$ (C) \\
\specialrule{.2pt}{1pt}{1pt}
\citeauthor{nowak2026algebraic}\newline(\citeyear{nowak2026algebraic}), Eq.~(3.1) & any state sets & recurrent, with accepting core & $d$ & syntactic monoid divides the layers' wreath product \\
\specialrule{.2pt}{1pt}{1pt}
\citeauthor{jia2026beyonddiagonal}\newline(\citeyear{jia2026beyonddiagonal}), Thms.~1(a), 2(a)(iii) & exact; state-only readout definable in an o-minimal expansion of $\R_{\exp}$; no margin & heads in compact $K\le\mathrm O(d)$, decay, no write; cascades: $\mathrm{SO}(3)$, $\mathrm{SU}(2)$, $\mathrm{SO}(4)$ & one layer; finite-dividing cascades & quotients of finite subgroups of the head product (C); cascades: non-abelian composition factors $A_5$ (C) \\
\specialrule{.2pt}{1pt}{1pt}
\citeauthor{shikder2026symmetry}\newline(\citeyear{shikder2026symmetry}), Thm.~1, Prop.~2 & exact; states in a compact set of units; continuous readout & units of a real algebra; writes under a compactness condition: Suppl.\ Lemma~2 & one layer; stacks: finitely many states below the top & quotients of a compact group of units (C); commuting stacks: derived length $\le$ depth (C) \\
\midrule
\textbf{This paper}, Theorem~\ref{thm:cascade} & exact; bounded states, continuity on closure; margin & linear-recurrent; any write, decay, window & $d$ & chain with stage $i$ a quotient of a finite subgroup of the product of the $\mathrm O(k_{i,j})$ (C, classical) \\
\bottomrule
\end{tabular}
\end{table}

\paragraph{Decay and block sizes.}
In one layer with bounded reachable states and channel norms at most one,
\citeauthor{shikder2026symmetry} (Suppl.\ Lemma~3) remove channels of norm at most $\lambda<1$.
They leave open the case of norm one for some symbols and less than one for others.
For components $a_\eta U_\eta$, Corollary~\ref{cor:cascade_decay} settles this case for one token-local
layer and excludes components with decay uniformly bounded by $a<1$ from every stage of a stack.
For one diagonal layer at finite precision, \citeauthor{shakerinava2026diagonal} (Lemma~1) remove
any coordinate whose modulus differs from one for some symbol.
For one unnormalized layer with decays uniformly below one, \citeauthor{jia2026beyonddiagonal} (Thm.~4(a)(i)) proves exponential collapse of predictions, corresponding to the margin
bound in Corollary~\ref{cor:cascade_decay}(iii); with Lipschitz routing, the second-layer states of words that collide in such a first layer also converge (Thm.~3(b)(i)). If a channel tracks without writes and its reachable
states lie in a compact subset of the units, its transitions split into orthogonal, unitary and
quaternion-unitary blocks (\citeauthor{shikder2026symmetry}, Prop.~1).
For $S_5$, Corollary~\ref{cor:block_size} applies to any block triangular form and recovers the
one-layer exclusions (\citeauthor{jia2026beyonddiagonal}, Thms.~1(b), 2(a),
\citeauthor{shikder2026symmetry}, Suppl.\ Lemmas~5, 6, and \citealp[Thm.~1(ii)]{anonymous2026icosian}) and constructions in $\mathrm{SO}(5)$
(\citeauthor{jia2026beyonddiagonal}, Thm.~2(a)(iii), and \citeauthor{shikder2026symmetry},
Suppl.\ Note~6, via its double cover), in $4\times4$ real matrices (\citeauthor{shikder2026symmetry},
Suppl.\ Note~6) and in two layers (\citeauthor{jia2026beyonddiagonal}, Thm.~3(a), and
\citeauthor{shikder2026symmetry}, Suppl.\ Note~7).
With all elements of $S_5$ as tokens, \citet[Thm.~4]{siems2026complexkda} rule out one layer of
finitely many heads of any dimension if each head reaches finitely many states over all words and each transition
has norm at most one and at most one conjugate pair of non-real eigenvalues on the unit circle,
counted with multiplicity, as in DeltaProduct with at most three generalized Householder factors.

\paragraph{Growth and levels.}
The growth bounds in Lemmas~\ref{lem:growth_bound} and~\ref{lem:growth_decay} are classical.
The latter counts only blocks of joint spectral radius one
\citep[Sec.~2 and the references there]{protasov2015resonance}. Theorem~\ref{thm:levels} derives a
lower bound on the number of levels by applying these bounds to the change in the target caused by a fixed prefix.
The map onto the span of translates in Theorem~\ref{prop:exact_levels} comes from realization theory,
where the translates of a series carry its minimal representation \citep[Ch.~2]{berstel2011rational}.
For integer-valued rational series of polynomial growth, \citet{schutzenberger1962finite} gives a minimal
block triangular representation whose diagonal blocks generate finite monoids. The minimum number of blocks
is the growth degree plus one \citep[Ch.~9]{berstel2011rational}.
For nonconstant vector-valued targets on groups, Theorem~\ref{prop:exact_levels} allows bounded diagonal actions
that need not be finite. It gives the minimum number of levels for exact token-local trackers with affine state
readouts, both with and without a write. Proposition~\ref{prop:tri_world} represents rigid motions in
homogeneous coordinates, as in \citeauthor{jia2026beyonddiagonal} (Sec.~3.1) for $\mathrm{SE}(3)$.

\paragraph{Transitions and execution.}
\citet{arjovsky2016}, \citet{helfrich2018} and \citet{lezcano2019} study orthogonal and unitary
recurrences. \citet[Secs.~3--4]{kerg2019nnrnn} couple rotation blocks in a triangular form.
Input-dependent non-commuting transitions arise in path development \citep{lou2022pathdev},
Householder products \citep{siems2025deltaproduct}, structured linear CDEs \citep{slices2025} and
a variant of Mamba-3 with a rank-one generalized Householder term \citep{fujii2026noncommutative}.
The heads of \citet[Sec.~3.1]{jia2026beyonddiagonal} use input-dependent rotations with scalar decay,
as in \orbitO{}. \citet[Eq.~(6)]{shikder2026symmetry} use scaled unit quaternions for these rotations.
For $S_5$, Jia (Sec.~5.4) evaluates trained one- and two-layer trackers at length $128$, and Shikder
et al.\ (Suppl.\ Table~3) evaluate a two-layer tracker at lengths $256$ to $1000$. Both measure final-token accuracy.
The fold in Section~\ref{sec:orb} is used for commuting planar
rotations in Mamba-3 \citep[Prop.~3]{lahoti2026mamba3}. For invertible transitions it is the prefix-frame
lemma of \citet[Lemma~10, Cor.~11]{rochau2026diagonal}. We apply it to non-commuting orthogonal and
triangular transitions on the scalar-decay scan; independent concurrent work runs input-dependent quaternion rotations in $\mathrm{SO}(3)$ and $\mathrm{SO}(4)$ with Mamba-2's SSD algorithm in language models \citep{anonymous2026caracal,anonymous2026icosian}. Theorem~\ref{thm:exec} uses the unitarization of bounded
matrix groups \citep[Thm.~3.6]{deutsch1974bounded} to characterize when square separable factors can be
uniformly bounded over all sequences. We compute the ordered prefix products in chunks, while
\citeauthor{jia2026beyonddiagonal} (Sec.~3.2) uses associative scans.
\par\endgroup

\section{Conclusion}\label{sec:conclusion}

\begingroup\par  %
For finite groups the cascade theorem is exact: a continuous stack of $d$ linear-recurrent layers with block triangular transitions of given block sizes
that decides $G$ exists if and only if $G$ has a chain of subgroups $G=L_0\ge\cdots\ge L_d=1$ whose $i$-th stage is a quotient of a
finite group of orthogonal matrices with the block sizes of layer~$i$ (Theorem~\ref{thm:cascade}). Depth is thus traded against block size: one layer
decides every finite group (Theorem~\ref{thm:cascade}(iii)), but for $S_5$ the least rotation block size is $5$ in one layer, while sizes $2$ and $3$
suffice in two (Corollary~\ref{cor:block_size}). Transitions that are simultaneously triangularizable over $\C$ within each layer, as in Mamba-2 and Mamba-3, leave
exactly the solvable groups of derived length at most $d$, and components whose decay is uniformly below one carry no stage
(Corollaries~\ref{cor:cascade}(ii) and~\ref{cor:cascade_decay}(i)). For nonconstant targets $f$ on a group, the least number of transition levels of an exact
token-local tracker is the flag length $\lambda(U_f')$ (Theorem~\ref{thm:exact_levels_full}, with a write, an affine state readout and
$\lambda(U_f')$ finite): one for the home vector of the robot task with nontrivial turns and two for its world-frame position, attained with
\orbitO{} and \orbitT{} transitions, respectively (Corollary~\ref{cor:one_layer}).

Trained without decay, in all five seeds one \orbitO{} layer solves $A_5$ and $S_5$ at $32$ times the longest training length at every tested rotation
block size from the least on, and one \orbitT{} layer is accurate on the world-frame position in two and three dimensions at eight times the training length; no tested
stack with commuting transitions solves $A_5$ or $S_5$. Jointly trained, the two-layer stacks with the predicted block sizes solve $S_5$ at no
tested length and $A_4$ only at the training length, in $4$ of $5$ seeds, while with a hand-written first layer that supplies the sign the
second layer solves $S_5$ at eight times that length in every seed (Section~\ref{sec:exp_depth}). In language modelling \orbitO{} with commuting rotation blocks and the MIMO lift has the
lowest test loss at $250$M and $500$M parameters, and in these runs non-commuting transitions give no lower test loss than the best model with
commuting ones (one seed per row, Section~\ref{sec:exp_lm}).

\paragraph{Open questions.} For finite groups the open question is one of training: which methods of joint training find stacks that track a group along a chain of subgroups and solve it beyond the training length? Beyond the home vector and the world-frame position, for which targets with finite $\lambda(U_f')$ does training find a tracker, in particular for $\lambda(U_f')>2$? In language modelling, from $250$M to $500$M the test-loss gap between block sizes $4$ and $2$ without the lift narrows and their single-needle order reverses (Section~\ref{sec:exp_lm}): does this hold across seeds, and in larger models, do non-commuting blocks overtake commuting ones in test loss?
\par\endgroup

\acks{The research leading to these results is funded by the German Federal Ministry for
Economic Affairs and Energy within the project ``NXT GEN AI METHODS -- Generative
Methoden f\"ur Perzeption, Pr\"adiktion und Planung''. The author would like to thank
the consortium for the successful cooperation.

The author thanks the Gauss Centre for
Supercomputing e.V.\ (GCS) for providing computing time on the Supercomputer JUPITER at
the J\"ulich Supercomputing Centre via the John von Neumann Institute for Computing.
JUPITER is supported by the EuroHPC JU and GCS through funding by the European
Commission, the German Federal Ministry of Research, Technology and Space, and the
Ministry of Culture and Science of the State of North Rhine-Westphalia.

The author declares no competing interests.}

\appendix
\section{Proofs for Section~\ref{sec:structure}}
\label{app:proofs_structure}
\label{app:proofs}

\subsection{Bounded Families}

\begingroup\par  %
\paragraph{Haar measure.}
For Hermitian $X,Y$, $X\preceq Y$ means that $Y-X$ is positive semidefinite. Every compact group $\mathcal G$ of
matrices carries a unique probability measure $\mu$ invariant under left and right translation, its Haar measure
\citep[Ch.~2]{folland2016course}; so $\int_{\mathcal G}\phi(gg')\,d\mu(g)=\int_{\mathcal G}\phi(g)\,d\mu(g)$ for every
continuous $\phi:\mathcal G\to\mathbb F^{n\times n}$, integrated entrywise, and every $g'\in\mathcal G$.
Lemma~\ref{lem:compact_group}(ii) averages $\phi(g)=g^*g$: the average $X_\star$ defines the inner product
$\langle v,w\rangle=v^*X_\star w$, in which every member of $\mathcal G$ is unitary.
\begin{lemma}
\label{lem:compact_group}
\begin{enumerate}
\item[\textnormal{(i)}] Let $\mathcal M\subset\mathrm{GL}(n,\mathbb F)$ be a %
  nonempty \emph{semigroup}, a set of matrices closed under products, with
  $\sup_{M\in\mathcal M}\norm M<\infty$ and $\inf_{M\in\mathcal M}|\det M|>0$.
  Then the closure $\bar{\mathcal M}$ is a compact subgroup of $\mathrm{GL}(n,\mathbb F)$.
\item[\textnormal{(ii)}] Let $\mathcal G\subset\mathrm{GL}(n,\mathbb F)$ be a
  compact group with Haar measure $\mu$ as above, and let $0<c\le C$ with
  $c^2I\preceq g^*g\preceq C^2I$ for every $g\in\mathcal G$. Then
  $X_\star=\int_{\mathcal G}g^*g\,d\mu(g)$ satisfies $c^2I\preceq X_\star\preceq C^2I$
  and $g'^*X_\star g'=X_\star$ for every $g'\in\mathcal G$.
\end{enumerate}
\end{lemma}

\begin{proof}
(i) $\bar{\mathcal M}$ is compact and a semigroup, and it lies in
$\mathrm{GL}$ because $|\det|$ is continuous and bounded below by
$\inf_{\mathcal M}|\det M|>0$ on the closure. For $M\in\bar{\mathcal M}$ the
powers $M^k$ lie in the compact set $\bar{\mathcal M}$, so a subsequence
converges, $M^{k_j}\to X\in\bar{\mathcal M}\subset\mathrm{GL}$, and thinning
it gives $k_{j+1}-k_j\ge2$. Since inversion is continuous on $\mathrm{GL}$,
$M^{k_{j+1}-k_j}=M^{k_{j+1}}(M^{k_j})^{-1}\to XX^{-1}=I$, hence
$M^{k_{j+1}-k_j-1}=M^{k_{j+1}-k_j}M^{-1}\to M^{-1}$; the left side lies in
$\bar{\mathcal M}$ (the exponent is at least one), so $M^{-1}\in\bar{\mathcal M}$.
(ii) For every vector $v$, linearity of the integral gives
$v^*X_\star v=\int_{\mathcal G}v^*g^*gv\,d\mu(g)=\int_{\mathcal G}\norm{gv}^2\,d\mu(g)$,
and the integrand lies in $[c^2\norm v^2,C^2\norm v^2]$ for every $g$, so
$c^2\norm v^2\le v^*X_\star v\le C^2\norm v^2$ since $\mu(\mathcal G)=1$; that is
$c^2I\preceq X_\star\preceq C^2I$, and $X_\star$ is positive definite. For
$g'\in\mathcal G$, right invariance gives
\[
 g'^*X_\star g'=\int_{\mathcal G}(gg')^*(gg')\,d\mu(g)=\int_{\mathcal G}g^*g\,d\mu(g)=X_\star .
\]
\end{proof}

\paragraph{Proof of Theorem~\ref{thm:bounded}.}
\emph{(i), $\Longrightarrow$.}
\emph{Step 1: the closure is a compact group.} Since
$\sigma_{\min}(S)=\min_{\norm v=1}\norm{Sv}$ and
$\sigma_{\max}(S)=\max_{\norm v=1}\norm{Sv}=\norm S$, the hypothesis says that
the singular values of every $S\in\mathcal M$ lie in $[c,C]$; hence $S$ is
invertible with
$|\det S|=\prod_i\sigma_i(S)\ge c^n$. By Lemma~\ref{lem:compact_group}(i)
the closure $\mathcal G=\bar{\mathcal M}$ is a compact group, and by
continuity $c\norm v\le\norm{gv}\le C\norm v$, that is
$c^2I\preceq g^*g\preceq C^2I$, for every $g\in\mathcal G$.

\emph{Step 2: the similarity.} By Lemma~\ref{lem:compact_group}(ii),
$X_\star=\int_{\mathcal G}g^*g\,d\mu(g)$ satisfies $c^2I\preceq X_\star\preceq C^2I$
and $A^*X_\star A=X_\star$ for every $A\in\mathcal F\subseteq\mathcal G$. It
is Hermitian, as an entrywise
integral of the Hermitian matrices $g^*g$, and positive definite; let $X_\star^{1/2}$ be its positive definite square
root and $X_\star^{-1/2}$ the inverse of that, both real if $\mathbb F=\R$.
Set $T=X_\star^{-1/2}$, so
$T^{-1}=X_\star^{1/2}$ and $U(A)=T^{-1}AT=X_\star^{1/2}AX_\star^{-1/2}$. Then
\[
 U(A)^*U(A)
 =X_\star^{-1/2}\bigl(A^*X_\star A\bigr)X_\star^{-1/2}
 =X_\star^{-1/2}X_\star X_\star^{-1/2}=I
\]
so $U(A)$ is unitary, and products of unitaries are unitary.
Since $c^2I\preceq X_\star\preceq C^2I$,
\[
 \kappa_2(T)=\sqrt{\lambda_{\max}(X_\star)/\lambda_{\min}(X_\star)}\le C/c .
\]
\emph{$\Longleftarrow$.} Every $S\in\mathcal M$ is $S=TU_ST^{-1}$ with $U_S$
a product of the $U(A)$, hence unitary. Then
$\norm{Sv}\le\norm T\norm{U_S}\norm{T^{-1}}\norm v=\kappa_2(T)\norm v$ and
$\norm v=\norm{S^{-1}Sv}\le\kappa_2(T)\norm{Sv}$, which is the claim with
$C=\kappa_2(T)$ and $c=\kappa_2(T)^{-1}$.

\emph{(ii), $\Longrightarrow$.}
Let $K$ bound the condition numbers and put $\tilde A=A/a(A)$ with
$a(A)=|\det A|^{1/n}$. Scaling does not change the condition number,
$\kappa_2(\tilde A)=\kappa_2(A)$, and $|\det\tilde A|=|\det A|/a(A)^n=1$.
A product $\tilde S=\tilde A_t\cdots\tilde A_1$ is the positive multiple
$S/\prod_ia(A_i)$ of the product $S=A_t\cdots A_1$, so
$\kappa_2(\tilde S)=\kappa_2(S)\le K$ and $|\det\tilde S|=1$. The singular
values of $\tilde S$ have product $|\det\tilde S|=1$, so
$\sigma_{\min}\le1\le\sigma_{\max}$; with
$\sigma_{\max}/\sigma_{\min}=\kappa_2(\tilde S)\le K$ this gives
$\sigma_{\max}\le K\sigma_{\min}\le K$ and $\sigma_{\min}\ge\sigma_{\max}/K\ge1/K$.
Thus the normalized family satisfies the hypothesis of (i) with $c=1/K$ and
$C=K$, and (i) gives $T$ with $U(A)=T^{-1}\tilde AT$ unitary.
\emph{$\Longleftarrow$.} Write $A=a(A)\,TU(A)T^{-1}$. A product is
$S=\bigl(\prod_ia(A_i)\bigr)TU_ST^{-1}$ with $U_S$ unitary, so
$\kappa_2(S)=\kappa_2(TU_ST^{-1})\le\kappa_2(T)\kappa_2(U_S)\kappa_2(T^{-1})
=\kappa_2(T)^2$. Over $\R$, if $\det A>0$, then
$\det U(A)=\det A/a(A)^n=\det A/|\det A|=1$, so $U(A)\in\mathrm{SO}(n)$.

\par\endgroup

\subsection{Polynomial Growth}

\begingroup\par  %
\paragraph{Proof of Lemma~\ref{lem:growth_bound}.}
\emph{Reduction.} Let $T$ give the $m$ levels, put $\mathcal B=T^{-1}\mathcal FT$, and let $\beta\ge1$ bound the norms of its
members, which exists as $\mathcal F$ is bounded, and of all products of their $i$-th diagonal blocks, which exists by the
hypothesis. Then $A_t\cdots A_1=T\,(T^{-1}A_tT)\cdots(T^{-1}A_1T)\,T^{-1}$, so
$N_t(\mathcal F)\le\kappa_2(T)\,N_t(\mathcal B)$, and it suffices to prove
\[
 N_t(\mathcal B)\le L_m(1+t)^{m-1}\quad(t\ge0),\qquad L_1=\beta,\quad L_m=(1+\beta^2)L_{m-1}+\beta,
\]
where $N_0=1$; then $C=\kappa_2(T)L_m$.
The claim is proved for every nonempty set $\mathcal B$ of block upper-triangular matrices with $m$ diagonal blocks of common sizes and $\norm B\le\beta$ for
$B\in\mathcal B$, such that every product of $i$-th diagonal blocks of members of $\mathcal B$ (the empty product $I$ included) has
norm at most $\beta$, $i=1,\ldots,m$; here $\beta\ge1$.

\emph{Induction on $m$.} For $m=1$ a product of members of $\mathcal B$ is a product of first diagonal blocks, so its norm is at most $\beta=L_1(1+t)^0$.
Let $m\ge2$ and write every $B\in\mathcal B$ as $B=\bigl(\begin{smallmatrix}D&X\\0&E\end{smallmatrix}\bigr)$, with $E$ the last diagonal block and $D$ the leading square block, which is block upper-triangular with the first $m-1$ diagonal
blocks of $B$. The set $\mathcal D$ of these $D$ satisfies the hypotheses for $m-1$: $\norm D\le\norm B\le\beta$, and its diagonal blocks are
diagonal blocks of members of $\mathcal B$. By the induction hypothesis,
$\norm{D_t\cdots D_1}\le L_{m-1}(1+t)^{m-2}$ for all $D_1,\ldots,D_t\in\mathcal D$ and $t\ge0$. Moreover
$\norm X\le\norm B\le\beta$, and every product of $E$'s has norm at most $\beta$.

Let $B_s=\begin{pmatrix}D_s&X_s\\0&E_s\end{pmatrix}\in\mathcal B$ for $s=1,\ldots,t$, and write
$\prod_{r=a}^{b}G_r=G_b\cdots G_a$, equal to $I$ when $a>b$. Multiplying block upper-triangular matrices gives
\begin{equation}
\label{eq:block_product}
 B_t\cdots B_1=\begin{pmatrix}D_t\cdots D_1&\sum_{s=1}^{t}\Bigl(\prod_{r=s+1}^{t}D_r\Bigr)X_s\Bigl(\prod_{r=1}^{s-1}E_r\Bigr)\\[4pt]0&E_t\cdots E_1\end{pmatrix}.
\end{equation}
The upper-left block has norm at most $L_{m-1}(1+t)^{m-2}$, the lower-right block at most $\beta$. In the sum each of the $t$ terms has norm at
most $L_{m-1}(1+t)^{m-2}\cdot\beta\cdot\beta$, because $\prod_{r=s+1}^tD_r$ has $t-s\le t$ factors. The norm of a block matrix is at most the sum of the norms of its blocks, so
\begin{align*}
 \norm{B_t\cdots B_1}&\le L_{m-1}(1+t)^{m-2}\bigl(1+t\beta^2\bigr)+\beta\\
 &\le\bigl((1+\beta^2)L_{m-1}+\beta\bigr)(1+t)^{m-1}=L_m(1+t)^{m-1},
\end{align*}
using $1+t\beta^2\le(1+\beta^2)(1+t)$ and $1\le(1+t)^{m-1}$. The case $T^{-1}\mathcal FT\subseteq\Tri(k_1,\ldots,k_m)$
follows at once, as products of orthogonal diagonal blocks have norm one.

\par\endgroup

\section{Proofs for Section~\ref{sec:expressivity}}
\label{app:proofs_expressivity}

\begingroup\par
Words, $\mathcal X^*$ and the empty word $\emptyset$ are as in Section~\ref{sec:setting}.
\par\endgroup

\subsection{Stacks: The Cascade Theorem}
\label{app:cascade_thm}

\begingroup\par
\begingroup\par  %

\paragraph{Notation.}
For a stack of window bound $1$, a point of $\R^S=\R^{S_1}\times\cdots\times\R^{S_d}$ is $h=(h_1,\ldots,h_d)$, with $h_{\le i}=(h_1,\ldots,h_i)$ and $h_{<i}=h_{\le i-1}$. The maps $F_w$ are those of Section~\ref{sec:cascade_sec}: $F_{wu}=F_u\circ F_w$, $F_\emptyset=\mathrm{id}$. By~\eqref{eq:stack}, the new state of layer $i$ is $A_i(y_{i-1,t})h_{i,t-1}+b_i(y_{i-1,t})$, and the output
$y_{i-1,t}$ is computed from the token and the states of the layers below. So, by induction on the length of a word $w$,
\begin{equation}
 F_w(h)_i=\widetilde A_i(w,h_{<i})\,h_i+\widetilde b_i(w,h_{<i})\qquad(i=1,\ldots,d),
 \label{eq:cascade_form}
\end{equation}
where $\widetilde A_i(w,h_{<i})$, the transition of layer $i$ over $w$ as $A(w)$ in Section~\ref{sec:setting}, is the
product of the values of $A_i$ that~\eqref{eq:stack} uses on the tokens of $w$, started from $h$, and $\widetilde A_i$,
$\widetilde b_i$ depend only on $w$ and $h_{<i}$: the first $i$ components of $F_w(h)$ depend only on
$h_{\le i}$, and the $i$-th is affine in $h_i$ for fixed $h_{<i}$.

\paragraph{Enveloping semigroups.}
Let $Z$ be a compact Hausdorff space and $\mathcal S$ a semigroup of continuous maps $Z\to Z$. Its \emph{enveloping semigroup} $\mathcal E$ is the closure of $\mathcal S$ in $Z^Z$ with the product topology, the topology of pointwise convergence; its elements need not be continuous. Convergence in $Z^Z$ is pointwise; as $Z^Z$ need not be metrizable, limits are taken along nets, written $\sigma_\nu\to\sigma$: every element of $\mathcal E$
is the limit of a net of elements of $\mathcal S$, and every net in $\mathcal E$ has a convergent subnet. We write
$\sigma,\sigma'$ for its elements and use the following facts \citep{ellis1969lectures,auslander1988minimal,hindman2012algebra}.
\begin{enumerate}
\item[\textnormal{(E1)}] $\mathcal E$ is compact and closed under composition, and for every $\sigma'\in\mathcal E$ the map $\sigma\mapsto\sigma\circ\sigma'$ of $\mathcal E$ is continuous.
\item[\textnormal{(E2)}] $\mathcal E$ contains a minimal left ideal $\mathcal N$, that is, a nonempty set with $\mathcal E\circ \mathcal N\subseteq \mathcal N$ that is minimal with this property; $\mathcal N$ is closed, and it contains an idempotent $e=e\circ e$.
\item[\textnormal{(E3)}] For such $\mathcal N$ and $e$: $\sigma\circ e=\sigma$ for every $\sigma\in \mathcal N$, and $K=e\circ \mathcal N$ is a group under composition with identity $e$.
\end{enumerate}
(E1) is direct: $Z^Z$ is compact by Tychonoff's theorem and $\mathcal E$ is closed in it; $\sigma\mapsto\sigma\circ\sigma'$ has the coordinates $\sigma\mapsto\sigma(\sigma'(z))$ and so is continuous; for $s\in\mathcal S$ the map $\sigma\mapsto s\circ\sigma$ is continuous, as $s$ is, so $s\circ\mathcal E\subseteq\mathcal E$, and then $\mathcal E\circ\sigma'\subseteq\overline{\mathcal S\circ\sigma'}\subseteq\mathcal E$. By (E1), $\mathcal E$ is a compact right topological semigroup, and (E2) is \citet[Thm.~2.5 and Cor.~2.6]{hindman2012algebra} for it. For (E3), $\mathcal E\circ e$ is a left ideal contained in $\mathcal N$ that contains $e=e\circ e$, so $\mathcal E\circ e=\mathcal N$
by minimality; every $\sigma\in\mathcal N$ is then $\tau\circ e$, and $\sigma\circ e=\tau\circ e\circ e=\sigma$. Finally
$K=e\circ\mathcal N=e\circ\mathcal E\circ e$ is a group with identity $e$ \citep[Thm.~2.9]{hindman2012algebra}. For a set $\mathcal Y$ of maps and $z\in Z$ write $\mathcal Y(z)=\{\sigma(z):\sigma\in\mathcal Y\}$. Fix $z_*$ with $e(z_*)=z_*$, for instance $z_*=e(z)$ for any $z$. Then $\mathcal N(z_*)$ is compact, as the image of the closed subset $\mathcal N$ of the compact space $\mathcal E$ under the evaluation at $z_*$, which is continuous for the product topology; it is mapped into itself by every element of $\mathcal E$, as $\mathcal E\circ \mathcal N\subseteq \mathcal N$; $e(\mathcal N(z_*))=K(z_*)$; and $e$ is the identity on $K(z_*)$, as $e\circ e\circ\sigma=e\circ\sigma$.

\paragraph{Proof of Theorem~\ref{thm:cascade}: windowed stacks.}
Parts~(i) and~(ii) are proved below for stacks of window bound $1$, without use of this paragraph, and part~(iii) constructs such stacks. For a windowed stack we derive~(i) and~(ii) here from both parts for window bound $1$. Let a continuous windowed stack of $d$ layers $\gamma$-decide $(G,\pi,\mathrm{id})$. Its unfolded stack (Remark~\ref{rem:unfold}) is continuous, has window bound $1$ and the same outputs, so it $\gamma$-decides $(G,\pi,\mathrm{id})$ too. Let $G=L'_0\ge L'_1\ge\cdots\ge L'_{2d}=1$ be the chain that~(i) and~(ii) for window bound $1$ give for the unfolded stack (in the proofs below, $L'_j=\lambda(\mathrm{Stab}_j)$). Reversing the coordinates of the state of layer $2i-1$ makes the one value of its transition, the shift, strictly upper triangular. Its diagonal blocks, of size $1$, are zero, so~(ii) for window bound $1$ gives $P(L'_{2i-2},L'_{2i-1})=1$, as $\mathrm{SO}(1)=1$: every element of $L'_{2i-2}$ fixes the coset $L'_{2i-1}$, that is, $L'_{2i-1}=L'_{2i-2}$. Hence $L_i=L'_{2i}$, $i=0,\ldots,d$, is a chain, and its stage $P(L_{i-1},L_i)=P(L'_{2i-1},L'_{2i})$ is the stage of layer $2i$. Layer $2i$ has the state space $\R^{S_i}$ of layer $i$ of the given stack, so this stage is a quotient of a finite subgroup of $\mathrm O(S_i)$: this is~(i). Layer $2i$ also has the values of $A_i$; so if layer $i$ is block triangular, layer $2i$ is, with the same $T_i$ and the same blocks, and its stage has the properties of~(ii). The proofs of~(i) and~(ii) that follow use window bound~$1$.
\hfill$\square$

\paragraph{Proof of Theorem~\ref{thm:cascade}(i).}
\emph{Road map.} Step~1: a continuous decision map on $\overline{\mathcal H}$; Step~2: a group $K$ onto $G$ in the
enveloping semigroup; Steps~3 to~6, each opened by its aim: the chain by stabilizers of the layers of one point,
the stabilizer of the first $i-1$ layers as a compact group of affine maps of layer $i$, locally constant cosets on the
orbit, a finite subgroup. The proof uses (E2), (E3) \citep{hindman2012algebra}, Lemma~\ref{lem:compact_group}
(Appendix~\ref{app:proofs_structure}), the closed-subgroup theorem and a finite subgroup that meets every connected
component of a compact Lie group \citep[Ch.~2, Lemma~2.15, p.~43]{lee1968supplements}.

\emph{Step 1: a decision map on the closure.} Aim: a continuous map $\delta$ from $\overline{\mathcal H}$ to $G$ (used in Steps~2 and~5). Fix a nonempty word $v$ with $\pi(v)=1$, for instance a power of a token (the output depends on the last token, and the empty word has none), and put $\Phi(h)=\Psi(x_v,F_v(h))$ with $x_v$ the last token of $v$; $\Phi$ is continuous on the closure $\overline{\mathcal H}$ of the set $\mathcal H$ of states. Let $D_g^\gamma$ be the set of points whose open $\gamma$-ball lies in $D_g$, that is,
$D_g^\gamma=\{z:\operatorname{dist}(z,\R^O\setminus D_g)\ge\gamma\}$. These sets are closed, and two of them have distance at least $\gamma$. For a reached state $h(w)\in\mathcal H$, $\Phi(h(w))=y(wv)\in D^\gamma_{\pi(w)}$, as $\pi(wv)=\pi(v)\pi(w)=\pi(w)$. The union of the finitely many sets $D_g^\gamma$ is closed, so $\Phi$ maps $\overline{\mathcal H}$ into it; as $D_g^\gamma\subseteq D_g$ and the $D_g$ are pairwise disjoint, $\Phi(h)$ lies in exactly one of them. So $\delta(h)$, defined by $\Phi(h)\in D^\gamma_{\delta(h)}$, is a well-defined map of $\overline{\mathcal H}$ to $G$, the \emph{decision}, with $\delta(h(w))=\pi(w)$ on $\mathcal H$, and it is continuous for the discrete topology on $G$. Every $F_u$ maps $\overline{\mathcal H}$ continuously into itself, and
\begin{equation}
 \delta(F_u(h))=\pi(u)\,\delta(h)\qquad(h\in\overline{\mathcal H}),
 \label{eq:cascade_equivariance}
\end{equation}
since this holds on $\mathcal H$, where $\delta(h(wu))=\pi(wu)=\pi(u)\pi(w)=\pi(u)\,\delta(h(w))$, and both sides are continuous in $h$ (for fixed $u$, $\pi(u)$ is a fixed element of $G$).

\emph{Step 2: a group that maps onto $G$.} Aim: a group $K$ of limit maps with a homomorphism $\lambda$ onto $G$, from which Steps~3 to~6 build the chain and the stages. Let $\mathcal E$ be the enveloping semigroup of the monoid $\{F_u:u\in\mathcal X^*\}$ of continuous maps of $Z=\overline{\mathcal H}$. For $\sigma\in\mathcal E$ there is exactly one $\lambda(\sigma)\in G$ with
\begin{equation}
 \delta(\sigma(h))=\lambda(\sigma)\,\delta(h)\qquad\text{for all }h\in\overline{\mathcal H}:
 \label{eq:lambda}
\end{equation}
as $G$ is finite, a net $F_{u_\nu}\to\sigma$ has a subnet on which $\pi(u_\nu)=g$ is constant, and then $\delta(\sigma(h))=\lim\delta(F_{u_\nu}(h))=g\,\delta(h)$ by~\eqref{eq:cascade_equivariance} and the continuity of $\delta$. The map $\lambda$ is a homomorphism of $\mathcal E$ onto $G$ with $\lambda(F_u)=\pi(u)$. Take $\mathcal N$, $e$, $K$ as in (E2), (E3), and the point $z_*=h_*$ with $e(h_*)=h_*$. The group $K$ is not assumed compact in the topology of pointwise convergence; the compact group used below is the closure $\overline Q$ of the affine maps by which a subgroup of $K$ acts on one fibre (Step~4). As $\lambda(e)$ is an idempotent of $G$, $\lambda(e)=1$. For $g\in G$ and a word $w$ with $\pi(w)=g$, the element $e\circ F_w\circ e$ lies in $e\circ \mathcal N=K$, as $F_w\circ e\in \mathcal N$, and has $\lambda=g$; so $\lambda$ maps $K$ onto $G$.

\emph{Step 3: layers.} Aim: $L_i$ is the image under $\lambda$ of the elements of $K$ that fix the first $i$ layers of $h_*$. By~\eqref{eq:cascade_form} and pointwise convergence, for every $\sigma\in\mathcal E$ the first $i$ layers of $\sigma(h)$ depend only on $h_{\le i}$. So $\sigma$ induces a map $\sigma_{\le i}$ of $\overline{\mathcal H}_{\le i}=\{h_{\le i}:h\in\overline{\mathcal H}\}$, given by $\sigma_{\le i}(h_{\le i})=\sigma(h)_{\le i}$. For $\sigma,\sigma'\in\mathcal E$ and $h\in\overline{\mathcal H}$ the point $\sigma'(h)$ lies in $\overline{\mathcal H}$, so $(\sigma\circ\sigma')_{\le i}(h_{\le i})=\sigma(\sigma'(h))_{\le i}=\sigma_{\le i}(\sigma'(h)_{\le i})=\sigma_{\le i}(\sigma'_{\le i}(h_{\le i}))$, that is, $(\sigma\circ\sigma')_{\le i}=\sigma_{\le i}\circ\sigma'_{\le i}$. For $h_{<i}=c$ we write $\sigma(c,h_i)_i$ for the $i$-th layer of $\sigma(h)$. Fix $c\in\overline{\mathcal H}_{<i}$ and let $\Theta_c=\{h_i:(c,h_i)\in\overline{\mathcal H}_{\le i}\}$ be the fibre over $c$. For every word $w$, $F_w(c,h_i)_i=\widetilde A_i(w,c)\,h_i+\widetilde b_i(w,c)$ is an affine function of $h_i$, by~\eqref{eq:cascade_form}. Let $\sigma\in\mathcal E$ and $F_{u_\nu}\to\sigma$ a net. Choose points $\theta_0,\ldots,\theta_p\in\Theta_c$ that form an affine basis of the affine hull $\operatorname{aff}\Theta_c$ of $\Theta_c$, the set of affine combinations of its points. Every $\theta\in\Theta_c$ is an affine combination $\theta=\sum_j\zeta_j\theta_j$, $\sum_j\zeta_j=1$, of them with fixed coefficients, the affine maps $F_{u_\nu}(c,\cdot)_i$ respect it, and they converge at $\theta_0,\ldots,\theta_p$ and at $\theta$:
\[
 \sigma(c,\theta)_i=\lim_\nu F_{u_\nu}(c,\theta)_i\overset{\eqref{eq:cascade_form}}{=}\lim_\nu\sum_{j=0}^p\zeta_j\,F_{u_\nu}(c,\theta_j)_i=\sum_{j=0}^p\zeta_j\,\sigma(c,\theta_j)_i .
\]
So $h_i\mapsto\sigma(c,h_i)_i$ is, on $\Theta_c$, the restriction of the affine map from $\operatorname{aff}\Theta_c$ to $\R^{S_i}$ with the values $\sigma(c,\theta_j)_i$ at the $\theta_j$.
With $(h_*)_{\le0}=()$, the empty tuple, let
\[
 \mathrm{Stab}_i=\{k\in K:\ k_{\le i}((h_*)_{\le i})=(h_*)_{\le i}\},\qquad L_i=\lambda(\mathrm{Stab}_i),
\]
so $\mathrm{Stab}_0=K$ and $L_0=G$, as $\lambda$ maps $K$ onto $G$. Each $\mathrm{Stab}_i$ is a subgroup of $K$: it contains $e$, as $e$ fixes $h_*$; it is closed under composition, as $(kk')_{\le i}=k_{\le i}\circ k'_{\le i}$; and for $k\in\mathrm{Stab}_i$ with inverse $k^{-1}$ in $K$, $k^{-1}_{\le i}((h_*)_{\le i})=k^{-1}_{\le i}(k_{\le i}((h_*)_{\le i}))=(k^{-1}k)_{\le i}((h_*)_{\le i})=e_{\le i}((h_*)_{\le i})=(h_*)_{\le i}$; and $\mathrm{Stab}_i\subseteq\mathrm{Stab}_{i-1}$, as $k_{\le i-1}((h_*)_{\le i-1})$ consists of the first $i-1$ layers of $k_{\le i}((h_*)_{\le i})$. As $\lambda$ is a homomorphism, $G=L_0\ge L_1\ge\cdots\ge L_d$, and $L_d=1$: $\mathrm{Stab}_d$ consists of the $k\in K$ with $k(h_*)=h_*$, and for them $\delta(h_*)=\delta(k(h_*))=\lambda(k)\,\delta(h_*)$ by~\eqref{eq:lambda}, so $\lambda(k)=1$.
\par\endgroup

\begingroup\par  %
\emph{Step 4: the fibre group.} Aim: restricted to the affine hull $V$ of an orbit $\Omega$ in layer $i$, the maps $\alpha_k$, $k\in\mathrm{Stab}_{i-1}$, form a group $Q$ of affine maps of $V$; its closure $\overline Q$ is a compact group with an injective homomorphism $\tau$ into $\mathrm O(m)$, $m=\dim V\le S_i$ (used in Steps~5, 6 and in the proofs of~(ii) and of Corollary~\ref{cor:cascade_decay}). Fix $i$, put $c_0=(h_*)_{<i}$ and let $\omega$ be the $i$-th layer of $h_*$. For $k\in\mathrm{Stab}_{i-1}$ let $\alpha_k$ be the affine map of Step~3, of $\operatorname{aff}\Theta_{c_0}$, by which $k$ acts on the fibre over $c_0$. A point $k(h_*)$, $k\in K$, lies over $c_0$ exactly when $k_{\le i-1}(c_0)=c_0$, that is, when $k\in\mathrm{Stab}_{i-1}$; so the points of $K(h_*)_{\le i}$ over $c_0$ are the points $(c_0,\alpha_k(\omega))$, $k\in\mathrm{Stab}_{i-1}$. Let $\Omega=\{\alpha_k(\omega):k\in\mathrm{Stab}_{i-1}\}\subseteq\Theta_{c_0}$ and $V=\operatorname{aff}\Omega$. For $k,k'\in\mathrm{Stab}_{i-1}$ and $\theta\in\Theta_{c_0}$, $k'_{\le i}(c_0,\theta)=(c_0,\alpha_{k'}(\theta))$, as $k'$ fixes $c_0$, so the composition rule of Step~3 gives
\[
 (c_0,\alpha_{kk'}(\theta))=(kk')_{\le i}(c_0,\theta)=k_{\le i}\bigl(k'_{\le i}(c_0,\theta)\bigr)=k_{\le i}(c_0,\alpha_{k'}(\theta))=\bigl(c_0,\alpha_k(\alpha_{k'}(\theta))\bigr).
\]
So $\alpha_{kk'}=\alpha_k\circ\alpha_{k'}$ on $\Theta_{c_0}$, and hence on $\operatorname{aff}\Theta_{c_0}\supseteq V$, as both sides are affine. At $\theta=\omega$ this gives $\alpha_k(\Omega)\subseteq\Omega$, and with $k=e$ it gives $\alpha_e=\mathrm{id}$ on $\Omega$, as $ek'=k'$. So for $x=\sum_j\zeta_jx_j\in V$ with $x_j\in\Omega$ and $\sum_j\zeta_j=1$, $\alpha_k(x)=\sum_j\zeta_j\alpha_k(x_j)\in V$ and $\alpha_e(x)=\sum_j\zeta_jx_j=x$. As $\alpha_{k'}$ maps $V$ into $V$, restricting $\alpha_{kk'}=\alpha_k\circ\alpha_{k'}$ to $V$ gives $\alpha_{kk'}|_V=\alpha_k|_V\circ\alpha_{k'}|_V$. So $k\mapsto\alpha_k|_V$ is a homomorphism of $\mathrm{Stab}_{i-1}$ into the affine maps of $V$ with $\alpha_e|_V=\mathrm{id}$, and its image $Q=\{\alpha_k|_V:k\in\mathrm{Stab}_{i-1}\}$ is a group, with $\alpha_{k^{-1}}|_V$ the inverse of $\alpha_k|_V$.
Choose an affine basis $\omega_0,\ldots,\omega_m$ of $V$ in $\Omega$, $m=\dim V\le S_i$. The linear map $Jy=\sum_jy_j(\omega_j-\omega_0)$ is a bijection of $\R^m$ onto the direction space $V'=\{v-w:v,w\in V\}$ of $V$, so $\varphi(y)=\omega_0+Jy$ is an affine bijection of $\R^m$ onto $V$. For an affine map $\alpha$ of $V$ we write
\[
 \hat\alpha=\varphi^{-1}\circ\alpha\circ\varphi,\qquad \hat\alpha(y)=B_\alpha y+\beta_\alpha,\qquad H_\alpha=H(B_\alpha,\beta_\alpha):
\]
$\hat\alpha$ is $\alpha$ in the coordinates $y$, an affine map of $\R^m$, and $H_\alpha\in\R^{(m+1)\times(m+1)}$ is its matrix (Section~\ref{sec:setting}), so $H_\alpha(y,1)=(\hat\alpha(y),1)$. Thus $\alpha\mapsto H_\alpha$ is a bijection of the affine maps of $V$ onto the real $(m+1)\times(m+1)$ matrices with last row $(0,\ldots,0,1)$; it is a homomorphism, turning composition into the matrix product, $H_{\alpha\circ\alpha'}=H_\alpha H_{\alpha'}$, as $\widehat{\alpha\circ\alpha'}=\hat\alpha\circ\hat\alpha'$; and it is continuous in both directions for pointwise convergence, on $V$ and of the matrices (that is, of their entries), as $\alpha(\varphi(y))=\varphi(\hat\alpha(y))$, $H_\alpha(y,1)=(\hat\alpha(y),1)$, and the vectors $(y,1)$ span $\R^{m+1}$. As $\varphi(0)=\omega_0$ and $\varphi(e_j)=\omega_j$,
\[
 \beta_\alpha=\hat\alpha(0)=\varphi^{-1}(\alpha(\omega_0)),\qquad B_\alpha e_j=\hat\alpha(e_j)-\hat\alpha(0)=\varphi^{-1}(\alpha(\omega_j))-\varphi^{-1}(\alpha(\omega_0)).
\]
For $\alpha\in Q$ the points $\alpha(\omega_j)$ lie in $\Omega$, which is bounded as $\mathcal H$ is (Definition~\ref{def:continuous_stack}), and $\varphi^{-1}$ is affine; so $B_\alpha$ and $\beta_\alpha$ are bounded on $Q$. The inverse $\alpha^{-1}$ lies in $Q$, and $H_\alpha H_{\alpha^{-1}}=H_{\alpha\circ\alpha^{-1}}=I$ gives $B_\alpha B_{\alpha^{-1}}=I$; so $B_\alpha^{-1}=B_{\alpha^{-1}}$ is bounded on $Q$ as well. Choose $C\ge1$ with $\norm{B_\alpha}\le C$ and $\norm{B_\alpha^{-1}}\le C$ for $\alpha\in Q$. With $s_1,\ldots,s_m\le\norm{B_\alpha^{-1}}\le C$ the singular values of $B_\alpha^{-1}$,
\[
 \lvert\det H_\alpha\rvert=\lvert\det B_\alpha\rvert=\frac1{\lvert\det B_\alpha^{-1}\rvert}=\frac1{s_1\cdots s_m}\ge C^{-m},
\]
the first equality as $H_\alpha$ is block triangular with last diagonal entry $1$. Let $\overline Q$ be the closure of $Q$ among the affine maps of $V$, for pointwise convergence on $V$. By the three properties of $\alpha\mapsto H_\alpha$, the set $\mathcal G=\{H_\alpha:\alpha\in Q\}$ is a group of matrices, as $Q$ is a group, and $\overline{\mathcal G}=\{H_\alpha:\alpha\in\overline Q\}$ is its closure (the matrices with last row $(0,\ldots,0,1)$ form a closed set). $\mathcal G$ is bounded, with $\lvert\det\rvert\ge C^{-m}$ on it, so $\overline{\mathcal G}$ is a compact group (Lemma~\ref{lem:compact_group}(i)), and hence so is $\overline Q$. With the Haar measure $\mu$ of $\overline{\mathcal G}$ (Appendix~\ref{app:proofs_structure}), let $(\bar y,1)=\int_{\overline{\mathcal G}}M\,(0,1)\,d\mu(M)$. For $\alpha\in\overline Q$, as $H_\alpha$ is linear and $\mu$ is left invariant,
\[
 (\hat\alpha(\bar y),1)=H_\alpha(\bar y,1)=\int_{\overline{\mathcal G}}H_\alpha M\,(0,1)\,d\mu(M)=\int_{\overline{\mathcal G}}M\,(0,1)\,d\mu(M)=(\bar y,1),
\]
so $\hat\alpha(\bar y)=\bar y$. For $\alpha\in\overline Q$ therefore $\hat\alpha(y)=\hat\alpha(\bar y)+B_\alpha(y-\bar y)=\bar y+B_\alpha(y-\bar y)$, so $B_\alpha$ determines $\hat\alpha$, hence $\alpha$. The map $H(B,\beta)\mapsto B$ is continuous and, by the product rule of Section~\ref{sec:setting}, a homomorphism. Composed with the homomorphism $\alpha\mapsto H_\alpha$ it gives $\alpha\mapsto B_\alpha$, that is, $B_{\alpha\circ\alpha'}=B_\alpha B_{\alpha'}$; so $\alpha\mapsto B_\alpha$ is a homomorphism of $\overline Q$ into $\mathrm{GL}(m,\R)$, injective as $B_\alpha$ determines $\alpha$, and its image $\{B_\alpha:\alpha\in\overline Q\}$, the continuous image of the compact group $\overline{\mathcal G}$, is a compact group. As $\norm{B_\alpha}\le C$ on $Q$, also $\norm{B_\alpha}\le C$ on $\overline Q$, by continuity, and the same holds for the inverses $B_\alpha^{-1}=B_{\alpha^{-1}}$; that is, $C^{-2}I\preceq B_\alpha^\top B_\alpha\preceq C^2I$. So by Lemma~\ref{lem:compact_group}(ii), $X=\int M^\top M\,d\mu'(M)$, the integral over the group $\{B_\alpha:\alpha\in\overline Q\}$ with its Haar measure $\mu'$, satisfies $B_\alpha^\top XB_\alpha=X$ for $\alpha\in\overline Q$. With $Y=X^{1/2}$, the map $\tau(\alpha)=YB_\alpha Y^{-1}$ satisfies $\tau(\alpha)^\top\tau(\alpha)=Y^{-1}B_\alpha^\top XB_\alpha Y^{-1}=I$. So $\tau$ is an injective homomorphism of $\overline Q$ into $\mathrm O(m)$, continuous. Its inverse recovers $\alpha$ from $M=\tau(\alpha)$: then $B_\alpha=Y^{-1}MY$, so $\hat\alpha(y)=\bar y+Y^{-1}MY(y-\bar y)$, that is, $\tau^{-1}(M)(v)=\varphi(\bar y)+JY^{-1}MYJ^{-1}(v-\varphi(\bar y))$ for $v\in V$.
\par\endgroup

\begingroup\par  %
\emph{Step 5: the cosets are a locally constant image of the orbit.} Aim: orbit points that are close determine the same coset $\lambda(k)L_i$. We claim that there is $r>0$ such that, for $k,k'\in\mathrm{Stab}_{i-1}$,
\[
 \norm{\alpha_k(\omega)-\alpha_{k'}(\omega)}<r\quad\Longrightarrow\quad\lambda(k)L_i=\lambda(k')L_i .
\]
Otherwise there are $k_n,k_n'\in\mathrm{Stab}_{i-1}$ with $\norm{\alpha_{k_n}(\omega)-\alpha_{k_n'}(\omega)}\to0$ and, along a subsequence, constant values $g=\lambda(k_n)$, $g'=\lambda(k_n')$ with $gL_i\ne g'L_i$. The points $k_n(h_*)$ and $k_n'(h_*)$ lie in the compact set $\mathcal N(h_*)$; pass to a subsequence along which they converge, to $h$ and $h'$ in $\mathcal N(h_*)$. Their first $i-1$ layers are $c_0$ and their $i$-th layers have a common limit, so $h_{\le i}=h'_{\le i}$; and $\delta(h)=g\,\delta(h_*)$, $\delta(h')=g'\,\delta(h_*)$ by~\eqref{eq:lambda} at $k_n,k_n'$ and the continuity of $\delta$. The points $e(h)$ and $e(h')$ lie in $e(\mathcal N(h_*))=K(h_*)$, so $e(h)=\kappa(h_*)$ and $e(h')=\kappa'(h_*)$ with $\kappa,\kappa'\in K$. As $h_{\le i}=h'_{\le i}$, $\kappa(h_*)_{\le i}=e(h)_{\le i}=e_{\le i}(h_{\le i})=e_{\le i}(h'_{\le i})=e(h')_{\le i}=\kappa'(h_*)_{\le i}$, and, as $\lambda(e)=1$, $\lambda(\kappa)\,\delta(h_*)=\delta(\kappa(h_*))=\delta(e(h))=\lambda(e)\,\delta(h)=g\,\delta(h_*)$; so $\lambda(\kappa)=g$, and likewise $\lambda(\kappa')=g'$. With $\kappa^{-1}$ the inverse in $K$,
\[
 \bigl(\kappa^{-1}\kappa'(h_*)\bigr)_{\le i}=\kappa^{-1}_{\le i}\bigl(\kappa'(h_*)_{\le i}\bigr)=\kappa^{-1}_{\le i}\bigl(\kappa(h_*)_{\le i}\bigr)=(\kappa^{-1}\kappa)(h_*)_{\le i}=e(h_*)_{\le i}=(h_*)_{\le i} .
\]
So $\kappa^{-1}\kappa'\in\mathrm{Stab}_i$ and $g^{-1}g'\in L_i$, a contradiction. In particular $\alpha_k(\omega)\mapsto\lambda(k)L_i$ is a well defined map of $\Omega$ onto $L_{i-1}/L_i$, and it turns $\alpha_{k''}$ into the left multiplication by $\lambda(k'')$.
\par\endgroup

\begingroup\par  %
\emph{Step 6: a quotient of a compact group.} Aim: a locally constant homomorphism $\chi$ of $\overline Q$ onto $P(L_{i-1},L_i)$, and through it a finite subgroup of $\mathrm O(m)$ that maps onto $P(L_{i-1},L_i)$. For $k\in\mathrm{Stab}_{i-1}$ let $\chi_k$ be the permutation $aL_i\mapsto\lambda(k)aL_i$ of $L_{i-1}/L_i$. As $\lambda$ is a homomorphism and $L_{i-1}=\lambda(\mathrm{Stab}_{i-1})$, $k\mapsto\chi_k$ is a homomorphism of $\mathrm{Stab}_{i-1}$ onto $P(L_{i-1},L_i)$, and every coset has the form $\lambda(k'')L_i$ with $k''\in\mathrm{Stab}_{i-1}$. For $k,k'\in\mathrm{Stab}_{i-1}$, as $\Omega=\{\alpha_{k''}(\omega)\}$ and $\alpha_k\circ\alpha_{k''}=\alpha_{kk''}$ (Step~4),
\[ \sup_{x\in\Omega}\norm{\alpha_k(x)-\alpha_{k'}(x)}=\sup_{k''\in\mathrm{Stab}_{i-1}}\norm{\alpha_{kk''}(\omega)-\alpha_{k'k''}(\omega)} . \]
If this supremum is $<r$, Step~5 applied to $kk''$ and $k'k''$ gives $\lambda(k)\lambda(k'')L_i=\lambda(k')\lambda(k'')L_i$ for every $k''$, that is, $\chi_k=\chi_{k'}$. For $\alpha_k|_V=\alpha_{k'}|_V$ the supremum is $0$, so $\chi(\alpha_k|_V)=\chi_k$ is well defined on $Q$; it is a homomorphism onto $P(L_{i-1},L_i)$, as $k\mapsto\alpha_k|_V$ is one (Step~4), and $\chi(\alpha)=\chi(\alpha')$ whenever $\sup_{x\in\Omega}\norm{\alpha(x)-\alpha'(x)}<r$. Every $\alpha\in\overline Q$ is the pointwise limit of a sequence $\alpha_n\in Q$; as these maps are affine, convergence on an affine basis of $V$ gives convergence of their coefficients, hence $\alpha_n\to\alpha$ uniformly on the bounded set $\Omega$. So the $\alpha_n$ are eventually pairwise $r$-close on $\Omega$, and $\chi(\alpha_n)$ is eventually constant; let $\chi(\alpha)$ be this value. It does not depend on the sequence (two sequences interleave into one); $\chi$ is a homomorphism of $\overline Q$, as $\alpha_n\alpha'_n\to\alpha\alpha'$; and $\chi(\alpha)=\chi(\alpha')$ whenever $\sup_{x\in\Omega}\norm{\alpha(x)-\alpha'(x)}<r$, as the approximating sequences are then $r$-close for large $n$. So $\chi$ is locally constant. By Step~4, $\tau(\overline Q)$ is a subgroup of $\mathrm O(m)$, compact as $\tau$ is continuous; so it is closed in the Lie group $\mathrm{GL}(m,\R)$ and, by the closed-subgroup theorem \citep[Thm.~20.12]{lee2013smooth}, a compact Lie group. The inverse $\tau^{-1}$ is a homomorphism on $\tau(\overline Q)$, so $\chi\circ\tau^{-1}$ is a homomorphism of $\tau(\overline Q)$ onto $P(L_{i-1},L_i)$. For $M,M'\in\tau(\overline Q)$, by the formula for $\tau^{-1}$ in Step~4,
\[ \sup_{x\in\Omega}\norm{\tau^{-1}(M')(x)-\tau^{-1}(M)(x)}\le\norm{JY^{-1}}\,\norm{YJ^{-1}}\,\norm{M'-M}\,\sup_{x\in\Omega}\norm{x-\varphi(\bar y)} . \]
As $\Omega$ is bounded, the right side is $<r$ for $M'$ close to $M$, so $\chi\circ\tau^{-1}$ is locally constant, and hence constant on every connected component of $\tau(\overline Q)$, as two distinct values on one component would split it into two disjoint nonempty open sets. As a compact Lie group, $\tau(\overline Q)$ has a finite subgroup $F$ that meets every connected component \citep[Ch.~2, Lemma~2.15, p.~43]{lee1968supplements}. For $M\in\tau(\overline Q)$ choose $f\in F$ in the connected component of $M$; then $\chi(\tau^{-1}(f))=\chi(\tau^{-1}(M))$, so $\chi\circ\tau^{-1}$ maps $F$ onto $P(L_{i-1},L_i)$. As $\iota(f)=\operatorname{diag}(f,I_{S_i-m})$ is an injective homomorphism, $\chi\circ\tau^{-1}\circ\iota^{-1}$ maps the finite subgroup $\iota(F)$ of $\mathrm O(S_i)$ onto $P(L_{i-1},L_i)$, which proves~(i).
\hfill$\square$
\par\endgroup

\begingroup\par  %
\paragraph{Proof of Theorem~\ref{thm:cascade}(ii).}
The stack has window bound $1$. We show that the chain $L_j=\lambda(\mathrm{Stab}_j)$ which the proof of~(i) constructs for it has the properties of~(ii), for one block triangular layer at a time; as the chain is the same each time, one chain serves all these layers. Fix such a layer $i$, with its $T_i$ and its block sizes $k_{i,j}$.

\emph{Change of basis.} We first pass to the coordinates in which the values of $A_i$ are block upper triangular, and show that the chain does not change. Replace $h_i$ by $T_i^{-1}h_i$, the initial state included: layer $i$ then has the transition $T_i^{-1}A_iT_i$, the write $T_i^{-1}b_i$ and the output map $\psi_i(\cdot,T_i\,\cdot)$, so the outputs of all layers are the same as before. Let $\widehat T(h_1,\ldots,h_d)=(h_1,\ldots,T_i^{-1}h_i,\ldots,h_d)$ be this change of coordinates of the state. In the new coordinates the set of reached states is $\widehat T\mathcal H$, the readout is $\Psi(x,\widehat T^{-1}\,\cdot)$, and the map of a word $u$ is $\widehat T\circ F_u\circ\widehat T^{-1}$: the stack is again continuous and decides with the same margin. Write $C(\sigma)=\widehat T\circ\sigma\circ\widehat T^{-1}$. The enveloping semigroup of the stack in the new coordinates is $C(\mathcal E)$, as $C$ respects composition and pointwise limits. The proof of~(i) chooses $\mathcal N$, $e$ and $h_*$; for the stack in the new coordinates we choose $C(\mathcal N)$, $C(e)$ and $\widehat Th_*$. Then its group is $C(K)$ and its decision map is $\delta\circ\widehat T^{-1}$. Its homomorphism onto $G$ is not $\lambda$ but $\lambda\circ C^{-1}$, which takes at $C(\sigma)$ the value $\lambda(\sigma)$: by~\eqref{eq:lambda}, $(\delta\circ\widehat T^{-1})\bigl(C(\sigma)(\widehat Th)\bigr)=\delta(\sigma(h))=\lambda(\sigma)\,\delta(h)=\lambda(\sigma)\,(\delta\circ\widehat T^{-1})(\widehat Th)$. As $\widehat T$ acts on every layer separately, $C(k)$ fixes the first $j$ layers of $\widehat Th_*$ exactly when $k$ fixes those of $h_*$, so its stabilizers are the $C(\mathrm{Stab}_j)$. Its chain is therefore $(\lambda\circ C^{-1})(C(\mathrm{Stab}_j))=\lambda(\mathrm{Stab}_j)=L_j$: the chain is unchanged. The claim concerns only the groups $L_{i-1}$ and $L_i$, so it suffices to prove it for the stack in the new coordinates. From now on we work with this transformed stack and write its state, its maps and the objects of the proof of~(i) without a mark, as $h_i$, $A_i$, $\mathcal E$, $K$, $\lambda$ and so on: every value of $A_i$ is block upper triangular with diagonal blocks of the sizes $k_{i,j}$. It is a continuous stack of window bound $1$ that $\gamma$-decides $(G,\pi,\mathrm{id})$, so the proof of~(i) holds for it as it stands.

\emph{Set-up.} For the layer $i$ we use the fibre $\Theta_{c_0}$ of Step~3, and Steps~4 to~6 of the proof of~(i) define $c_0$, $\omega$, the maps $\alpha_k$, $k\in\mathrm{Stab}_{i-1}$, the orbit $\Omega$, its affine hull $V$ with the direction space $V'$, the group $Q$ with its closure $\overline Q$, and $\chi$; we use them as they are defined there. In the notation of Step~4, $\varphi(y)=\omega_0+Jy$ and $\hat\alpha(y)=B_\alpha y+\beta_\alpha$, every $\alpha\in\overline Q$ is
\[
 \alpha(v)=\varphi\bigl(\hat\alpha(\varphi^{-1}(v))\bigr)=\alpha(\omega_0)+JB_\alpha J^{-1}(v-\omega_0)\qquad(v\in V),
\]
as $\varphi^{-1}(v)=J^{-1}(v-\omega_0)$ and $\alpha(\omega_0)=\omega_0+J\beta_\alpha$. So $\ell(\alpha)=JB_\alpha J^{-1}$, a linear map of $V'$, is the \emph{linear part} of $\alpha$ (this map $\ell$ is unrelated to the window bound $\ell$): $\alpha(v)-\alpha(w)=\ell(\alpha)(v-w)$ for $v,w\in V$. As $\alpha\mapsto B_\alpha$ is an injective homomorphism of $\overline Q$ onto a compact group (Step~4), $\ell$ is an isomorphism of $\overline Q$ onto the compact group $\mathcal K=\ell(\overline Q)$; we write $\ell(\alpha_k)$ for $\ell(\alpha_k|_V)$.

\emph{Blocks.} Let $W_j\subseteq\R^{S_i}$ be the span of the first $k_{i,1}+\cdots+k_{i,j}$ standard basis vectors, that is, the vectors whose coordinates beyond the first $j$ blocks vanish, $W_0=0$. A chain $W_0\subseteq W_1\subseteq\cdots$ of subspaces is called a \emph{flag}, and a linear map \emph{preserves} it if it maps every $W_j$ into itself. As the values of $A_i$ are block upper triangular, every product $M$ of them maps each $W_j$ into itself and acts on $W_j/W_{j-1}\cong\R^{k_{i,j}}$ as the product $D_j(M)$ of the $j$-th diagonal blocks.

\emph{Limits.} The hypothesis concerns the matrices of the model, and $\mathcal K$ consists of limits; we show that on $V'$ every $\ell(\alpha_k)$ is a limit of products of values of $A_i$. Let $k\in\mathrm{Stab}_{i-1}$. As $k\in\mathcal E$, there is a net of words with $F_{u_\nu}\to k$ pointwise on $\overline{\mathcal H}$. By~\eqref{eq:cascade_form}, for $\theta\in\Theta_{c_0}$,
\[
 F_{u_\nu}(c_0,\theta)_i=M_\nu\theta+\beta_\nu,\qquad M_\nu=\widetilde A_i(u_\nu,c_0),
\]
and $M_\nu$ is a product of values of $A_i$ in the sense of Definition~\ref{def:continuous_stack}: their arguments arise in computing $F_x$ at points of $\overline{\mathcal H}$, for the tokens $x$ of $u_\nu$. For $\omega',\omega''\in\Omega$ therefore
\[
 M_\nu(\omega'-\omega'')=F_{u_\nu}(c_0,\omega')_i-F_{u_\nu}(c_0,\omega'')_i\ \longrightarrow\ \alpha_k(\omega')-\alpha_k(\omega'')=\ell(\alpha_k)(\omega'-\omega'').
\]
As $V=\operatorname{aff}\Omega$, the differences $\omega'-\omega''$ span $V'$; so $M_\nu v\to\ell(\alpha_k)v$ for every $v\in V'$.

\emph{The flag.} Put $V'_j=V'\cap W_j$. For $v\in V'_j$ the vectors $M_\nu v$ lie in $W_j$ (``Blocks''), which is closed, so their limit $\ell(\alpha_k)v$ lies in $W_j$; it lies in $V'$, as $\ell(\alpha_k)$ is a map of $V'$. So $\ell(\alpha_k)$ maps $V'_j$ into itself. Every $\alpha\in\overline Q$ is a pointwise limit of elements $\alpha'$ of $Q$, and then $\ell(\alpha')v\to\ell(\alpha)v$ for $v\in V'$, as $\ell(\alpha)(v_1-v_2)=\alpha(v_1)-\alpha(v_2)$ for $v_1,v_2\in V$; as $V'_j$ is closed, every element of $\mathcal K$ maps $V'_j$ into itself. The group $\mathcal K$ preserves the inner product $\langle v,w\rangle=(YJ^{-1}v)^\top(YJ^{-1}w)$ on $V'$, with $Y$ and $\tau$ of Step~4: $YJ^{-1}\ell(\alpha)=YB_\alpha J^{-1}=\tau(\alpha)\,YJ^{-1}$, and $\tau(\alpha)$ is orthogonal. Let $X_j$ be the orthogonal complement of $V'_{j-1}$ in $V'_j$ for it, so $V'_j=V'_{j-1}\oplus X_j$. An element $\kappa$ of $\mathcal K$ is invertible, so it maps $V'_{j-1}$ and $V'_j$ onto themselves, and it preserves the inner product; so it maps $X_j$ onto itself. And $V'=\bigoplus_jX_j$, as $V'_0=0$ and the last $V'_j$ is $V'$. Let $J$ be the set of the blocks $j$ with $X_j\ne0$; then $V'=\bigoplus_{j\in J}X_j$. Let $q_j$ be the quotient map $W_j\to W_j/W_{j-1}\cong\R^{k_{i,j}}$, which has the kernel $W_{j-1}$, and put $\widetilde V_j=q_j(V'_j)$. As $W_{j-1}\cap V'_j=V'_{j-1}$, the map $q_j$ vanishes on $V'_{j-1}$, and a vector of $X_j$ in its kernel lies in $X_j\cap V'_{j-1}=0$: $q_j$ is injective on $X_j$. So $\widetilde V_j=q_j(X_j)$, and $q_j$ maps $X_j$ isomorphically onto $\widetilde V_j$. So $\widetilde V_j\ne0$ exactly for $j\in J$. For $j\in J$ let $s_j:\widetilde V_j\to X_j$ be the inverse of this isomorphism, and for $\kappa\in\mathcal K$ put
\[
 \rho_j(\kappa)=q_j\circ\kappa\circ s_j:\qquad \widetilde V_j\ \xrightarrow{\ s_j\ }\ X_j\ \xrightarrow{\ \kappa\ }\ X_j\ \xrightarrow{\ q_j\ }\ \widetilde V_j ,
\]
that is, $\kappa$ on $X_j$, read in the coordinates of block $j$. As $s_j\circ q_j$ is the identity on $X_j$ and $\kappa$ maps $X_j$ onto itself, $\rho_j(\kappa\kappa')=\rho_j(\kappa)\rho_j(\kappa')$. So $\rho=(\rho_j)_{j\in J}$ is a continuous homomorphism of $\mathcal K$ into $\prod_{j\in J}\mathrm{GL}(\widetilde V_j)$. It is injective: if every $\rho_j(\kappa)$, $j\in J$, is the identity, then $\kappa x=s_jq_j\kappa x=s_j\rho_j(\kappa)q_jx=s_jq_jx=x$ for $x\in X_j$, $j\in J$, so $\kappa$ is the identity on $V'=\bigoplus_{j\in J}X_j$. Moreover, for $j\in J$, $q_j(\kappa v)=\rho_j(\kappa)\,q_j(v)$ for every $v\in V'_j$: for $v=u+x$ with $u\in V'_{j-1}$ and $x\in X_j$, $q_j(v)=q_j(x)$ and $q_j(\kappa v)=q_j(\kappa x)$, as $\kappa u\in V'_{j-1}$, and $q_j(\kappa x)=q_j\kappa s_jq_j(x)=\rho_j(\kappa)q_j(x)$. For $j\in J$ and $v\in V'_j$ with class $\xi=q_j(v)$, the class of $M_\nu v$ is $D_j(M_\nu)\xi$, so
\begin{equation}
 D_j(M_\nu)\,\xi\to\rho_j(\ell(\alpha_k))\,\xi\qquad(\xi\in\widetilde V_j).
 \label{eq:cascade_blocks}
\end{equation}
The blocks above the diagonal do not enter.

\emph{Conclusion.} The map $\alpha\mapsto\rho(\ell(\alpha))$ is an injective continuous homomorphism of the compact group $\overline Q$; so its image $\rho(\mathcal K)$ is a compact group isomorphic to $\overline Q$. Every $\rho_j(\kappa)$, $j\in J$, preserves the inner product $\langle\xi,\xi'\rangle_j=\langle s_j\xi,s_j\xi'\rangle$ of $\widetilde V_j$, which is the inner product of $V'$ on $X_j$ carried over by $s_j$, as $\rho_j(\kappa)=q_j\kappa s_j$ and $\kappa$ preserves $\langle\cdot,\cdot\rangle$ on $X_j$. So in a basis of $\widetilde V_j$ that is orthonormal for $\langle\cdot,\cdot\rangle_j$ the matrix of $\rho_j(\kappa)$ is orthogonal, and passing to these matrices maps $\rho(\mathcal K)$ isomorphically onto a compact subgroup of $\prod_{j\in J}\mathrm O(\dim\widetilde V_j)\le\prod_{j\in J}\mathrm O(k_{i,j})$. As in Step~6 a finite subgroup of it maps onto $P(L_{i-1},L_i)$. Now let all diagonal blocks have nonnegative determinant, and let $j\in J$. If $\widetilde V_j=\R^{k_{i,j}}$, then $D_j(M_\nu)\to\rho_j(\ell(\alpha_k))$ by~\eqref{eq:cascade_blocks}, so $\det\circ\rho_j\ge0$ on $\ell(Q)$ and, by continuity, on $\mathcal K$; as every value of $\rho_j$ is invertible and orthogonal for the invariant inner product, its determinant is one. If $\dim\widetilde V_j=n<k_{i,j}$, then $n\ge1$, and the map $g\mapsto\operatorname{diag}(g,\det g)$ embeds $\mathrm O(n)$ in $\mathrm{SO}(n+1)\le\mathrm{SO}(k_{i,j})$. So $\rho(\mathcal K)$ is isomorphic to a compact subgroup of $\prod_{j\in J}\mathrm{SO}(k_{i,j})$. As before, a finite subgroup of it maps onto $P(L_{i-1},L_i)$. As $\prod_{j\in J}\mathrm O(k_{i,j})\le\prod_j\mathrm O(k_{i,j})$ and $\prod_{j\in J}\mathrm{SO}(k_{i,j})\le\prod_j\mathrm{SO}(k_{i,j})$, with the identity in the factors $j\notin J$, these are the two properties of~(ii) for the chain of the transformed stack, which by ``Change of basis'' is the chain of the given stack.
\hfill$\square$
\par\endgroup

\begingroup\par  %
\paragraph{Proof of Theorem~\ref{thm:cascade}(iii).}
\emph{Positions.} For every $i$ choose a representative $\tau_i(c)\in G$ of each coset $c\in G/L_{i-1}$, with $\tau_i(L_{i-1})=1$. The \emph{position} of $g\in G$ in layer $i$ is the coset $\operatorname{pos}_i(g)=\tau_i(gL_{i-1})^{-1}gL_i$ in $L_{i-1}/L_i$, and $\operatorname{pos}_i(1)=L_i$. By definition $gL_i=\tau_i(gL_{i-1})\operatorname{pos}_i(g)$, so starting from $gL_0=G$ the positions in the layers $1,\ldots,i$ give $gL_1,\ldots,gL_i$ one after another. For $s\in G$ and $c=gL_{i-1}$,
\[
 \operatorname{pos}_i(sg)=\ell_i(s,c)\operatorname{pos}_i(g),\qquad\ell_i(s,c)=\tau_i(sc)^{-1}s\,\tau_i(c)\in L_{i-1},
\]
as $\tau_i(sc)$ and $s\tau_i(c)$ lie in the same coset $sc$, and $\tau_i(sc)^{-1}sgL_i=\ell_i(s,c)\,\tau_i(c)^{-1}gL_i$.

\emph{Choices.} Let $\theta_i:F_i\to P(L_{i-1},L_i)$ be the given homomorphism. Choose $v_i\in\R^{S_i}$ with $fv_i\ne v_i$ for all $f\in F_i$, $f\ne1$ (finitely many proper fixed spaces do not cover $\R^{S_i}$); then $fv_i=f'v_i$ only for $f=f'$. For each pair $(s,c)\in G\times G/L_{i-1}$ choose $\varphi_i(s,c)\in F_i$ such that $\theta_i(\varphi_i(s,c))$ is the left multiplication by $\ell_i(s,c)$ on $L_{i-1}/L_i$; it exists as $\theta_i$ is onto.

\emph{The stack.} Layer $i$ has the initial state $h_{i,0}=v_i$, no write, and on a token $x$ after a word $w$ the transition $A_i=\varphi_i(\pi(x),c)$ with $c=\pi(w)L_{i-1}$. For $i<d$ the output of layer $i$ passes on the token and the states, $y_{i,t}=(x_t,h_{1,t},\ldots,h_{i,t})$; the output map of layer $d$ is fixed under ``Readout''. By induction on the length of $w$, and within a step on $i$, after $w$ the state of layer $i$ is $fv_i$ for an $f\in F_i$ with $\theta_i(f)(L_i)=\operatorname{pos}_i(\pi(w))$ ($f=1$ for $w=\emptyset$). When layer $i$ processes $x$, the layers below have already done so, and by this claim their states give the positions of $\pi(wx)$ in the layers $1,\ldots,i-1$, hence, by the recursion of ``Positions'', the coset $\pi(wx)L_{i-1}$, and layer $i$ obtains $c=\pi(x)^{-1}\pi(wx)L_{i-1}$ from its input. Its new state is $\varphi_i(s,c)fv_i$, $s=\pi(x)$, and as $\theta_i$ is a homomorphism, $\theta_i(\varphi_i(s,c)f)(L_i)=\ell_i(s,c)\operatorname{pos}_i(\pi(w))=\operatorname{pos}_i(\pi(wx))$. So the set $\mathcal H$ of reached states is finite; it is bounded and closed, every map on it is continuous, and the stack is continuous.

\emph{Readout.} The state $fv_i$ of layer $i$ after $w$ determines $f$, by the choice of $v_i$, hence $\operatorname{pos}_i(\pi(w))$. The positions in all layers give $\pi(w)L_d=\{\pi(w)\}$, as $L_d=1$; this is where the chain has to end in the trivial group. So the state $h(w)$ of the stack determines $\pi(w)$, and each point of the finite set $\mathcal H$ has one label $\pi(w)$. Let the output map of layer $d$ send each state of the stack to $e_{\pi(w)}\in\R^{\abs G}$, the unit vector of its label; a continuous map with these values on the finite set $\mathcal H$ exists. The stack then $\gamma$-decides through the argmax regions of Section~\ref{sec:tasks_sub} for every $\gamma\le1/\sqrt2$, the distance from $e_g$ to the boundary of its region. If $F_i\le\prod_\eta\mathrm O(k_{i,\eta})$, the matrices $A_i$ are block diagonal with orthogonal blocks.
\hfill$\square$
\par\endgroup

\paragraph{Proof of Corollary~\ref{cor:cascade}.}
(i) For $d=1$ the chain is $G\ge1$, and $P(G,1)$ is $G$ acting on itself, isomorphic to $G$; Theorem~\ref{thm:cascade}(i)
gives necessity and~(iii) sufficiency.  %

\begingroup\par  %
(ii) \emph{Derived length.} Fix a layer $i$ and let $z_1,\ldots,z_n$, $n=S_i$, be a basis of $\C^n$ in which all values $A$ of $A_i$ are upper triangular, $Az_j=\lambda_jz_j+\sum_{k<j}c_{jk}z_k$ with $\lambda_j=\lambda_j(A)$, and write $z_j=v_j+\mathrm iw_j$, $\lambda_j=a_j+\mathrm ib_j$ and $W_j=\operatorname{span}_{\R}(v_1,w_1,\ldots,v_j,w_j)$, $W_0=0$. As $A$ is real, the real and imaginary parts give
\[
 Av_j\equiv a_jv_j-b_jw_j,\qquad Aw_j\equiv b_jv_j+a_jw_j\qquad\text{modulo }W_{j-1}.
\]
So $AW_j\subseteq W_j$, and $W_n=\R^n$, as the $z_j$ span $\C^n$. The $2n$ real vectors $v_j,w_j$ are not independent: step $j$ adds $\dim W_j-\dim W_{j-1}\in\{0,1,2\}$ dimensions, and all steps together add $n$. Choose a basis of $\R^n$ step by step, the same for all values $A$, extending a basis of $W_{j-1}$ by vectors among $v_j,w_j$ to a basis of $W_j$. In this basis every $A$ is an $n\times n$ block upper triangular matrix with one diagonal block, of size $\dim W_j-\dim W_{j-1}$, for each $j$ with $W_j\ne W_{j-1}$. If the step adds $2$, no combination $pv_j+qw_j$ with $(p,q)\ne(0,0)$ lies in $W_{j-1}$, and by the congruences the block is $\bigl(\begin{smallmatrix}a_j&b_j\\-b_j&a_j\end{smallmatrix}\bigr)$ in the basis $v_j,w_j$, of determinant $a_j^2+b_j^2\ge0$. If the step adds $1$, let $v_j\notin W_{j-1}$ and $w_j\equiv rv_j$ modulo $W_{j-1}$ with a real $r$. Then $Av_j\equiv(a_j-b_jr)v_j$ and $Aw_j\equiv(b_j+a_jr)v_j$, while $Aw_j\equiv rAv_j$, as $A$ maps $W_{j-1}$ into itself; so $b_j+a_jr=r(a_j-b_jr)$, that is, $b_j(1+r^2)=0$. Hence $b_j=0$, and the block has size $1$ and the real entry $a_j=\lambda_j$. The case $v_j\in W_{j-1}$, $w_j\notin W_{j-1}$ is alike: the first congruence gives $b_jw_j\equiv0$, so $b_j=0$. So every layer is block triangular with blocks of sizes $1$ and $2$. The blocks of size $2$ have nonnegative determinant; a block of size $1$ is a real number $\lambda_j(A)$, which may be negative. Extend the stack: for each block of size $1$ give its layer one more coordinate $h'_j$, with $h'_{j,t}=\lambda_j(A)\,h'_{j,t-1}$ for the value $A$ of $A_i$ at step $t$, with initial state $0$, not written to, not coupled to the other coordinates and not read by $\psi_i$. These coordinates stay $0$. So the extended stack has the states $(h,0)$, $h\in\mathcal H$, the same $d$ layers and the same outputs as the given one: it is continuous and still $\gamma$-decides $(G,\pi,\mathrm{id})$. Let $j_1<\cdots<j_c$ be the steps with a block of size $1$, and $u_k\in\{v_{j_k},w_{j_k}\}$ the basis vector chosen at step $j_k$. Layer $i$ of the extended stack has the state space $\R^{n+c}$ and the transitions $\operatorname{diag}(A,\lambda_{j_1}(A),\ldots,\lambda_{j_c}(A))$, which map $(u,0)\mapsto(Au,0)$, $u\in\R^n$, and $e_{n+k}\mapsto\lambda_{j_k}(A)\,e_{n+k}$. The vectors $(u,0)$, $u$ in the basis above, and $e_{n+1},\ldots,e_{n+c}$ form a basis of $\R^{n+c}$; order it so that $e_{n+k}$ comes directly after $(u_k,0)$. In this basis the extended transitions are block upper triangular, with the blocks of size $2$ as before and the block $\lambda_{j_k}(A)I_2$ on the pair $(u_k,0),\,e_{n+k}$. So all blocks have size $2$ and nonnegative determinant. We apply Theorem~\ref{thm:cascade}(ii) to the extended stack and use its chain, as the claim concerns only $G$ and $d$: each $P_i=P(L_{i-1},L_i)$ is a quotient of a finite subgroup of a product of copies of $\mathrm{SO}(2)$. Rotations of a plane commute, so this subgroup is abelian, and so is its homomorphic image $P_i$. Let $N_i$ be the kernel of the homomorphism $s\mapsto(aL_i\mapsto saL_i)$ of $L_{i-1}$ onto $P_i$, the set of all $s\in L_{i-1}$ that fix every coset. Such an $s$ fixes the coset $L_i$, so $N_i\le L_i$. As $P_i$ is abelian, the homomorphism maps every commutator $aba^{-1}b^{-1}$ of $L_{i-1}$ to the identity; so $[L_{i-1},L_{i-1}]\le N_i\le L_i$. By induction $G^{(i)}\le L_i$, and $G^{(d)}\le L_d=1$.
\par\endgroup

\begingroup\par  %
\emph{Converse.} Let $G$ be solvable of derived length at most $d$, and take the chain $L_i=G^{(i)}$, which ends with $L_d=1$. As $L_i$ is normal in $L_{i-1}$ with an abelian quotient, $P(L_{i-1},L_i)\cong L_{i-1}/L_i$ is a finite abelian group, hence isomorphic to some $\mathbb Z/n_1\times\cdots\times\mathbb Z/n_m$ \citep[Thm.~14.7.3]{artin2011algebra}. In $\R^{2m}$, a sum of $m$ planes, let $R_l$ be the rotation of the $l$-th plane by $2\pi/n_l$ that fixes the other planes. The $R_l$ commute and $R_l$ has order $n_l$, so $(t_1,\ldots,t_m)\mapsto R_1^{t_1}\cdots R_m^{t_m}$ is an isomorphism of $\mathbb Z/n_1\times\cdots\times\mathbb Z/n_m$ onto a finite abelian group $F_i\le\mathrm O(2m)$ (for $m=0$, which occurs when $L_{i-1}=L_i$, take $F_i=\{1\}\le\mathrm O(1)$). So $F_i$ has a homomorphism onto $P(L_{i-1},L_i)$, and Theorem~\ref{thm:cascade}(iii) gives a stack of $d$ layers that decides $G$ whose values of $A_i$ lie in $F_i$: they commute pairwise and, being orthogonal, are diagonalizable over $\C$.
\par\endgroup

\begingroup\par  %
(iii) \emph{Simple sections.} A \emph{simple section} of a group is a section that is a simple group. A section of a section of a group $W$ is a section of $W$: if $\varphi$ is a homomorphism of a subgroup $A\le W$ onto $C$, and $\psi$ one of a subgroup $A_1\le C$ onto $D$, then $\psi\circ\varphi$ maps the subgroup $\varphi^{-1}(A_1)\le W$ onto $D$. We use the three isomorphism theorems \citep[Thms.~16.1, 16.4, 16.5]{armstrong1988groups}. First: the kernel $B$ of a homomorphism of a group $A$ onto a group $C$ is normal in $A$, and $C\cong A/B$. Second: for a subgroup $X$ and a normal subgroup $Y$ of a group, $XY=\{xy:x\in X,\ y\in Y\}$ is a subgroup, and $XY/Y\cong X/(X\cap Y)$. Third: for normal subgroups $B\le M$ of $A$, $M/B$ is normal in $A/B$, and $A/M$ is a quotient of $A/B$.

(a) We show: if $1=W_0\le W_1\le\cdots\le W_r=W$ are normal subgroups of a group $W$, then every simple section $C$ of $W$ is a section of some $W_j/W_{j-1}$. A homomorphism maps a subgroup $A\le W$ onto $C$, and $C\cong A/B$ for its kernel $B$, by the first theorem; so $A/B$ is simple. Put $A_j=A\cap W_j$. The subgroups $A_jB$ are normal in $A$, as $A_j$ and $B$ are, and increase from $B$ to $A\ne B$; let $j\ge1$ be least with $A_jB=A$. Then $M=A_{j-1}B$ is a normal subgroup of $A$ with $B\le M\ne A$, so by the third theorem $M/B$ is a normal subgroup of $A/B$, and $M/B\ne A/B$. As $A/B$ is simple, $M/B$ is trivial: $M=B$, so $A_{j-1}\le B$. The second theorem in $A$, with $X=A_j$ and $Y=B$, gives $A/B=A_jB/B\cong A_j/(A_j\cap B)$. As $A_{j-1}\le A_j\cap B$ are normal in $A_j$, the third theorem makes this a quotient of $A_j/A_{j-1}$. The second theorem in $W$, with $X=A_j$ and $Y=W_{j-1}$, gives $A_j/A_{j-1}\cong A_jW_{j-1}/W_{j-1}\le W_j/W_{j-1}$, as $A_j\cap W_{j-1}=A_{j-1}$. So $C$ is a section of $W_j/W_{j-1}$.

(b) We show: for every chain $G=L_0\ge\cdots\ge L_d=1$ of a finite group $G$, every simple section $C$ of $G$ is a section of some $P(L_{i-1},L_i)$. First we choose $i$. The group $C$ is a section of $L_0=G$, and it is not a section of $L_d=1$, as $C\ne1$. So there is a least $i\ge1$ such that $C$ is not a section of $L_i$; then $C$ is a simple section of $L_{i-1}$. We show that $C$ is a section of $P(L_{i-1},L_i)$ for this $i$. Let $N_i$ be the kernel of the homomorphism $s\mapsto(aL_i\mapsto saL_i)$ of $L_{i-1}$ onto $P(L_{i-1},L_i)$; as in the proof of~(ii), $N_i\le L_i$. By the first theorem $N_i$ is normal in $L_{i-1}$, and $L_{i-1}/N_i\cong P(L_{i-1},L_i)$. By~(a) for the group $L_{i-1}$ and its normal subgroups $1\le N_i\le L_{i-1}$, $C$ is a section of $N_i$ or of $L_{i-1}/N_i$. It is not a section of $N_i$, as then it would be a section of $L_i$. So $C$ is a section of $L_{i-1}/N_i\cong P(L_{i-1},L_i)$.

(c) By Theorem~\ref{thm:cascade}(i),(ii) there is a chain $G=L_0\ge\cdots\ge L_d=1$ such that every $P_i=P(L_{i-1},L_i)$ is a quotient of a finite group $F_i\le\prod_j\mathrm O(k_{i,j})$. A composition factor $C$ of $G$ is, by its definition, a quotient of a subgroup of $G$ and a simple group, so it is a simple section of $G$. By~(b), $C$ is a section of some $P_i$, and hence of $F_i$, as $P_i$ is a quotient of $F_i$. Let $H_j$ be the projection of $F_i$ to $\mathrm O(k_{i,j})$, a finite group. Then $F_i\le W=H_1\times\cdots\times H_m$, so $C$ is a simple section of $W$, and the subgroups $W_j=H_1\times\cdots\times H_j\times1\times\cdots\times1$ are normal in $W$, with $W_j/W_{j-1}\cong H_j$. By~(a), $C$ is a section of some $H_j$, a finite subgroup of $\mathrm O(k_{i,j})$. This is the first claim. A finite subgroup $D$ of $\mathrm O(1)$ or $\mathrm O(2)$ is cyclic or dihedral \citep[Thm.~19.1]{armstrong1988groups}, so it has a cyclic normal subgroup $R$ with $D/R$ of order at most $2$. By~(a) for $1\le R\le D$, a simple section of $D$ is a section of $R$ or of $D/R$, hence abelian. So if all $k_{i,j}\le2$, every composition factor of $G$ is abelian. Then $G$ is solvable: in the chain $1=N_0\trianglelefteq\cdots\trianglelefteq N_r=G$ that defines the composition factors, every $N_j/N_{j-1}$ is abelian. So for $a,b\in N_j$, $(aba^{-1}b^{-1})N_{j-1}=(aN_{j-1})(bN_{j-1})(aN_{j-1})^{-1}(bN_{j-1})^{-1}=N_{j-1}$, that is, $aba^{-1}b^{-1}\in N_{j-1}$. Hence $G^{(l)}\le N_{r-l}$ by induction on $l$, and $G^{(r)}=1$. Finally, if $G=A_5$, its composition factor $A_5$, simple and not abelian, is a section of a finite subgroup of some $\mathrm O(k_{i,j})$; that block has $k_{i,j}\ge3$, as $A_5$ is not abelian.
\par\endgroup
\hfill$\square$

\paragraph{Proof of Corollary~\ref{cor:block_size}.}
\emph{Sections of products.} Let $G$ have a non-abelian normal subgroup $N_0$ that lies in every nontrivial normal
subgroup of $G$, and let $\theta$ be a homomorphism of a subgroup $F$ of $H_1\times\cdots\times H_r$ onto $G$. Then $\theta$ factors
through the projection $\mathrm{pr}_j$ of $F$ to some $H_j$: $\theta=\theta_j\circ\mathrm{pr}_j$ for a homomorphism $\theta_j$ of $\mathrm{pr}_j(F)$ onto $G$. For $r=1$ take $\theta_1=\theta$. For $r\ge2$ let $\mathrm{pr}_1$ and $\mathrm{pr}'$ be the projections of $F$ to $H_1$ and to
$H'=H_2\times\cdots\times H_r$. Their kernels, $F\cap(1\times H')$ and $F\cap(H_1\times1)$, commute elementwise, and so do
their images under $\theta$, which are normal subgroups of $G$. If both images were nontrivial, both would contain $N_0$,
and $N_0$ would be abelian. So $\theta$ is trivial on one of the kernels. If it is the kernel of $\mathrm{pr}_1$, then $\theta_1(\mathrm{pr}_1(f))=\theta(f)$ is well defined, and $\theta=\theta_1\circ\mathrm{pr}_1$. Otherwise $\theta'(\mathrm{pr}'(f))=\theta(f)$ defines a homomorphism $\theta'$ of $\mathrm{pr}'(F)\le H'$ onto $G$. By induction on $r$, $\theta'$ factors through the projection of $\mathrm{pr}'(F)$ to some $H_j$, $j\ge2$, and this projection composed with $\mathrm{pr}'$ is $\mathrm{pr}_j$.

\begingroup\par  %
(i) By Theorem~\ref{thm:cascade}(i),(ii) with $d=1$ the chain is $G\ge1$, and $P(G,1)\cong G$ as in the proof of
Corollary~\ref{cor:cascade}(i). So $G$ is a quotient of a finite subgroup $F\le\prod_j\mathrm O(k_j)$, with $F\le\prod_j\mathrm{SO}(k_j)$ if moreover the condition on the determinants holds. By the statement above, $G$ is a quotient of the projection of $F$ to one factor, a finite subgroup of $\mathrm O(k_j)$, respectively of $\mathrm{SO}(k_j)$.
\par\endgroup

\begingroup\par  %
(ii) For $A_5$ this is Corollary~\ref{cor:cascade}(iii). Let $G=S_5$. Its normal subgroups are $1$, $A_5$ and $S_5$, and $A_5$ is not abelian, so~(i)
applies: for some $j$, $S_5$ is a quotient of a finite subgroup of $\mathrm O(k_j)$, and of $\mathrm{SO}(k_j)$ if the diagonal blocks of all values have nonnegative determinant. As $A\mapsto\operatorname{diag}(A,I_{n-k})$ embeds $\mathrm O(k)$ in $\mathrm O(n)$ and $\mathrm{SO}(k)$ in $\mathrm{SO}(n)$ for $k\le n$, it remains to show that $S_5$ is not a quotient of a finite subgroup of $\mathrm O(3)$, which gives $k_j\ge4$, nor of $\mathrm{SO}(4)$, which gives $k_j\ge5$ for nonnegative determinants. Both cases reduce to $\mathrm{SO}(3)$.

\emph{Finite subgroups of $\mathrm{SO}(3)$.} A finite subgroup of $\mathrm{SO}(3)$ is cyclic, dihedral, or isomorphic to $A_4$, $S_4$ or $A_5$ \citep[Thm.~19.2 and Ch.~8]{armstrong1988groups}. In the first four cases it is solvable, and then so are its quotients, but $S_5$ is not solvable; in the last it has order $60<120$. So $S_5$ is not a quotient of a finite subgroup of $\mathrm{SO}(3)$.

\emph{The case $\mathrm O(3)$.} The map $g\mapsto(\det(g)\,g,\det g)$ is an injective homomorphism of $\mathrm O(3)$ into $\mathrm{SO}(3)\times\mathrm O(1)$. So if $S_5$ were a quotient of a finite subgroup of $\mathrm O(3)$, it would be one of a finite subgroup of $\mathrm{SO}(3)\times\mathrm O(1)$, and by the statement above of a finite subgroup of $\mathrm{SO}(3)$ or of $\mathrm O(1)$, a group of order two.
\par\endgroup

\begingroup\par  %
\emph{The case $\mathrm{SO}(4)$.} Let $\mathbb H$ be the quaternions, with the basis $1,\mathrm i,\mathrm j,\mathrm k$. For unit quaternions $u,v$ let $p(u,v)\in\R^{4\times4}$ be the matrix of the linear map $z\mapsto uzv^{-1}$ of $\mathbb H$ in this basis, and $q(u)\in\R^{3\times3}$ the matrix of the linear map $x\mapsto uxu^{-1}$ of the span of $\mathrm i,\mathrm j,\mathrm k$ in the basis $\mathrm i,\mathrm j,\mathrm k$. Then $p$ is a homomorphism of the pairs of unit quaternions onto $\mathrm{SO}(4)$ with kernel $\{\pm(1,1)\}$ \citep[Sec.~2.7]{stillwell2008naive}, and $q$ one of the unit quaternions onto $\mathrm{SO}(3)$ with kernel $\{\pm1\}$ \citep[Thm.~9.4.1]{artin2011algebra}. So, as $q(-u)=q(u)$, $\sigma(p(u,v))=(q(u),q(v))$ defines a homomorphism $\sigma$ of $\mathrm{SO}(4)$ into $\mathrm{SO}(3)\times\mathrm{SO}(3)$, with kernel $\{p(1,1),p(1,-1)\}=\{\pm I_4\}$.
Let $\theta$ be a homomorphism of a finite group $F\le\mathrm{SO}(4)$ onto $S_5$. As $-I_4$ commutes with every matrix, the image of $F\cap\{\pm I_4\}$ under $\theta$ commutes with every element of $\theta(F)=S_5$. The elements of $S_5$ that commute with all of $S_5$ form an abelian normal subgroup; of the normal subgroups $1$, $A_5$ and $S_5$ only $1$ is abelian. So $\theta$ is trivial on $F\cap\{\pm I_4\}$. If $\sigma(f)=\sigma(f')$ for $f,f'\in F$, then $f'f^{-1}\in F\cap\{\pm I_4\}$, and so $\theta(f')=\theta(f)$. Hence $\bar\theta(\sigma(f))=\theta(f)$ is well defined, and $\bar\theta$ is a homomorphism of the finite group $\sigma(F)\le\mathrm{SO}(3)\times\mathrm{SO}(3)$ onto $S_5$. By the statement above, $S_5$ would be a quotient of a finite subgroup of $\mathrm{SO}(3)$.
\par\endgroup
\begingroup\par  %
\emph{Unitary type.}
A component $a_\eta\iota(Q_\eta\Lambda(\phi_\eta))$ with $n_\eta$ complex rows is a real block of size $2n_\eta$ with
determinant $a_\eta^{2n_\eta}\ge0$, as $\iota(Q_\eta\Lambda(\phi_\eta))\in\mathrm{SO}(2n_\eta)$
(Section~\ref{sec:orb_transitions}); so $2n_\eta\ge5$ for some $\eta$ by the bound for nonnegative determinants.
\par\endgroup

\begingroup\par  %
(iii) Let $F\le\mathrm O(k)$ be a finite group with a homomorphism onto $G\cong P(G,1)$ (proof of Corollary~\ref{cor:cascade}(i)). Theorem~\ref{thm:cascade}(iii) with $d=1$, the chain $G\ge1$ and $F_1=F$ gives one layer in component form with one component of size $k$, values in $F$, $a=1$ and $b_1=0$ that decides $G$. For $A_5$ take for $F$
the image of an isomorphism of $A_5$ onto the rotation group of the icosahedron in $\mathrm{SO}(3)$
\citep[Ch.~8]{armstrong1988groups}. Let $e_1,\ldots,e_5$ be the standard basis of $\R^5$ and $M_g$ the permutation matrix of $g\in S_5$, with $M_ge_i=e_{g(i)}$; every $M_g$ is orthogonal, as it permutes the standard basis. For the block of size $5$, $g\mapsto\operatorname{sgn}(g)M_g$ is a homomorphism into
$\mathrm{SO}(5)$, as $\det M_g=\operatorname{sgn}(g)$, and it is injective, as $\operatorname{sgn}(g)M_g=I$ forces $M_g=I$, the entries of $M_g$ being nonnegative. So its image $F\le\mathrm{SO}(5)$ is a finite group that the inverse maps onto $S_5$, which gives the layer with one block of size $5$. For the block of size $4$, consider the subspace $W=\{v\in\R^5:\sum_iv_i=0\}$, of dimension $4$, which every $M_g$ maps onto itself. Let the columns of $Z\in\R^{5\times4}$ be an orthonormal basis of $W$, so $Z^\top Z=I_4$ and $ZZ^\top w=w$ for $w\in W$, and let $\rho(g)=Z^\top M_gZ$. As the columns of $M_gZ$ lie in $W$, $Z\rho(g)=ZZ^\top M_gZ=M_gZ$. Hence $\rho(g)\rho(g')=Z^\top M_gZ\rho(g')=Z^\top M_gM_{g'}Z=\rho(gg')$ and $\rho(g)^\top\rho(g)=(Z\rho(g))^\top Z\rho(g)=Z^\top M_g^\top M_gZ=I_4$; so $\rho$ is a homomorphism of $S_5$ into $\mathrm O(4)$. It is injective: if $g\ne1$, say $g(i)\ne i$, take $l\ne i$; then $e_i-e_l\in W$, so $e_i-e_l=Zc$ for some $c\in\R^4$, and $Z\rho(g)c=M_gZc=e_{g(i)}-e_{g(l)}\ne Zc$; so $\rho(g)\ne I_4$. So $F=\rho(S_5)\le\mathrm O(4)$ is a finite group that $\rho^{-1}$ maps onto $S_5$, which gives the layer with one block of size $4$. For the stack, $P(S_5,A_5)$, of order two, is the image of
$\{\pm I_2\}\le\mathrm{SO}(2)$, and $P(A_5,1)\cong A_5$ is isomorphic to the rotation group of the icosahedron in
$\mathrm{SO}(3)$ \citep[Ch.~8]{armstrong1988groups}; Theorem~\ref{thm:cascade}(iii) gives the stack.
\hfill$\square$
\par\endgroup

\begingroup\par  %
\paragraph{Proof of Corollary~\ref{cor:cascade_decay}.}
\emph{Setting.} Parts~(i) and~(ii) use the proofs of Theorem~\ref{thm:cascade}(i),(ii) for stacks of window bound~$1$, and from them the linear parts $\ell(\alpha_k)$; part~(iii) uses neither, and there $\ell$ is the window bound. We use the chain $L_j=\lambda(\mathrm{Stab}_j)$ of Step~3 of the proof of Theorem~\ref{thm:cascade}(i), which has the properties of Theorem~\ref{thm:cascade}(ii) by the proof of that part. Fix a layer $i$ in component form and work in the coordinates of its components: a vector of $\R^{S_i}$ is $v=(v_\eta)_\eta$ with $v_\eta\in\R^{k_{i,\eta}}$, and every value of $A_i$ is $\operatorname{diag}(a_\eta U_\eta)_\eta$ with $a_\eta\in[0,1]$ and $U_\eta\in\mathrm O(k_{i,\eta})$. This is an orthogonal change of basis, so the chain is unchanged (``Change of basis''). From the proofs of Theorem~\ref{thm:cascade}(i),(ii) for this layer we use: from Step~4, $c_0=(h_*)_{<i}$, $\omega=(h_*)_i$, for $k\in\mathrm{Stab}_{i-1}$ the affine map $\alpha_k$, the set $\Omega=\{\alpha_k(\omega):k\in\mathrm{Stab}_{i-1}\}$, its affine hull $V$ and the direction space $V'$; from ``Set-up'', the linear part $\ell(\alpha_k)$ of $\alpha_k|_V$, a linear map of $V'$ with $\ell(\alpha_{k^{-1}})=\ell(\alpha_k)^{-1}$; and from ``Limits'', for every $k\in\mathrm{Stab}_{i-1}$ a net of words $u_\nu$ with $F_{u_\nu}\to k$ pointwise on $\overline{\mathcal H}$, for which $M_\nu=\widetilde A_i(u_\nu,c_0)$, a product of $\abs{u_\nu}$ values of $A_i$ by~\eqref{eq:cascade_form}, satisfies $M_\nu v\to\ell(\alpha_k)v$ for every $v\in V'$.

\emph{Support.} For a set $\mathcal D$ of components of layer $i$ let $V_{\mathcal D}$ be the span of their coordinate vectors. We show: if $V'\subseteq V_{\mathcal D}$, then $P(L_{i-1},L_i)$ is a quotient of a finite subgroup of $\prod_{\eta\in\mathcal D}\mathrm O(k_{i,\eta})$, and of $\prod_{\eta\in\mathcal D}\mathrm{SO}(k_{i,\eta})$ if the blocks $a_\eta U_\eta$, $\eta\in\mathcal D$, have nonnegative determinant in every value; and $L_i=L_{i-1}$ if $\mathcal D=\emptyset$. Order the components with those of $\mathcal D$ first. This orthogonal change of basis keeps the chain (``Change of basis''), and every value stays block diagonal, with the components as its blocks; in the notation of the proof of Theorem~\ref{thm:cascade}(ii), $V_{\mathcal D}=W_m$ with $m$ the number of components in $\mathcal D$ (``Blocks''). Every block $j>m$ then has $W_{j-1}\supseteq W_m\supseteq V'$, so $V'_j=V'=V'_{j-1}$ and $X_j=0$: $J\subseteq\mathcal D$ (``The flag''). The paragraph ``Conclusion'' of that proof, which uses the determinant of a block $j$ only for $j\in J$, then gives the claim. If $\mathcal D=\emptyset$, the product is the trivial group, so the stage is trivial: every element of $L_{i-1}$ fixes the coset $L_i$, and $L_i=L_{i-1}$. So (i) and (ii) reduce to showing $V'\subseteq V_{\mathcal D}$ for a suitable $\mathcal D$.

\emph{Isometry.} We show that every $\ell(\alpha_k)$, $k\in\mathrm{Stab}_{i-1}$, is a Euclidean isometry of $V'$, and that every limit $\operatorname{diag}(c_\eta O_\eta)$ of a subnet of $(M_\nu)$ has $c_\eta=1$ on every component $\eta$ with $v_\eta\ne0$ for some $v\in V'$; so a component with $c_\eta<1$ has $v_\eta=0$ for every $v\in V'$. A product of values of $A_i$ has the same form as a value, so $M_\nu=\operatorname{diag}(c_{\eta,\nu}O_{\eta,\nu})$, with $c_{\eta,\nu}\in[0,1]$ the product of the decays and $O_{\eta,\nu}\in\mathrm O(k_{i,\eta})$. As $[0,1]$ and $\mathrm O(k_{i,\eta})$ are compact, subnets of $(M_\nu)$ converge; let $A=\operatorname{diag}(c_\eta O_\eta)$ be the limit of any convergent subnet, a matrix of this form. Then $Av=\ell(\alpha_k)v$ for $v\in V'$. So for $v\in V'$
\[
 \norm{\ell(\alpha_k)v}^2=\sum_\eta c_\eta^2\norm{O_\eta v_\eta}^2=\sum_\eta c_\eta^2\norm{v_\eta}^2\le\sum_\eta\norm{v_\eta}^2=\norm v^2 :
\]
$\ell(\alpha_k)$ does not increase the Euclidean norm on $V'$. Nor does $\ell(\alpha_{k^{-1}})=\ell(\alpha_k)^{-1}$, as $k^{-1}\in\mathrm{Stab}_{i-1}$. So $\norm v=\norm{\ell(\alpha_k)^{-1}\ell(\alpha_k)v}\le\norm{\ell(\alpha_k)v}\le\norm v$: $\ell(\alpha_k)$ is a Euclidean isometry of $V'$. Then the inequality in the display is an equality, and as every $c_\eta\le1$ it holds term by term; so $c_\eta=1$ for every component $\eta$ with $v_\eta\ne0$ for some $v\in V'$.

(i) Let $\mathcal D$ be the set of the components of layer $i$ not in $\mathcal C$. If $V'=0$, then $V'\subseteq V_{\mathcal D}$. Otherwise $\Omega$ has a point other than $\omega$, so some $k\in\mathrm{Stab}_{i-1}$ has $\alpha_k(\omega)\ne\omega$; then $k(h_*)\ne h_*$, and $k$ is not the identity of $\overline{\mathcal H}$. Its net $F_{u_\nu}\to k$ has $\abs{u_\nu}\ge1$ eventually, as otherwise a subnet would be constantly $F_\emptyset$, the identity. So $M_\nu$ is a product of at least one value of $A_i$ and $c_{\eta,\nu}\le a$ for $\eta\in\mathcal C$; so the limit $\operatorname{diag}(c_\eta O_\eta)$ of ``Isometry'' has $c_\eta\le a<1$ for $\eta\in\mathcal C$, and by ``Isometry'' every $v\in V'$ has $v_\eta=0$ for $\eta\in\mathcal C$. In both cases $V'\subseteq V_{\mathcal D}$, and ``Support'' gives the claim, including $L_i=L_{i-1}$ if all components of layer $i$ lie in $\mathcal C$; if $\mathcal C$ contains every component, $G=L_0=L_1=\cdots=L_d=1$. For a windowed stack, apply ``Support'' and this argument to the layers $2i$ of the unfolded stack, with its chain $L'_j$; the stages of its layers $2i-1$ are trivial by Theorem~\ref{thm:cascade}(ii), as in the proof of Theorem~\ref{thm:cascade} for windowed stacks, so $L_i=L'_{2i}$ is the chain of the claim.

(ii) Here $d=1$, the fibre is $\overline{\mathcal H}$, $\mathrm{Stab}_0=K$, $\Omega=K(h_*)$, and the values of $A_1$ are the $A_1(x)$, $x\in\mathcal X$. As the components are orthogonal and all $a_\eta\le1$, every $A_1(x)$, and so every product of them, has Euclidean operator norm at most one. So every $F_u$ is $1$-Lipschitz on $\overline{\mathcal H}$, and so is every element of $\mathcal E$, a pointwise limit of such maps, $e$ included. Every $\omega'\in\Omega$ is $k'(h_*)$ with $k'\in K$, and $e\circ k'=k'$, so $e(\omega')=\omega'$. For a token $x$, $k=e\circ F_x\circ e$ lies in $K$, as $F_x\circ e\in\mathcal N$, and $\ell(\alpha_k)$ is a Euclidean isometry of $V'$ by ``Isometry''. So for $\omega',\omega''\in\Omega$ and $v=\omega'-\omega''$
\begin{gather*}
 \norm v=\norm{\ell(\alpha_k)v}=\norm{k(\omega')-k(\omega'')}=\norm{e(F_x(\omega'))-e(F_x(\omega''))}\le\norm{F_x(\omega')-F_x(\omega'')}\\
 =\norm{A_1(x)v}=\Bigl(\sum_\eta a_\eta(x)^2\norm{v_\eta}^2\Bigr)^{1/2}\le\norm v .
\end{gather*}
So $v_\eta=0$ on every component $\eta$ with $a_\eta(x)<1$, for every token $x$: every such $v$ lies in $V_{\mathcal B}$. These $v$ span $V'$, so $V'\subseteq V_{\mathcal B}$, and ``Support'' with $\mathcal D=\mathcal B$ gives the claim, as $P(G,1)\cong G$.

(iii) The stack has one layer and window bound $\ell$; write $h_t$ for $h_{1,t}$ and $u_t=x_{t;\ell}$ for the window, so $h_t=A_1(u_t)h_{t-1}+b_1(u_t)$ and $y(w)=\psi_1(u_t,h_t)$ for $w=x_1\cdots x_t$. As the components are orthogonal, every value of $A_1$ has Euclidean operator norm at most $a$, and a product of $m$ values at most $a^m$. If $\norm{h_{t-1}}\le R$, then $\norm{h_t}\le a\norm{h_{t-1}}+\beta\le aR+(1-a)R=R$, as $\beta\le(1-a)R$; by induction every state $h_t$, $h_0$ included, lies in the ball $\norm h\le R$. The words $x^{n-1}$ and $x^n$ are nonempty and of length at most $n$ and at least $\ell$, as $n\ge\ell+1$. From step $\ell$ on the window of a word $x^t$ is $u=x^\ell$; write $F(h)=A_1(u)h+b_1(u)$. Along the word $x^n$ the layer states satisfy $h_{n-1}=F^{n-\ell}(h_{\ell-1})$ and $h_n=F^{n-\ell}(h_\ell)$; they differ by $A_1(u)^{n-\ell}(h_{\ell-1}-h_\ell)$, of norm at most $a^{n-\ell}\cdot2R$ by the bound on products, and both outputs are read with the window $u$, so
\[
 \norm{y(x^{n-1})-y(x^n)}\le L\,\norm{A_1(u)^{n-\ell}(h_{\ell-1}-h_\ell)}\le2LRa^{n-\ell}.
\]
Their elements $\pi(x)^{n-1}$ and $\pi(x)^n=\pi(x)\pi(x)^{n-1}$ differ, as $\pi(x)\ne1$, so the open balls of radius $\gamma$ about the two outputs lie in the disjoint sets $D_{\pi(x)^{n-1}}$ and $D_{\pi(x)^n}$. If the outputs had distance less than $2\gamma$, their midpoint would lie in both balls. So $2\gamma\le2LRa^{n-\ell}$, that is, $\gamma\le LRa^{n-\ell}$, which forces $a>0$ and $LR>0$. Taking logarithms gives $(n-\ell)\log(1/a)\le\log(LR/\gamma)$, where $\log(LR/\gamma)\ge0$ as $a^{n-\ell}\le1$.
\hfill$\square$
\par\endgroup
\par\endgroup

\section{Proofs for Section~\ref{sec:exp_tri}}
\label{app:growth}
\label{app:forward_bounds}

\begingroup\par
Propositions~\ref{prop:world_frame}, \ref{prop:tri_world} and Theorem~\ref{thm:levels} are proved in the main text;
the other statements of Section~\ref{sec:exp_tri} are proved here, in their order.

\par\endgroup

\begingroup\par  %
\paragraph{Proof of Lemma~\ref{lem:growth_decay}.}
A level that decays uniformly can be merged with a neighbouring level; if $m_*\ge1$, Lemma~\ref{lem:growth_bound}
then applies to the $m_*$ levels that remain. Let $T$ give the levels and $\mathcal B=T^{-1}\mathcal FT$, so
$N_t(\mathcal F)\le\kappa_2(T)N_t(\mathcal B)$; the family $\mathcal B$ is bounded, as $\mathcal F$ is.

\emph{Merging two levels.} Two neighbouring levels $i$, $i+1$ form one diagonal block
$\bigl(\begin{smallmatrix}D&X\\0&E\end{smallmatrix}\bigr)$ of the members of $\mathcal B$, with $D$ and $E$ their
$i$-th and $(i+1)$-th diagonal blocks. Regrouping neighbouring blocks keeps the members block
upper-triangular in the same basis, and these merged blocks multiply among themselves in a product of members.
Increasing the constants and rates of the two levels if necessary, choose $c\ge1$ and $a_0\in(0,1)$ such that $c$
bounds the norms of the members of $\mathcal B$, hence of their blocks $X$, every product of $t\ge0$ blocks $D$ has
norm at most $\rho_1(t)$ and every product of $t$ blocks $E$ norm at most $\rho_2(t)$, where $\rho_j$ is
$ca_0^t$ for a level that decays uniformly and the constant $c$ otherwise. The block-product formula~\eqref{eq:block_product} for these blocks
shows that a product of $t$ merged blocks has norm at most
\[
 \rho_1(t)+\rho_2(t)+c\sum_{s=1}^t\rho_1(t-s)\,\rho_2(s-1).
\]
If one of $\rho_1,\rho_2$ is constant and the other is $ca_0^t$, the sum over $s$ is at most $c^2/(1-a_0)$, so the
whole bound is at most $2c+c^3/(1-a_0)$: the merged level has bounded products. If both are $ca_0^t$, the sum over
$s$ is $tc^2a_0^{t-1}$, and the whole bound $2ca_0^t+tc^3a_0^{t-1}$ is at most $c_1a_1^t$ for any
$a_1\in(a_0,1)$ and a suitable $c_1$: the merged level decays uniformly.

\emph{Merging all levels that decay.} Merging changes neither $T$ nor the order of the levels; it only removes the
boundary between two neighbouring diagonal blocks. As long as there are at least two levels and one of them decays
uniformly, merge it with a neighbour. By the two cases above the merged level has bounded products, and decays
uniformly if both did. It does not decay uniformly if one of the two did not, as the products of the blocks $D$ and
of the blocks $E$ are diagonal blocks of the products of the merged blocks. So each step removes one level that
decays uniformly and keeps the number $m_*$ of the others, and the finitely many steps keep the constants finite and
the rates below one. If $m_*\ge1$, this ends after $m-m_*$ steps with $m_*$ levels with bounded
diagonal products, and Lemma~\ref{lem:growth_bound} gives $N_t(\mathcal B)\le C_0(1+t)^{m_*-1}$. If $m_*=0$, it ends
with one level that decays uniformly: the products of $t$ members of $\mathcal B$ have norm at most $c_1a_1^t$ with
some $a_1\in[0,1)$. So the lemma holds with $C=\kappa_2(T)C_0$, respectively $C=\kappa_2(T)c_1$.\hfill$\square$

\paragraph{Homogenized states.}
The next two proofs use the homogenized state $z(w)=(h(w),1)$ after a word $w$. It is $z(w)=\widehat A(w)z_0$, where
$z_0=(h_0,1)$ and $\widehat A(w)=\widehat A(x_t)\cdots\widehat A(x_1)$ for $w=x_1\cdots x_t$, with
$\widehat A(\emptyset)=I$. For nonempty $w$, in matrix form $y(w)=\widehat C(x_t)z(w)$ with $\widehat C(x)=[C(x)^\top\ \,D(x)\varphi(x)]$.

\paragraph{Proof of Proposition~\ref{thm:homogenized_growth}.}
For nonempty $w=x_1\cdots x_t$ put $N_t=N_t(\{\widehat A(x)\})$ (Definition~\ref{def:growth}).
Then $\norm{h(w)}\le\norm{z(w)}\le\norm{z_0}N_t$ and
$\norm{f(\pi(w))}\le L(1+\norm{z_0}N_t)+\varepsilon$.
The last coordinate of $z(w)$ gives $1\le\norm{z_0}N_t$ for all $t$, so Lemma~\ref{lem:growth_decay} excludes $m_*=0$
and gives $N_t\le C(1+t)^{m_*-1}$. The bound on $f$ gives $\alpha(f)\le m_*-1$, and bounded $f$ if $m_*=1$.
Thus $m_*\ge\max(\alpha(f)+1,2)$.
\hfill$\square$
\paragraph{Flags and levels.}
Let $W$ be a finite-dimensional invariant space with a flag of length $m$ (Definition~\ref{def:flag_length}), and take
a basis of $W$ adapted to it: a basis of $W_1$, extended to one of $W_2$, and so on. In this basis every $R_g|_W$ is
block upper triangular with $m$ diagonal blocks $D_i(g)$, the matrices of the induced maps on $W_i/W_{i-1}$. As
$R_gR_{g'}=R_{gg'}$, $D_i(g)D_i(g')=D_i(gg')$: every product of $i$-th diagonal blocks is some $D_i(g)$ and has
norm at most $\beta_i=\sup_g\norm{D_i(g)}<\infty$. So the family $\{R_g|_W\}$ has $m$ levels with bounded diagonal
products.

\paragraph{The translate models.}
In the model on $U_f$ (Definition~\ref{def:translate_models}), $h(wx)=R_{\pi(x)}h(w)$ and $\pi(wx)=\pi(x)\pi(w)$ give
$h(w)=R_{\pi(w)}f$ by induction on $\abs w$, and the readout gives $(R_{\pi(w)}f)(1)=f(\pi(w))$. In the model with a
write, if $h(w)=R_{\pi(w)}f-f$, then $h(wx)=R_{\pi(x)}(R_{\pi(w)}f-f)+R_{\pi(x)}f-f=R_{\pi(wx)}f-f$, and the readout
gives $(R_{\pi(w)}f-f)(1)+f(1)=f(\pi(w))$. So both track $(M,\pi,f)$ exactly. Their transitions are the $R_{\pi(x)}$
on the state space, so a flag of the state space of length $m$ gives the model $m$ transition levels, with the
diagonal blocks $D_i(\pi(x))$.

\paragraph{Proof of Theorem~\ref{prop:exact_levels}.}
Steps~1, 2 and~4, with the flag inequalities of Step~3, prove~(i) for the given tracker $\Sigma$. Step~3 proves~(iii)
from the two spaces alone. Step~5 proves~(ii) from the task; it reuses the column move of Step~4 and assumes no tracker.
Step~1 gives the map $\Phi$ and needs no levels. Step~2 assumes $n$ levels of the homogenized matrices of $\Sigma$, in a basis
$T$, and turns them into a flag in $U_f$. Step~4 obtains the three bounds of~(i) from Steps~2 and~3, each
by a choice of $T$: $m$ transition levels give $n=m+1$ homogenized levels, and without a write also a form with
$n=m$.

\emph{Step 1: the map $\Phi$.} Let $Z\subseteq\R^{S+1}$ be the span of the states $z(w)$, $w\in\mathcal X^*$; as
$\widehat A(x)z(w)=z(wx)$, $\widehat A(x)Z\subseteq Z$. For $g\in G$ fix a nonempty word $v_g$ with $\pi(v_g)=g$ (proof
of Theorem~\ref{thm:levels}) and last token $x_g$, and put $\Phi(z)(g)=\widehat C(x_g)\widehat A(v_g)z$, linear in $z\in Z$. As the readout reads the state after the last token,
$\Phi(z(w))(g)=y(wv_g)=f(\pi(v_g)\pi(w))=(R_{\pi(w)}f)(g)$, so $\Phi(z(w))=R_{\pi(w)}f$, $\Phi(Z)=U_f$ as $\pi$ is
onto, and $\Phi(\widehat A(x)z(w))=R_{\pi(wx)}f=R_{\pi(x)}\Phi(z(w))$: on $Z$, $\Phi\widehat A(w)=R_{\pi(w)}\Phi$ for
every word $w$. As $\Phi(z(w)-z_0)=R_{\pi(w)}f-f$ and $z(w)-z_0=(h(w)-h_0,0)$, $\dim U_f'\le S$.

\emph{Step 2: from levels to a flag.} Assume that $T$ gives $n$ levels with bounded diagonal products of the
homogenized family $\{\widehat A(x)\}$. Claim: for every $i\le n$, the space $U_i$ of~(b) has a flag whose length is at most the
number of the levels $1,\ldots,i$ that do not decay uniformly.

\emph{(a) The subspaces $V_i$.} Let $T_i$ be the $i$-th block of columns of $T$,
$V_i\subseteq\R^{S+1}$ the span of the columns of $T_1,\ldots,T_i$, $D_i(w)$ the product of the $i$-th diagonal blocks
along $w$, and $\beta\ge1$ a bound on the norms of all $D_i(w)$. As $T^{-1}\widehat A(x)T$ is block upper triangular,
$\widehat A(x)T_ic\in T_iD_i(x)c+V_{i-1}\subseteq V_i$ for every $i$ and $c\in\R^{k_i}$. Applied to the blocks
$1,\ldots,i$, which span $V_i$, this shows $\widehat A(x)V_i\subseteq V_i$. Every $v\in V_i$ is $T_ic+v'$ with
$v'\in V_{i-1}$ and a unique $c=q_i(v)\in\R^{k_i}$, its coordinates in level $i$. So $q_i:V_i\to\R^{k_i}$ is linear
with kernel $V_{i-1}$. For $v=T_ic+v'$ the relation above and $\widehat A(x)v'\in V_{i-1}$ give
$\widehat A(x)v\in T_iD_i(x)c+V_{i-1}$, that is, $q_i(\widehat A(x)v)=D_i(x)q_i(v)$; token by token,
$q_i(\widehat A(w)v)=D_i(w)q_i(v)$ for every word $w$.

\emph{(b) The chain in $U_f$.} Put $Z_i=Z\cap V_i$ and $U_i=\Phi(Z_i)$. Then $0=U_0\subseteq U_1\subseteq\cdots\subseteq
U_n=U_f$: all columns of $T$ span $V_n=\R^{S+1}$, so $Z_n=Z$, and $\Phi(Z)=U_f$ by Step~1. Each $Z_i$ is invariant under the $\widehat A(x)$, so by Step~1 each $U_i$ is invariant
under the $R_{\pi(x)}$, hence under every $R_g$, as $\pi$ is onto.

\emph{(c) The induced maps are bounded.} Let $E_i=q_i(Z_i)\subseteq\R^{k_i}$, a subspace with $D_i(w)E_i\subseteq E_i$.
The map $\sigma_i:E_i\to U_i/U_{i-1}$, $\sigma_i(q_i(z))=\Phi(z)+U_{i-1}$ for $z\in Z_i$, is well defined: if
$q_i(z)=q_i(z')$, then $z-z'\in Z\cap V_{i-1}=Z_{i-1}$ and $\Phi(z-z')\in U_{i-1}$. It is linear and onto. Let $\overline R_{g,i}(u+U_{i-1})=R_gu+U_{i-1}$ be the map that $R_g$ induces on $U_i/U_{i-1}$,
as in Definition~\ref{def:flag_length}. For $e=q_i(z)$, $z\in Z_i$, by~(a), the definition of $\sigma_i$, Step~1 and
the definition of $\overline R_{\pi(w),i}$,
\[
 \sigma_i(D_i(w)e)=\sigma_i\bigl(q_i(\widehat A(w)z)\bigr)=\Phi(\widehat A(w)z)+U_{i-1}=R_{\pi(w)}\Phi(z)+U_{i-1}
 =\overline R_{\pi(w),i}\,\sigma_i(e).
\]
Give $U_i/U_{i-1}$ the norm $\norm\xi=\min\{\norm e:e\in E_i,\ \sigma_ie=\xi\}$, the least norm of a preimage of $\xi$; the minimum is attained and this is a norm, as $\sigma_i$ is a linear map of the
finite-dimensional $E_i$ onto $U_i/U_{i-1}$.
Given $\xi$, let $e$ be a preimage of least norm: $\sigma_ie=\xi$ and $\norm e=\norm\xi$. By the display, $D_i(w)e$
is a preimage of $\overline R_{\pi(w),i}\xi$, so
$\norm{\overline R_{\pi(w),i}\xi}\le\norm{D_i(w)e}\le\norm{D_i(w)}\,\norm\xi\le\beta\norm\xi$.
Every $R_g$ is some $R_{\pi(w)}$, so the maps that
the $R_g$ induce on $U_i/U_{i-1}$ have norm at most $\beta$.

\emph{(d) Levels that decay.} If level $i$ decays uniformly, $\norm{D_i(w)}\le Ca_0^{\abs w}$, and the estimate of~(c)
reads $\norm{\overline R_{\pi(w),i}\xi}\le Ca_0^{\abs w}\norm\xi$ for every $\xi\in U_i/U_{i-1}$. Take a nonempty word
$w_0$ with $\pi(w_0)=1$ (proof of Theorem~\ref{thm:levels}). Then $\pi(w_0^r)=1$, so $\overline R_{\pi(w_0^r),i}$ is
the identity and $\norm\xi\le Ca_0^{r\abs{w_0}}\norm\xi$ for all $r$: every $\xi$ is $0$. So the quotient
$U_i/U_{i-1}$ is zero, that is, $U_i=U_{i-1}$.
So, for every $i$, deleting repetitions from $U_0\subseteq\cdots\subseteq U_i$ leaves a flag of $U_i$: each remaining
quotient is one of the nonzero $U_j/U_{j-1}$, with the bound of~(c). Its length is
at most the number of the levels $1,\ldots,i$ that do not decay uniformly.

\emph{Step 3: flag lengths.} Let $(W_i)$ be a flag of $W$ and $W''\subseteq W$ invariant. The spaces
$W''_i=W''\cap W_i$ form a chain of invariant subspaces from $0$ to $W''$. The map $v+W''_{i-1}\mapsto v+W_{i-1}$ from
$W''_i/W''_{i-1}$ to $W_i/W_{i-1}$ is injective, as $W''_i\cap W_{i-1}=W''_{i-1}$, and it carries the map that $R_g$
induces on the first quotient to the one it induces on the second. So, in the norm of $W_i/W_{i-1}$, the induced
maps on $W''_i/W''_{i-1}$ have the same bound. Deleting repetitions from the chain leaves a flag of $W''$, as each remaining quotient is one of the nonzero
$W''_j/W''_{j-1}$:
$\lambda(W'')\le\lambda(W)$, and in particular $\lambda(U_f')\le\lambda(U_f)$.
Next, $U_f=U_f'+\R f$. If $f\in U_f'$, then $U_f=U_f'$. Otherwise let
$\lambda(U_f')<\infty$. A flag of $U_f'$ followed by $U_f$ is a chain of invariant subspaces, and it is a flag if the
maps that the $R_g$ induce on the new quotient $U_f/U_f'$ are bounded. As $U_f=U_f'+\R f$, this quotient consists of the multiples of the coset $f+U_f'$,
and $R_gf+U_f'=f+U_f'$, as $R_gf-f\in U_f'$. So every $R_g$ induces the identity on it, of norm $1$. So
$\lambda(U_f)\le\lambda(U_f')+1$. Finally, as $f$ is nonconstant, $(R_gf-f)(1)=f(g)-f(1)\ne0$ for some $g$, so $U_f'\ne0$ and
$\lambda(U_f')\ge1$.

\emph{Step 4: the three bounds of~(i).} Each is Step~2 for a choice of $T$.
If $\Sigma$ has $m$ homogenized levels, let $T$ give them, so $n=m$; as $U_n=U_f$, Step~2 gives
$\lambda(U_f)\le m_*$.
If $\Sigma$ has $m$ transition levels, with or without a write, let $T'$ give the $m$ levels of $\{A(x)\}$ and put $T=\operatorname{diag}(T',1)$. Every
$T^{-1}\widehat A(x)T$ is block upper triangular with $n=m+1$ levels: the $m$ levels of $A(x)$, and the constant
coordinate as level $m+1$, with the diagonal block $1$. Of these levels $m_*+1$ do not decay uniformly, $m_*$ of
them among the first $m$. For this $T$, $V_m=\R^S\times\{0\}$. As
$z(w)-z_0=(h(w)-h_0,0)$ lies in $Z\cap V_m=Z_m$, $R_{\pi(w)}f-f=\Phi(z(w)-z_0)\in U_m$, so $U_f'\subseteq U_m$.
Step~2 gives $U_m$ a flag of length at most $m_*$, and Step~3 gives $\lambda(U_f')\le\lambda(U_m)\le m_*$.
If moreover there is no write, a second form bounds $\lambda(U_f)$. Now $\widehat A(x)=\operatorname{diag}(A(x),1)$, so the constant coordinate is
uncoupled. Let level $j$ of $A(x)$ not decay uniformly; there is one, as
$m_*\ge\lambda(U_f')\ge1$ by the previous case. Moving the last column of $T$ directly behind the columns of level $j$
keeps every $T^{-1}\widehat A(x)T$ block upper triangular and replaces the block $D_j(x)$ by
$\operatorname{diag}(D_j(x),1)$, which keeps bounded products and does not decay. So
$\{\widehat A(x)\}$ has $n=m$ levels, $m_*$ of which do not decay uniformly, and $\lambda(U_f)\le m_*$ as in the first
case.

\emph{Step 5: attainment.} If $\lambda(U_f')$ or $\lambda(U_f)$ is finite, both spaces are finite-dimensional, as
$U_f=U_f'+\R f$; so both translate models are defined, and they track the task exactly (``The translate models''). Let the state
space $W$ of one of them, $U_f$ or $U_f'$, have $m=\lambda(W)<\infty$, and take a basis adapted to a least flag. By
``Flags and levels'' the model has $m$ transition levels, with the diagonal blocks $D_i(\pi(x))$ and
$\beta_i=\sup_g\norm{D_i(g)}<\infty$. On the group $G$, $D_i(g^{-1})D_i(g)=I$ gives
$\norm v\le\beta_i\norm{D_i(g)v}$, so $\beta_i^{-1}\norm v\le\norm{D_i(g)v}\le\beta_i\norm v$ for all $g$. The
invertible $D_i(\pi(x))$ generate $\{D_i(g):g\in G\}$, as $\pi$ is onto, and
Theorem~\ref{thm:bounded}(i) gives $P_i$ with all $P_i^{-1}D_i(\pi(x))P_i\in\mathrm O(k_i)$, $k_i=\dim W_i/W_{i-1}$.
Now change the basis within each level: replace the $k_i$ basis vectors of level $i$ by their combinations with the
columns of $P_i$ as coefficients. This keeps the flag and replaces each block $D_i(\pi(x))$ by
$P_i^{-1}D_i(\pi(x))P_i$. So in the new basis the transitions $A(x)$ of the translate model, the matrices of the
$R_{\pi(x)}$, lie in $\Tri(k_1,\ldots,k_m)$; orthogonal blocks do not decay, so $m_*=m$. So the model with a write on $U_f'$ has $\lambda(U_f')$ transition
levels, and the model on $U_f$ has $\lambda(U_f)$. The latter has no write, so its constant coordinate joins one of
these levels as in Step~4, and its homogenized count is also $\lambda(U_f)$.
\hfill$\square$

\paragraph{Proof of Proposition~\ref{prop:depth}.}
Write $u_{1,t}=u_1(x_t)$ and $u_{i,t}=J_i(x_t)(y_{1,t},\ldots,y_{i-1,t})$ for the input of layer $i$, so that
$h_{i,t}=A_i(x_t)h_{i,t-1}+B_i(x_t)u_{i,t}$ and $y_{i,t}=C_i(x_t)^\top h_{i,t}+D_i(x_t)u_{i,t}$ with the readout matrices
$C_i(x)$. Fix a step $t$. One induction on $i$ gives both of the following, as $u_{i,t}$ is formed from the outputs below
and $y_{i,t}$ from $u_{i,t}$: for $i\ge2$, $u_{i,t}$ is affine in
$h_{1,t},\ldots,h_{i-1,t}$, and for every $i$, $y_{i,t}$ is affine in $h_{1,t},\ldots,h_{i,t}$, with token-local coefficients and
offsets linear in $D_1u_1$, the only place where $u_1$ enters an output. So $y_{r,t}$ is an affine state readout.
Inserting $u_{i,t}$ into the recurrence of layer $i$ shows that $h_{i,t}$ is affine in $h_{i,t-1}$ and in the lower
states $h_{1,t},\ldots,h_{i-1,t}$ of the same step, with offset linear in $(B_1u_1,D_1u_1)$. The lower states of
step $t$ are now replaced by those of step $t-1$, again by induction on $i$:
\[
 h_{i,t}=A_i(x_t)h_{i,t-1}+\sum_{j<i}X_{ij}(x_t)h_{j,t-1}+\tilde b_i(x_t),
\]
with token-local matrices $X_{ij}$ and vectors $\tilde b_i$ linear in $(B_1u_1,D_1u_1)$. Layer~$1$ has no lower
states and $\tilde b_1=B_1u_1$; if the formula holds for every $j<i$, substituting it for each $h_{j,t}$ in the
expression above gives it for $i$. If $B_1u_1=D_1u_1=0$, all $\tilde b_i$ vanish and the stack has no write.
For the state $(h_{r,t},\ldots,h_{1,t})$, with the top layer first, this is a token-local recurrence whose
transition is block upper triangular with the diagonal blocks $A_r(x_t),\ldots,A_1(x_t)$. Conjugating by
$\operatorname{diag}(T_r,\ldots,T_1)$, $T_i$ giving the $m_i$ levels of $\{A_i(x)\}$, gives the $m_1+\cdots+m_r$ levels, as
the diagonal blocks of the conjugate are those of the $T_i^{-1}A_i(x)T_i$.
\hfill$\square$

\paragraph{Proof of Corollary~\ref{cor:one_layer}.}
(i) By Proposition~\ref{prop:depth} such a stack is a token-local model with an affine state readout that admits a form with
$m_1+\cdots+m_r$ transition levels, so Theorem~\ref{thm:exact_levels_full}(i) gives $\lambda(U_f')\le m_1+\cdots+m_r$.
For necessity in~(ii), apply the same bound to one layer, with one level for \orbitO{} and two for \orbitT{}
(Section~\ref{sec:exp_tri}, ``Levels'').
For sufficiency in~(ii), let $\lambda=\lambda(U_f')\le2$; $\lambda\ge1$ by
Theorem~\ref{thm:exact_levels_full}(iii). By Theorem~\ref{thm:exact_levels_full}(ii) and Step~5 of its proof, the translate model with a write on
$U_f'$ tracks $(G,\pi,f)$ exactly and, in the basis of Step~5, has its transitions in
$\Tri(k_1,\ldots,k_\lambda)$, with diagonal blocks $D_i(x)\in\mathrm O(k_i)$ and, for $\lambda=2$, couplings $X(x)$.
Add to the state one more coordinate $\zeta_i$ for every level $i$, and let the diagonal block of level $i$ be
$\operatorname{diag}(D_i(x),\det D_i(x))\in\mathrm{SO}(k_i+1)$: the new state coordinate follows
$\zeta_{i,t}=\det D_i(x_t)\,\zeta_{i,t-1}$, with no coupling into or out of it, no write and no readout on it. It starts at
$\zeta_{i,0}=0$, so it stays $0$, and the other coordinates follow the translate model. The new diagonal blocks are chart values (Lemma~\ref{lem:cayley_chart},
$s\ge1$). For $\lambda=1$ the transition is one \orbitO{} block of the orthogonal type of size $k_1+1$ without decay.
It is also the transition of an \orbitT{} block, which by Definition~\ref{def:orbit_classes}(T) has two levels: take
as second level one further state coordinate with the diagonal block $1$, the coupling $0$ and the initial value $0$;
it stays $0$, and the levels are $(k_1+1,1)$. For $\lambda=2$ the transition is an
\orbitT{} block with levels $(k_1+1,k_2+1)$ and coupling
$X(x)$ on the original coordinates. The write $R_{\pi(x)}f-f$ is token-local and the readout, the value at~$1$ plus
$f(1)$, is affine.
(iii) For $(Q,p)\in G_K$, take an integer $N\ge\max(1,\norm p/D)$ and $v=p/N$.
The $N$ steps $(I,v)$ followed by the turn $(Q,0)$ are admissible tokens and their pose is
$(I,v)^N(Q,0)=(Q,p)$ in $\mathrm E(n)$. Thus $\pi$ is onto $G_K$. As $k\ast g=gk=(Q_gQ,p_g+Q_gp)$ for $g=(Q_g,p_g)$, $k=(Q,p)$,
$(R_g\varphi)(Q,p)=\varphi(Q_gQ,p_g+Q_gp)$. For $f(Q,p)=p$, $(R_gf-f)(Q,p)=p_g+(Q_g-I)p$; with $g=(I,c)$, $U_f'$
contains the constants $c\in\R^n$, so $U_f'$ consists of the maps $\varphi_{c,B}(Q,p)=c+Bp$, $c\in\R^n$,
$B\in\operatorname{span}(K-I)$; the map determines $c$ and $B$, as $p$ ranges over $\R^n$. For such a map,
\begin{equation}
\label{eq:robot_translate}
 (R_g\varphi_{c,B})(Q,p)=c+B(p_g+Q_gp)=(c+Bp_g)+BQ_gp,\quad\text{so}\quad
 R_g\varphi_{c,B}=\varphi_{c+Bp_g,\,BQ_g}.
\end{equation}
Let $W_1$ be the space of the constants $\varphi_{c,0}$ and $W_2=U_f'$; $W_1\ne W_2$ as $K\ne\{I\}$. By~\eqref{eq:robot_translate} every
$R_g$ is the identity on $W_1$. A coset in $W_2/W_1$ consists of the maps $\varphi_{c,B}$ with one $B$ and all $c$, and
the induced map sends the coset of $B$ to the coset of $BQ_g$. Give $W_2/W_1$ the Frobenius norm of $B$:
$\norm{BQ_g}_F^2=\operatorname{tr}(BQ_gQ_g^\top B^\top)=\operatorname{tr}(BB^\top)=\norm B_F^2$. So for every $g$ the induced maps on $W_1$ and on $W_2/W_1$ have
norm $1$, and $0\subsetneq W_1\subsetneq W_2$ is a flag: $\lambda(U_f')\le2$. For $Q\in K\setminus\{I\}$, $B=Q-I\ne0$ and
$g=(I,c)$, \eqref{eq:robot_translate} gives $R_g\varphi_{0,B}=\varphi_{Bc,B}$, with $Bc$ unbounded in $c$; so $\{R_g|_{U_f'}\}$ is
unbounded, $U_f'$ has no flag of length one, and $\lambda(U_f')=2$. As $(R_gf)(Q,p)=p_g+Q_gp$, the space $U_f$ consists of the
maps $\varphi_{c,B}$ with $c\in\R^n$, $B\in\operatorname{span}(K)$; \eqref{eq:robot_translate} holds for them, so the constants and
$U_f$ form a flag in the same way, $\lambda(U_f)\le2$, and $\lambda(U_f)\ge\lambda(U_f')=2$ by
Theorem~\ref{thm:exact_levels_full}(iii).
For $f(Q,p)=-Q^\top p$,
$(R_gf-f)(Q,p)=-(Q_gQ)^\top(p_g+Q_gp)+Q^\top p=-Q^\top Q_g^\top p_g$, so $U_f'$ consists of the maps
$\eta_c(Q,p)=Q^\top c$, $c\in\R^n$, and $c\mapsto\eta_c$ is linear and injective. As
$(R_g\eta_c)(Q,p)=(Q_gQ)^\top c=Q^\top Q_g^\top c$, $R_g\eta_c=\eta_{Q_g^\top c}$, and $\norm{Q_g^\top c}=\norm c$: in
the norm of $c$ every $R_g$ is an isometry of $U_f'$, so $U_f'\ne0$ alone is a flag and $\lambda(U_f')=1$. Next,
$R_gf=f+\eta_c$ with $c=-Q_g^\top p_g$ and $\norm c=\norm{p_g}$
unbounded in $g$; so $\{R_g|_{U_f}\}$ is unbounded, $U_f$ has no flag of length one, and $\lambda(U_f)=2$ by
Theorem~\ref{thm:exact_levels_full}(iii).
\hfill$\square$
\par\endgroup

\section{Proofs for the \orbit{} Transitions and the Fold}
\label{app:proofs_layer}

\begingroup\par  %
\paragraph{Proof of Lemma~\ref{lem:cayley_chart}.}
Put $Y=2^{-s-1}X$ and $C(Y)=(I-Y)^{-1}(I+Y)$, so that
$\operatorname{Cay}_s(X)=C(Y)^{2^s}$. The matrix $I-Y$ is invertible: if $(I-Y)x=0$, then $Yx=x$ and
$\norm x^2=x^\top Yx$, and $x^\top Yx=(x^\top Yx)^\top=-x^\top Yx$ for skew $Y$,
so $\norm x^2=0$ and $x=0$. Likewise $I+Y$ is invertible ($-Y$ is skew). Since $Y^\top=-Y$,
$C(Y)^\top=(I-Y)(I+Y)^{-1}$, and $C(Y)^\top C(Y)=I$ because $(I+Y)(I-Y)=I-Y^2=(I-Y)(I+Y)$, so the
inverses of $I\pm Y$ commute as well; and $\det C(Y)=1$ by continuity from
$C(0)=I$. $C(Y)$ never has the eigenvalue $-1$: $C(Y)v=-v$ gives
$(I+Y)v=-(I-Y)v$, that is, $2v=0$. For $s=0$ the chart value is $C(Y)$ itself, so the chart misses every
member of $\mathrm{SO}(k)$ with the eigenvalue $-1$, such as a half-turn in one plane, $k\ge2$.

Let $s\ge1$ and $R\in\mathrm{SO}(k)$. By \citet[Cor.~2.5.11(c)]{horn2013matrix}, $Q^\top RQ$ is,
for some orthogonal $Q$, the direct sum of a diagonal matrix with entries $\pm1$ and plane rotations
$\mathcal R(-\theta_j)=\cos\theta_j\,I+\sin\theta_j\,J$, $\theta_j\in(0,\pi)$, $J=\begin{psmallmatrix}0&1\\-1&0\end{psmallmatrix}$.
As $\det R=1$, the entries $-1$ pair into blocks $\mathcal R(-\pi)=-I$; reordering, which changes $Q$,
gives $Q^\top RQ=\operatorname{diag}(I_r,\mathcal R(-\theta_1),\ldots,\mathcal R(-\theta_\ell))$ with $r$ entries $+1$,
$\ell=(k-r)/2\ge0$ rotation blocks and $\theta_j\in(0,\pi]$.
Since $J^2=-I$, $\mathcal R(-\theta)=e^{\theta J}$. Put
$\widetilde Z=\operatorname{diag}(0_{r\times r},\theta_1J,\ldots,\theta_\ell J)$ and
$Z=Q\widetilde ZQ^\top$. Then $Z$ is skew since $\widetilde Z^\top=-\widetilde Z$, and
$R=Qe^{\widetilde Z}Q^\top=e^Z$; thus $e^{Z/2^s}$ has the planar angles
$\theta_j/2^s\in(0,\pi/2^s]$, so no eigenvalue $-1$. Put $R_0=e^{Z/2^s}$ and
$Y_0=(R_0-I)(R_0+I)^{-1}$. From $R_0^\top=R_0^{-1}$ one obtains
$Y_0^\top=-Y_0$ and $C(Y_0)=R_0$; hence $X=2^{s+1}Y_0$ maps to $R$.
\hfill$\square$

\paragraph{Triangular prefixes.}
The inverse prefixes of \orbitT{} in Lemma~\ref{lem:fold} are formed as follows.

\begin{proposition}
\label{thm:prefix}
\label{thm:orb_reduction}
\label{prop:tri_fold}
In Lemma~\ref{lem:fold}, let $\mathbb F=\R$, $\Pi_0=I$ and
$U_t=\bigl(\begin{smallmatrix}Q_t&X_t\\0&Q'_t\end{smallmatrix}\bigr)\in\Tri(k_1,k_2)$ for all $t$. Then
$\Pi_t=\bigl(\begin{smallmatrix}P_t&Y_t\\0&P'_t\end{smallmatrix}\bigr)\in\Tri(k_1,k_2)$ with
$P_t=Q_tP_{t-1}$ and $P'_t=Q'_tP'_{t-1}$ orthogonal, the matrix $Z_t=P_t^\top Y_t$ satisfies
$Z_t=Z_{t-1}+P_t^\top X_tP'_{t-1}$, $Z_0=0$, and
$\Pi_t^{-1}=\bigl(\begin{smallmatrix}P_t^\top&-Z_tP_t'^\top\\0&P_t'^\top\end{smallmatrix}\bigr)$.
If $\norm{X_t}\le c$ for all $t$, then $\norm{\Pi_t},\norm{\Pi_t^{-1}}\le1+ct$. More generally, let $c\ge0$ and $U_t=\operatorname{blockdiag}_jU_t^{(j)}$ in a fixed layout, where for each $j$ the $U_t^{(j)}$ are all orthogonal or all in
$\Tri(k_{1j},k_{2j})$ with couplings $\norm{X_t^{(j)}}\le c$ for every $t$. Then $\kappa_2(U_t\cdots U_1)\le(1+ct)^2$.
\end{proposition}
\begin{proof}
Invertible block upper-triangular matrices form a group whose diagonal blocks multiply, so $\Pi_t=U_t\Pi_{t-1}\in\Tri(k_1,k_2)$,
$P_t=Q_tP_{t-1}$, $P'_t=Q'_tP'_{t-1}$, and these are orthogonal as products of orthogonal matrices. With
$\mathcal D_t=\operatorname{diag}(P_t,P'_t)$ and $\mathcal N_t=\bigl(\begin{smallmatrix}0&Z_t\\0&0\end{smallmatrix}\bigr)$ we have
$\Pi_t=\mathcal D_t(I+\mathcal N_t)$ and $\mathcal N_t^2=0$, hence $\Pi_t^{-1}=(I-\mathcal N_t)\mathcal D_t^\top$, the displayed matrix.
The upper right block of $\Pi_t=U_t\Pi_{t-1}$ is $Y_t=Q_tY_{t-1}+X_tP'_{t-1}$; as $P_t^\top Q_t=P_{t-1}^\top Q_t^\top Q_t=P_{t-1}^\top$,
$Z_t=P_t^\top Y_t=Z_{t-1}+P_t^\top X_tP'_{t-1}$, and $Z_0=0$ for $\Pi_0=I$.
So $Z_t=\sum_{s=1}^tP_s^\top X_sP'_{s-1}$ and $\norm{Z_t}\le ct$ if $\norm{X_s}\le c$ for all $s$; as $\mathcal D_t$ is orthogonal and $\norm{\mathcal N_t}=\norm{Z_t}$,
$\norm{\Pi_t}=\norm{I+\mathcal N_t}\le1+ct$ and $\norm{\Pi_t^{-1}}=\norm{I-\mathcal N_t}\le1+ct$. A product of matrices that are block diagonal in one layout is block diagonal with the
products of the blocks, and its norm and that of its inverse are the largest of the norms of the blocks and of their inverses, which are $1$ for orthogonal blocks; so
$\kappa_2(U_t\cdots U_1)\le(1+ct)^2$.
\end{proof}

\paragraph{Implementation details of Figure~\ref{fig:orb_algorithm}.}
The chart evaluates $(I-Y)^{-1}(I+Y)$ with $Y=\operatorname{skew}(\theta)/8$ by one solve, followed by two squarings.
The Newton--Schulz polar step on the product $E_c$ of a chunk (Figure~\ref{fig:orb_algorithm}) is a
safeguard for floating-point prefixes outside Lemma~\ref{lem:fold}, which is exact in exact arithmetic. The backward pass
treats this step as the identity: at an orthogonal or unitary $E$ its derivative $\tfrac12(dE-E\,dE^*E)$ equals $dE$ on the
tangent directions $dE=ES$, $S$ skew-Hermitian, the only ones the chart produces.
The folded products are rounded once to the operand type of the scan; phase-only blocks use the running sum of their
phases, real $\mathrm{SO}(2)$ blocks that of the rotation angles of their chart values, and plain rows keep $\hat B_t,\bar C_t$. The prefix $\Pi_t$ is not stored: the backward pass rebuilds it from the $\Psi_c$ by the identity
$\Pi_{t-1}=U_t^*\Pi_t$ of exact arithmetic.

\paragraph{Test of the prefix products.}\label{app:exp_prefix}
No model is involved: per token, the chart coordinates $\theta_t$, and for unitary blocks the phases, are independent normal draws with mean zero and standard deviation $0.1$. The chart with $s=2$ and, for unitary blocks, the phases give $U_t$, and the fold of the library gives $\Pi_t$ (chunks of $64$ tokens; polar step on in fp32, off in fp64), for four sequences of length $16384$ per block type and size: orthogonal of size $3$ and $8$, unitary of size $2$ and $8$. Reported is the largest absolute entry of $\Pi_t^{*}\Pi_t-I$ (unitary blocks in the real representation) over all sequences and prefixes.
\par\endgroup

\section{Experimental Details}
\label{app:exp_details}
\label{tab:exp_groups}\label{tab:orb_a5}

\newcommand{\fld}[2]{\textit{#1}: #2}
\begingroup\small\setlength{\parskip}{0pt}
\begingroup\par  %
\subsection{Finite Groups}
\label{app:exp_groups}
\looseness=-1 \fld{Task}{tokens are drawn independently and uniformly from the group; test lengths $128$, $512$, $2048$, $4096$, $16384$ on $64$ sequences each; fp32.}
\fld{Protocol}{every trained model of Section~\ref{sec:exp_groups}. Stage~$0$: $12{,}000$ steps ($S_5$: $24{,}000$), batch $64$, curriculum $8,16,32,64,128$ (next length when an exponential average of the token accuracy (weights $0.98$, $0.02$; reset at each length) reaches $0.95$, or after $1500$ steps), AdamW $(0.9,0.95)$ without weight decay, gradient clip $1$, $2\%$ warm-up, rate $10^{-3}$, linear decay over the last $15\%$. Stage~$1$: $3000$ steps at length $512$, batch $32$, a new optimizer, rate $3\cdot10^{-4}$ cosine to zero. In the training loss the logits of the $t$-th token are divided by $t+1$ (the start token counts). Seeds $0$ to $4$, evaluated after stage~$1$.}
\fld{Models, one layer}{width $128$, embedding with a start token, linear readout. \orbitO{}: library layer in the tracking configuration with $4$ heads of $32$ channels and $8k$ rows in $8$ tracking blocks of size $k$ (learned initial state, decay one, no write), each block with its own angles; no other rows, no angle gate, no output gate, no output normalization, no angle bias, no external normalization (map normalization and skip term remain); the layer output is added to the embedding before the readout, which has no bias. Baselines (mamba\_ssm $2.3.2$.post1, flash-linear-attention $0.2.2$): embedding, mixer, RMSNorm, readout without bias; Mamba-2, Mamba-3, DeltaProduct and DeltaNet with an RMSNorm before the mixer and a residual connection around both. DeltaProduct: $4$ heads of $32$ channels, $n_h$ steps, no forget gate, no short convolution, no output gate; DeltaNet: the module of its library with $4$ heads and its short convolution; both with step range $(0,2)$, which admits negative eigenvalues of a step, and with the kernel modules of their library replaced by PyTorch code of the same formula. LSTM: $128$ hidden units. Mamba-2 and Mamba-3: library modules with state size $128$, expansion $2$ and head dimension $64$. Transformer: causal softmax attention with $4$ heads, without position encoding, with its MLP of width $256$ (our implementation). Changes from the library defaults: for DeltaProduct the settings above and value expansion $1$; for DeltaNet the step range; for Mamba-2 chunk size $64$; for Mamba-3 none. Least numbers of steps: in a faithful orthogonal representation, an element of order three of $A_5$ has $\operatorname{rank}(I-P)\ge2$ and a five-cycle of $S_5$ has $\operatorname{rank}(I-P)\ge4$ for its matrix $P$ (each is conjugate in its group to its nontrivial powers, so the nontrivial roots of unity of its order are eigenvalues of equal multiplicity), and a product of $m$ generalized Householder steps has $\operatorname{rank}(I-P)\le m$.}
\fld{Parameters}{counts here and under ``Two and eight layers'' are on $A_5$ unless marked; a model run on both groups has $15{,}360$ more on $S_5$ (embedding and readout of the $60$ further elements). \orbitO{} $k=2,3,4,5,6,8$: $57{,}036$, $62{,}188$, $68{,}364$, $75{,}564$, $83{,}788$, $103{,}308$. DeltaProduct $n_h=1,\dots,4$: $81{,}824$, $115{,}104$, $148{,}384$, $181{,}664$; DeltaNet $83{,}360$; LSTM $147{,}712$; Mamba-2 $150{,}156$; Mamba-3 $153{,}736$; transformer $179{,}712$.}
\fld{Two and eight layers}{standard blocks (RMSNorm, mixer, RMSNorm, SwiGLU MLP of width $256$, a residual connection around each half) around the mixers above and an RMSNorm before the readout, all layers trained together under the protocol. Parameters with two and eight layers: Mamba-2 $481{,}560$ and $1{,}879{,}392$, Mamba-3 $488{,}720$ and $1{,}908{,}032$, DeltaNet $347{,}968$ and $1{,}345{,}024$, transformer $343{,}808$ and $1{,}328{,}384$; \orbitO{} with $k=2$ and eight layers $1{,}136{,}480$.}
\fld{Depth}{standard blocks around the \orbitO{} layer above with $8$ blocks per layer. Commuting layers on $A_4$: blocks of size $2$, one and two layers, $143{,}436$ and $283{,}544$ parameters. Stack for $S_5$: blocks of size $2$ below size $3$, $316{,}344$ parameters. Sign control: a hand-written recurrence gives the sign of the product before the token; the one-layer model with blocks of size $3$, without external normalization and MLP, reads an embedding of the pair (token, sign) and classifies among the $120$ elements; $92{,}908$ parameters.}

\fld{Decay}{the layer of Table~\ref{tab:exp_groups_element} with $8$ blocks of size $3$ on $A_5$, $62{,}188$ parameters, under the protocol. The decay law~\eqref{eq:orb_decay} of the layer, one factor $a_t$ per head, acts on the eight blocks, $h_t=a_tQ_th_{t-1}$; arms: the learned law, and the law capped at $c=0.999$ or $c=0.99$ by $\log a_t\to\min(\log a_t,\log c)$. Decays on the last test batch ($8$ sequences of length $16384$ and a start token, $4$ heads). Learned law, the four solved seeds: the product of the decays over the positions of a sequence, for each sequence and head, is at least $0.9898$. Capped law, the eight seeds solved at length $512$: every factor equals $c$. The three seeds that are not solved at length $512$ (one with the learned law, two with $c=0.999$): the geometric mean of their factors is $0.62$ to $0.64$.}

\par\endgroup

\begin{table}[!tb]
\centering\scriptsize\setlength{\tabcolsep}{3.2pt}\renewcommand{\arraystretch}{0.92}
\caption{\footnotesize Retrieval scores (\%) per task, one seed per row, at $250$M parameters after $10$B tokens and at $500$M parameters after $20$B tokens; the best value of a size is bold, the second underlined. Right: number of layers, MLP width and total parameters in millions.}
\label{tab:app_lm_tasks}
\begin{tabular}{@{}lcccccccccc@{}}
\toprule
Model & SWDE & FDA & SQuAD & TriviaQA & NQ & DROP & Mean & Layers & MLP & Params \\
\midrule
\multicolumn{11}{@{}l}{$250$M}\\
Transformer & $\mathbf{45.00}$ & $\mathbf{24.14}$ & $19.87$ & $47.99$ & $\mathbf{17.45}$ & $21.32$ & $\mathbf{29.30}$ & $27$ & $1408$ & $249.83$ \\
Gated DeltaNet-2 & \underline{$22.59$} & $7.53$ & \underline{$31.57$} & $\mathbf{49.70}$ & $13.84$ & $22.76$ & \underline{$24.67$} & $21$ & $1408$ & $249.46$ \\
Mamba-2 & $17.64$ & $6.72$ & $29.66$ & $47.39$ & $12.51$ & $22.23$ & $22.69$ & $22$ & $1352$ & $249.89$ \\
Mamba-3 SISO & $15.75$ & $4.81$ & $30.76$ & $48.99$ & $12.92$ & $\mathbf{24.53}$ & $22.96$ & $21$ & $1440$ & $248.47$ \\
Mamba-3 MIMO & $22.14$ & \underline{$9.17$} & $31.37$ & $48.93$ & \underline{$14.29$} & $22.09$ & $24.66$ & $20$ & $1352$ & $249.80$ \\
\orbit{}, block size $2$ & $21.51$ & $4.45$ & $29.89$ & $48.34$ & $13.56$ & $22.14$ & $23.31$ & $21$ & $1408$ & $249.53$ \\
\orbit{}, block size $4$ & $20.52$ & $4.63$ & $\mathbf{31.94}$ & \underline{$49.05$} & $12.45$ & \underline{$23.10$} & $23.61$ & $21$ & $1392$ & $249.85$ \\
\orbit{}, block size $2$, MIMO lift & $19.08$ & $4.90$ & $30.50$ & $47.87$ & $13.59$ & $22.66$ & $23.10$ & $21$ & $1320$ & $249.66$ \\
\midrule
\multicolumn{11}{@{}l}{$500$M}\\
Transformer & $\mathbf{59.86}$ & $\mathbf{48.09}$ & $23.96$ & $54.80$ & $\mathbf{22.74}$ & $\mathbf{25.87}$ & $\mathbf{39.22}$ & $35$ & $2048$ & $498.41$ \\
Gated DeltaNet-2 & $31.86$ & $11.25$ & \underline{$37.87$} & $55.27$ & $17.14$ & \underline{$25.54$} & $29.82$ & $28$ & $2048$ & $498.80$ \\
Mamba-3 SISO & $28.44$ & $8.80$ & $35.56$ & $55.09$ & $16.82$ & $22.95$ & $27.94$ & $29$ & $1952$ & $499.40$ \\
Mamba-3 MIMO & $29.16$ & \underline{$15.43$} & $36.33$ & $55.45$ & $16.72$ & $24.44$ & $29.59$ & $27$ & $1992$ & $499.89$ \\
\orbit{}, block size $2$ & $30.60$ & $10.80$ & $36.86$ & $54.62$ & $17.55$ & $23.62$ & $29.01$ & $28$ & $2040$ & $499.38$ \\
\orbit{}, block size $4$ & $33.48$ & $14.70$ & $37.80$ & \underline{$55.63$} & $16.38$ & $21.42$ & $29.90$ & $28$ & $2024$ & $499.95$ \\
\orbit{}, block size $2$, MIMO lift & \underline{$35.73$} & $11.34$ & $\mathbf{38.24}$ & $\mathbf{56.75}$ & \underline{$18.56$} & $24.48$ & \underline{$30.85$} & $28$ & $1952$ & $499.61$ \\
\bottomrule
\end{tabular}
\end{table}

\begingroup\par  %
\subsection{Rigid Motion}
\label{app:exp_se}
\looseness=-1 \fld{Data}{move $j$ is two tokens, the step token $(I,d_j)$ and then the turn token $(R_j,0)$; the turn is given by an angle in the task on $\mathrm{SE}(2)$ and by a rotation vector in the task on $\mathrm{SE}(3)$; angle, rotation-vector and step coordinates are independent draws from $N(0,0.1^2)$. Every model reads a token $(R,d)$ as the vector of the entries of $R-I$ row by row and of $d$, each divided by $0.1$ ($6$ numbers for $\mathrm{SE}(2)$, $12$ for $\mathrm{SE}(3)$; on a step token the first part is zero, on a turn token the second). The target is given after every token; each model has one affine output map.}
\fld{Training}{batch $64$, AdamW $(0.9,0.95)$, no weight decay, clip $1$, mean squared error; stage~$0$ $3000$ steps, each at length $2\lfloor L/2\rfloor$ with $L$ drawn uniformly from $\{64,\dots,256\}$, $100$ warm-up steps, cosine to zero; stage~$1$ $3000$ steps at length $512$, a fresh optimizer, rate $3\cdot10^{-4}$ linearly to zero; measured after stage~$1$. Tests at $256$, $1024$, $4096$, $8192$, $65536$ on $64$ sequences; error: RMS position error over the last quarter of the positions, pooled over the sequences, divided by the RMS target there.}
\fld{Selection}{per cell (model, group, target) on pilot seed $100$, not reported, at each stage-$0$ rate in $\{3\cdot10^{-4},10^{-3},3\cdot10^{-3},10^{-2}\}$: among the rates whose error at length $4096$ is at most $1.1$ times the least, the one with the least error at $65536$, remaining ties in the order $3\cdot10^{-3}$, $10^{-2}$, $10^{-3}$, $3\cdot10^{-4}$; seeds $0$ to $4$ at the chosen rate; selection and reported seeds are measured on the same $64$ sequences per length. The chosen rate is $10^{-2}$ except in $14$ cells. $3\cdot10^{-3}$: Mamba-2 $o_t$ and $p_t$ in SE(3), Mamba-3 $o_t$ in SE(3), DeltaProduct $o_t$ in SE(3), LSTM $o_t$ in SE(2), GRU $p_t$ in SE(3). $10^{-3}$: \orbitT{} $p_t$ in SE(2), Mamba-3 $p_t$ in SE(2) and in SE(3), LSTM $p_t$ in SE(2), transformer $o_t$ in SE(2). $3\cdot10^{-4}$: DeltaProduct $p_t$ in SE(3), GRU $p_t$ in SE(2), transformer $p_t$ in SE(3).}
\fld{\orbit{} layers}{library tracking configuration, fp32, \texttt{torch} route, one transition group, the angle gate, $s=2$ squarings in the chart, Euler write on the blocks in $\mathrm{SO}(n)$, which start at zero; map normalization only; no decay, clock, angle bias, convolution, skip term or output gate; the token vectors enter the input projection directly, and the output projection is followed by the affine output map. \orbitO{}: one block in $\mathrm{SO}(n)$, map biases per head, $n^2$ heads of one channel. \orbitT{}: two heads of $n$ channels, $n$ triangular blocks with levels $(n,n)$, without write, write gate and coupling gate, their learned initial state with the second level fixed, and two further blocks in $\mathrm{SO}(n)$. Parameters, $\mathrm{SE}(2)$ / $\mathrm{SE}(3)$: \orbitO{} $147$ / $553$, \orbitT{} $391$ / $1{,}614$.}
\fld{Baselines}{modules of width $32$ between an affine input map and an affine output map; the only normalization is that inside a module. Mamba-2 and Mamba-3: state size $32$, expansion $2$, four heads of dimension $16$, with a residual connection. DeltaProduct: four heads of dimension $8$, two generalized Householder steps per token and the settings of the finite groups, with a residual connection. LSTM and GRU: hidden size $32$. Transformer: one causal block without position encoding (pre-norm softmax attention with four heads and SwiGLU MLP; our implementation). Parameters, $\mathrm{SE}(2)$ / $\mathrm{SE}(3)$: Mamba-2 $9{,}326$ / $9{,}551$, Mamba-3 $9{,}450$ / $9{,}675$, DeltaProduct $6{,}698$ / $6{,}923$, LSTM $8{,}738$ / $8{,}963$, GRU $6{,}626$ / $6{,}851$, transformer $10{,}594$ / $10{,}819$. Proposition~\ref{prop:world_frame}: the three modules have finite windows; Mamba-2 has real and Mamba-3 complex diagonal transitions with entries of modulus below one, a product of generalized Householder steps $I-\beta kk^\top$ ($\norm k\le1$, $0<\beta<2$) has norm at most one, and at a fixed window the outputs of the three modules are Lipschitz in the state.}

\par\endgroup

\begingroup\par  %
\subsection{Language Models}
\label{app:exp_lm}
\looseness=-1 \fld{$250$M parameters}{FineWeb-Edu (\texttt{sample/100BT}), Llama-3.1 tokenizer (vocabulary $128{,}256$), context $2048$, batch $491{,}520$ tokens, $10$B tokens, seed $0$; every model between $247.5$M and $250$M through the number of layers and the MLP width (Table~\ref{tab:app_lm_tasks}); width $768$, tied embedding ($98{,}500{,}608$ parameters). Of the $140$ shards of the tokenized data the last two are held out, for validation and for test; the test loss is the mean over all $118{,}068$ non-overlapping windows of length $2048$ of the test shard.}
\fld{Optimizer}{AdamW $(0.9,0.95)$, weight decay $0.1$, gradient clip $1$, bf16 autocast; peak rate $2\cdot10^{-3}$ for all models, in the range of the Mamba recipe \citep[five times the GPT-3 rates: $3\cdot10^{-3}$ at $125$M and $1.5\cdot10^{-3}$ at $350$M parameters;][App.~E.2]{gu2024mamba}; warm-up $0.5$B, constant to $2$B, cosine to $10^{-5}$ at $10$B.}
\fld{$500$M parameters}{same data, tokenizer, context and batch; $20$B tokens; peak rate $1.5\cdot10^{-3}$, warm-up $1$B, constant to $4$B, cosine to $10^{-5}$ at $20$B; every model between $495$M and $500$M (Table~\ref{tab:app_lm_tasks}); width $1024$, tied embedding.}
\fld{\orbit{} layer}{$24$ heads ($32$ at $500$M) of width $64$ and $N=128$ rows: $64$ in orthogonal-type blocks of size $2$ or $4$ with the chart of $s=2$, and $64$ with the scalar decay alone (Definition~\ref{def:orbit_classes}, Section~\ref{sec:orb_layer}); one transition group per head from one angle projection ($S=1$), one angle gate per token, a clock per group; map biases per head, map gates, decay blocks of $4$ rows with the learned decay law, trapezoid write, convolution of width $4$ (Definition~\ref{def:orb_layer}). The row with the MIMO lift has $R=O=2$.}
\fld{Baselines}{public implementations of Mamba-2 and Mamba-3 (\texttt{mamba\_ssm}; state size $128$, head dimension $64$, MIMO with rank $4$ and chunk size $16$) and of Gated DeltaNet-2 \citep{hatamizadeh2026gdn2} (\texttt{flash-linear-attention}, default settings, head dimension $128$), whose paper trains at a smaller rate ($4\cdot10^{-4}$ at $1.3$B parameters, where the Mamba recipe has $10^{-3}$) and at sequence length $4$K; the Transformer is our implementation of causal attention with rotary positions and head dimension $64$.}
\par\endgroup
\begingroup\par  %
\fld{Downstream evaluation}{lm-evaluation-harness $0.4.3$ \citep{gao2024harness} on the final checkpoints. Zero-shot tasks: LAMBADA \citep{paperno2016lambada}, HellaSwag \citep{zellers2019hellaswag}, PIQA \citep{bisk2019piqa}, ARC-Easy and ARC-Challenge \citep{clark2018arc}, WinoGrande \citep{sakaguchi2019winogrande} and OpenBookQA \citep{mihaylov2018openbook}; accuracy, normalized for HellaSwag and ARC-Challenge. Retrieval: the six cloze tasks of \citet{arora2024jrt} (Table~\ref{tab:app_lm_tasks}). The model continues the prompt, cut to its last $2000$ tokens, by greedy decoding for at most $48$ tokens; an item is correct if the continuation contains the answer; batch size $8$. Needle (Table~\ref{tab:app_lm_needle}): the three single-needle tasks of RULER with the generator and scorer of lm-evaluation-harness $0.4.13$.dev0, with $500$ prompts for each task at each nominal length; the nominal length counts the prompt and the $128$ tokens allowed for the answer. A prompt ends with the question for the hidden value and the beginning of the answer; the model continues it by greedy decoding for at most $128$ tokens, and an item is correct if the continuation contains the value. Prompts are fed whole; batch size $16$.}
\fld{Intervals}{For each pair of models we redraw the scored test windows ($10{,}000$ times) or the scored items of each task ($4000$ times) with replacement, the same draw for both models, and take the $95\%$ interval of the difference (paired bootstrap). For the ten test-loss differences stated in Section~\ref{sec:exp_lm} the intervals exclude zero, with half-width at most $1.3\cdot10^{-4}$ nats. At $500$M the intervals of the retrieval mean of the MIMO lift against each of the five other state-space models lie above zero. Among these six models the intervals of the zero-shot mean include zero except for block size $4$, which is below block size $2$ with and without the lift. At $250$M the zero-shot intervals of the MIMO lift against block size $2$ and against Mamba-3 MIMO include zero.}
\fld{Repository}{\orbit{} layer configurations, \texttt{reproduction/orbit/lm/}.}
\par\endgroup
\endgroup

\end{document}